\documentclass[pdflatex,sn-basic,Numbered]{sn-jnl}
\usepackage{graphicx,multirow,amsmath,amssymb,amsfonts,bm,xcolor,textcomp,manyfoot,booktabs,array}
\usepackage[title]{appendix}
\usepackage{enumitem}
\usepackage{tikz}\usetikzlibrary{positioning,arrows.meta}
\DeclareMathOperator*{\argmin}{arg\,min}
\DeclareMathOperator{\logit}{logit}
\DeclareMathOperator{\clip}{clip}

\newcommand{\R}{\mathbb{R}}

\newcommand{\GI}{\mathrm{GI}}
\newcommand{\MH}{\mathrm{MH}}
\usepackage{xr}
\begin{document}

\title[DIGEST]{DIGEST: Personalized Counterfactual Diet Recommendation with a Gut--Brain Explainable Structural Twin}

\author*[1]{\fnm{Yasamin} \sur{Moghaddas}}\email{ymoghaddas@uci.edu}

\author[2,3]{\fnm{Arshia} \sur{Ilaty}}\email{ailaty@uci.edu}

\author[4]{\fnm{Amir M.} \sur{Rahmani}}\email{amirr1@uci.edu}

\affil*[1]{\orgdiv{Department of Electrical Engineering and Computer Science}, \orgname{University of California, Irvine}, \orgaddress{\city{Irvine}, \state{CA}, \country{USA}}}

\affil[2]{\orgdiv{Donald Bren School of Information and Computer Sciences, and Computational Science Doctoral Program}, \orgname{University of California, Irvine}, \orgaddress{\city{Irvine}, \state{CA}, \country{USA}}}

\affil[3]{\orgdiv{Computational Science Research Center}, \orgname{San Diego State University}, \orgaddress{\city{San Diego}, \state{CA}, \country{USA}}}

\affil[4]{\orgdiv{Sue \& Bill Gross School of Nursing}, \orgname{University of California, Irvine}, \orgaddress{\city{Irvine}, \state{CA}, \country{USA}}}

\abstract{Gastrointestinal (GI) and mental-health (MH) symptoms are closely linked, and diet affects both, yet patients respond differently to the same food. Choosing a patient’s next food requires predicting both outcomes for foods the patient has not eaten. We propose DIGEST (DIet recommendation with a Gut-brain Explainable Structural Twin), an interpretable model that scores every food on a menu for both outcomes. A shared ridge model over named nutrient and FODMAP (fermentable oligo-, di- and monosaccharides and polyols) features predicts next-step symptoms, and an online ridge layer adapts it to each patient over the same food properties, using only earlier outcomes. Because real records lack outcomes for uneaten foods, we evaluate DIGEST on a synthetic benchmark with a sourced 36-food catalog, nutrient and FODMAP-component measurements where available, randomized logging, and oracle outcomes for every candidate. On 6,750 held-out patients in 45 cohorts, DIGEST matched the oracle-best food in 39.5\% of decisions, against 30.0–31.5\% for adapted DoFlow, G-Net, G-Transformer and Causal Transformer, and lowered expected regret by 37–43\% with 390 shared parameters instead of 27,000–81,000. The property-level patient layer drives the gain: a per-food patient layer was 9.2 points worse, and adding DIGEST’s layer to the neural baselines brought them within 0.6–1.6 points. A GI/MH weight learned from a few preference questions lowered regret further, and exact contrastive explanations show why one food is recommended instead of another. These simulation results show how the design behaves when its assumptions hold, not clinical effectiveness.}

\keywords{Personalized nutrition, Counterfactual prediction, Gut-brain axis, Irritable bowel syndrome, Interpretable machine learning, Food recommendation}

\maketitle

\section{Introduction}
\label{sec:intro}

Gastrointestinal (GI) and mental-health (MH) symptoms are closely linked. Anxiety and depression are common in irritable bowel syndrome (IBS)~\cite{zamani2019prevalence}, and each condition increases the risk of developing the other~\cite{koloski2012brain}. Diet can influence both: low-FODMAP diets alleviate IBS symptoms~\cite{halmos2014diet,staudacher2017diet}, while dietary improvement can reduce depressive symptoms~\cite{jacka2017smiles,firth2019effects}. However, responses to the same food vary substantially across individuals~\cite{zeevi2015personalized,berry2020predict}, which limits the effectiveness of population-level dietary advice.

Personalized dietary recommendation must answer a practical question: given a patient's current symptoms and history, which food should they eat next? This is hard for several reasons. Only the outcome of the consumed food is observed, so the alternatives are counterfactual. Individual dietary histories are sparse. GI and MH outcomes must be predicted together, because a food that eases one may worsen the other. Recommendations also must remain interpretable as the model adapts to each patient.

Existing approaches address these challenges only partially (Section~\ref{sec:related}). Personalized nutrition models primarily target metabolic outcomes and are usually fitted once, while food knowledge graphs capture population-level associations without adapting to individual responses. Neural counterfactual models, including G-Net, G-Transformer, Causal Transformer, and DoFlow~\cite{li2021gnet,xiong2024gtransformer,melnychuk2022causal,wu2026doflow}, predict outcomes under alternative treatments from longitudinal histories, but they were designed for small treatment sets and represent patient differences only implicitly through shared encoders.

We introduce DIGEST (DIet recommendation with a Gut-brain Explainable Structural Twin), an interpretable transition model that combines population-level prediction with sequential personalization. DIGEST represents foods using 16 nutrient and FODMAP descriptors and predicts next-step GI and MH outcomes for every food on the menu through a shared ridge model with 195 named features covering symptoms, context, baseline drivers, and food terms. An online patient-specific ridge layer then adjusts these predictions using only outcomes observed after earlier predictions. Because the correction acts on food properties rather than food identities, a reaction to one food also changes predictions for other foods that share its components, including foods the patient has not eaten. DIGEST also learns a patient-specific GI/MH weight from a few pairwise preference questions, attaches leverage-scaled split-conformal intervals with 90\% marginal coverage, and explains each recommendation with exact Shapley values that separate population and patient contributions.

Because real dietary records do not reveal outcomes for unconsumed foods, we construct a synthetic counterfactual benchmark with 36 foods characterized using USDA FoodData Central and published FODMAP measurements. Simulated patients exhibit heterogeneous food sensitivities and coupled GI/MH responses. Oracle outcomes are stored for every candidate food and used for evaluation rather than fitting predictive models.

Across 45 cohorts of 1{,}000 patients each (6{,}750 held-out patients, 195{,}750 decisions), DIGEST selected the oracle-best food in 39.5\% of decisions (95\% seed-cluster interval $[35.0,44.3]$), compared with 30.0--31.5\% for four adapted neural counterfactual baselines. Paired top-1 improvements ranged from 8.0 to 9.5 percentage points, with all intervals excluding zero. DIGEST also reduced expected regret by 37--43\% and factual prediction error by 21--26\%, with 390 shared parameters against 27{,}000--81{,}000 for the baselines. In a same-fit comparison, personalization improved top-1 agreement by 7.8 percentage points. A per-food patient layer on the same population model was 9.2 points worse than DIGEST's property-level layer, and adding DIGEST's layer to the neural baselines raised their top-1 agreement by 6.5 to 7.9 points, so sharing each outcome across foods through their composition is the main source of the gain. Therefore, our contribution is a closed-loop design for diet personalization.

\textbf{First}, DIGEST closes the loop between population learning and rapid patient adaptation. A shared model over named food properties is corrected after every logged outcome by a patient layer over the same properties, so each observation updates the predictions for every food, including foods the patient has never eaten.

\textbf{Second}, the same model makes each recommendation preference-sensitive, uncertainty-aware and explainable. A GI/MH weight learned from a few questions sets the trade-off; decision confidence, leverage and conformal intervals indicate when to defer to a clinician; and exact contrastive explanations answer the question a patient asks: why this food instead of that one?

\textbf{Third}, we build a counterfactual dietary benchmark with oracle outcomes for every candidate food. On it we compare DIGEST with four adapted neural baselines, a per-food personalization baseline, the neural baselines equipped with DIGEST's patient layer, and DIGEST's own ablations. 

Section~\ref{sec:related} reviews related work, Section~\ref{sec:method} presents the methodology and evaluation protocol, Section~\ref{sec:results} reports the results, and Sections~\ref{sec:discussion}--\ref{sec:limitations_future} discuss them and their limits.

\section{Related Work}
\label{sec:related}

\paragraph{Diet and the gut-brain axis.}
GI and MH symptoms often occur together. Anxiety and depression are common in irritable bowel syndrome (IBS)~\cite{zamani2019prevalence}. The link runs in both directions. In a 12-year cohort, psychological distress predicted new GI disorders, and GI disorders predicted new distress~\cite{koloski2012brain}. Reviews describe neural, immune, endocrine and microbial routes between the gut and the brain~\cite{mayer2011gut,cryan2019microbiota}. Diet acts on both ends of this axis. Low-FODMAP diets reduce IBS symptoms in controlled trials~\cite{halmos2014diet,staudacher2017diet}. Dietary improvement reduced depressive symptoms in the SMILES trial and in a meta-analysis of randomized trials~\cite{jacka2017smiles,firth2019effects}. A probiotic pilot in IBS lowered depression scores~\cite{pintosanchez2017probiotic}. Food can therefore move both symptom domains. These trials, however, compare a few fixed diet arms and report average effects. They usually analyze GI and MH outcomes separately. They do not recommend a patient what food to eat next.

\paragraph{Personalized elimination diets.}
In GI care, personalization usually takes the form of an elimination
diet. The low-FODMAP diet restricts all FODMAP groups and then
reintroduces them one at a time to find the groups a patient tolerates~\cite{halmos2014diet,staudacher2017diet}.
IgG-guided elimination removes foods selected by a blood test and reduced
IBS symptoms in a randomized trial~\cite{atkinson2004food}. Digital
programs now guide patients through personalized elimination and
reintroduction and report symptom improvement in IBS and inflammatory
bowel disease~\cite{jactel2022digital,jactel2022efficacy}. These approaches
are the closest clinical predecessors of DIGEST. They personalize by testing
foods or food groups in sequence, so each reintroduction informs only the
food tested, and they target GI symptoms alone. DIGEST instead learns from
every logged food, transfers that evidence to untested foods through shared
composition, and scores GI and MH outcomes together.

\paragraph{Personalized nutrition.}
Responses to the same food differ widely between people, and part of this variation is predictable. Zeevi et al. predicted postprandial glucose from glucose monitoring, microbiome and clinical data~\cite{zeevi2015personalized}. The approach replicated in a US cohort~\cite{mendesoares2019assessment}. The PREDICT study extended it to glucose and lipid responses in a UK and US cohort that included twins~\cite{berry2020predict}. A program built on such predictions improved cardiometabolic outcomes in a randomized trial~\cite{bermingham2024personalized}. Digital-twin systems apply similar ideas to type 2 diabetes~\cite{shamanna2020reducing}. Together, these studies make personalization a credible goal~\cite{ordovas2018personalised}. They have three limits for our problem. First, they target one metabolic endpoint, not coupled GI and MH symptoms. Second, they rely on dense baseline measurements that few patients have. Third, the personal model is usually fitted once and is not revised as new outcomes arrive.

\paragraph{Knowledge-driven food recommendation.}
Most food recommender systems optimize taste and preference. Health enters as a constraint or a re-ranking term~\cite{trattner2017food,min2020food}. Knowledge graphs add structure. FoodKG links recipes, ingredients and nutrients and supports constrained question answering~\cite{haussmann2019foodkg,chen2021personalized}. Other resources focus on mechanisms. FooDB and FoodAtlas catalog food chemicals and their literature evidence~\cite{foodb,naveja2018foodb,foodatlas2024,foodatlas2026} (DIGEST did not use compound-level measurements because they were incomplete and uneven across foods, thus rendering the compound measurements sparse). Food4healthKG and GENA link foods and nutrients to gut microbiota and mental disorders~\cite{fu2023food4healthkg,dang2023gena}. Language-model systems such as ChatDiet and personalized causal-graph reasoning use this kind of knowledge to generate and explain advice~\cite{yang2024chatdiet,yang2025pcgr}. These resources offer broad, interpretable coverage and a natural way to deliver advice. They also have clear limitations. Their edges encode population-level associations from the literature. They do not predict a specific patient's next GI or MH state, and they do not update from that patient's response. Their coverage is uneven; measured FODMAP values, for example, exist for only some common foods~\cite{liljebo2020presence}. Language models add a further risk, since they can produce fluent clinical answers that are incomplete or unsupported~\cite{singhal2023large}. Furthermore, an LLM's advice may not provide a directly comparable counterfactual ranking or quantify GI/MH trade-offs.

\paragraph{Counterfactual outcome prediction over time.}
Recommending a food is a sequential treatment decision: at each step, the model must predict outcomes under alternative foods given the patient's observed history. Classical approaches include g-computation~\cite{robins1986new}, which simulates outcomes using fitted transition models, and marginal structural models~\cite{robins2000marginal}, which address time-varying confounding through inverse probability weighting. Both depend on correctly specified parametric models. Neural approaches instead learn representations of patient histories, including recurrent marginal structural networks~\cite{lim2018forecasting}, counterfactual recurrent networks with adversarial balancing~\cite{bica2020estimating}, and models for irregularly sampled trajectories~\cite{schulam2017reliable,seedat2022continuous}.

We compare DIGEST against four representative neural methods: G-Net uses recurrent g-computation~\cite{li2021gnet}; G-Transformer uses Transformer-based g-computation~\cite{xiong2024gtransformer}; Causal Transformer combines treatment, outcome, and covariate streams through cross-attention and balancing~\cite{melnychuk2022causal}; and DoFlow uses causal continuous normalizing flows for counterfactual forecasting~\cite{wu2026doflow}. Like DIGEST, each scores candidate actions from a patient's history and trains on factual outcomes only. However, unlike DIGEST, they learn patient differences implicitly through shared neural representations, which could in principle capture delayed or nonlinear effects that a fixed feature basis would miss. Because our benchmark logs foods uniformly at random, treatment-selection confounding is absent, so the baselines' balancing mechanisms have no treatment-selection bias to remove. The comparison therefore focuses on outcome prediction and the use of patient history (Section~\ref{sec:design}).

These methods were primarily developed for small treatment spaces, most often tested on a tumor-growth simulator~\cite{geng2017prediction}, whereas DIGEST evaluates 36 foods characterized by their composition. We adapt all four baselines with candidate-conditioned prediction heads using the same 16 food descriptors, enabling an input-matched comparison. Unlike DIGEST, the adapted models have no explicit patient-specific food-response coefficients, and their neural architectures must learn from short individual histories of approximately 29 observed transitions. The comparison thus tests whether explicit food-property structure and online personalization offer advantages over learned history representations in this data-limited setting.

\paragraph{Sequential personalization from few observations.}
A complementary line of work adapts predictions from short individual histories using mixed-effects models~\cite{laird1982random}, recursive Bayesian updates~\cite{kalman1960new}, and linear contextual bandits~\cite{li2010contextual,agrawal2013thompson}. In mobile health, contextual bandits support just-in-time interventions such as HeartSteps~\cite{tewari2017ads,nahumshani2018justintime,liao2020personalized}, while N-of-1 trials and digital twins similarly emphasize individualized decisions~\cite{schork2015personalized,bjornsson2020digital}. These approaches support adaptation from limited observations, often through compact models with tractable uncertainty estimates.

Their applicability to food recommendation depends on how actions are represented. Per-arm models treat each food independently: observing bloating after an apple updates predictions for apples but not pears, despite their shared fructose and sorbitol content. A food-property model instead transfers information across foods through their common descriptors, including foods the patient has never consumed. This distinction matters when 36 candidate foods must be evaluated using only 29 transitions per patient. Although linear bandits can share information through action features, mobile-health applications such as HeartSteps~\cite{liao2020personalized,tewari2017ads} typically use features that describe the user's context rather than the action, and their objective is to learn an effective exploration policy rather than accurate outcome predictions for every candidate. DIGEST adopts the shared-feature principle but focuses on counterfactual outcome prediction for every candidate, using online ridge regression to make patient-specific adaptation explicit and interpretable.

\paragraph{Evaluating recommendations without counterfactual outcomes.}
Observational data reveal only the outcome of the action that was taken~\cite{holland1986statistics}. Recommendation quality therefore cannot be scored from real records alone. Longitudinal diet and symptom resources such as AI4FoodDB and the IBS multi-omics cohort record factual intake and outcomes only~\cite{romerotapiador2023ai4fooddb,mars2020longitudinal}. Causal inference has instead relied on semi-synthetic benchmarks with known potential outcomes~\cite{hill2011bayesian,geng2017prediction}. To our knowledge, no such benchmark exists for food choice. None combines a sourced food catalog, coupled GI and MH outcomes, and true outcomes for every menu item at every decision.

\paragraph{Research gap and our approach.}
Each line of work solves part of the problem. Trials show that diet affects both GI and MH symptoms. Personalized nutrition shows that responses differ between individuals. Knowledge resources describe food mechanisms. Counterfactual sequence models predict outcomes under alternative treatments. To our knowledge, no existing approach does all of the following: predict a specific patient's next GI and MH outcomes for every food on a menu, adapt those predictions from the patient's own responses, and keep the adaptation inspectable. DIGEST targets this gap. It describes each food by sourced nutrient and FODMAP descriptors instead of a treatment index (Section~\ref{sec:synthetic_benchmark}). A population transition model scores all candidates for both outcomes (Section~\ref{sec:model}). An online ridge layer, refit before each decision from the patient's own history, then adapts these scores over named food properties rather than per food (Section~\ref{sec:patient}). We evaluate this design on a randomized-menu synthetic benchmark with true outcomes for every candidate (Section~\ref{sec:synthetic_benchmark}). DIGEST's candidate predictions could also serve as the quantitative layer that language-model dietary assistants query (Section~\ref{sec:decision}).

\section{Methods}\label{sec:method}

\subsection{Problem Formulation}\label{sec:setting}

Each patient has 30 observed time points and therefore 29 transitions. A
transition (decision) $t\in\{0,\ldots,28\}$ moves the patient from state
$s_{it}$ to state $s_{i,t+1}$; $i$ indexes patients and $t$ indexes
transitions. The state
\[
s_{it}=(s_{it,\GI},s_{it,\MH})\in(0,1)^2
\]
contains normalized GI and MH symptom
burdens generated by the simulator. One transition represents one
simulated food-selection interval and its subsequent change in GI and MH
state.

At decision time, the model observes the current state, a time-varying scalar
context $c_{it}$, and four static patient baseline drivers $d_i$. At each decision $t$, the simulator supplies a scalar context value
$c_{it}$ for patient $i$. It is generated as
\[
c_{it}\overset{\mathrm{iid}}{\sim}\mathcal{N}(0,0.6^2),
\]
independently across patients and time points. The benchmark assigns $c_{it}$ no specific clinical meaning; it serves as a generic, time-varying covariate that lets the transition model's predictions vary with the circumstances at a decision. It is available before the food is chosen and is not computed from the patient's symptom or food history. In DIGEST, it enters the shared-coefficient transition model as a main effect and through candidate-food-by-context interactions. The drivers are baseline GI abdominal pain, GI bloating, depressed mood, and stress descriptors. They are distinct from the current GI/MH state and from the time-varying context.

The fixed menu contains 36 foods. Each food $j$ has a 16-dimensional
per-serving descriptor $f_j$: nine nutrient features and seven quantitative
FODMAP-component features. A
\emph{FODMAP component} here means one separately represented category of
FODMAP carbohydrate, rather than total FODMAP content. The seven catalog categories are excess fructose, fructans, galacto-oligosaccharides (GOS), lactose, sorbitol, mannitol, and polyols whose subtype is unresolved. For food $j$, the 16-dimensional descriptor $f_j$ contains nine per-serving nutrient features and one per-serving value for each of these seven FODMAP components. The catalog also records a per-serving quantified FODMAP load $L_j$,
computed as the sum of available component measurements. When some
components are unquantified, it is only a partial sum and may not measure
the food's full FODMAP content.
DIGEST excludes this derived aggregate from both its population food-response
basis and its patient-response basis, using the 16 descriptors instead.
The simulator's feature matrix includes all 17 catalog features, including
$L_j$, so the simulator and DIGEST do not have identical food inputs.

The shared population model is fitted on factual transitions pooled from
training patients and then held fixed. It estimates common relationships
between current GI/MH burden, decision-time context, static baseline
drivers, food composition, and next-step outcomes. The same coefficients
are applied across patients, while predictions vary with their observed
inputs. A separate online-ridge patient layer adjusts residual food
responses from each patient's factual prefix before the current decision.

Let $H_{it}$ denote the information available before the food is logged at
decision $t$: factual transitions through $t-1$, current state and context,
static baseline drivers, and the online-ridge patient coefficient estimates.
For each candidate food $j$, DIGEST produces the predicted next-state burden
\begin{equation}
\hat p_{ijtq}
=
\widehat{\mathbb{E}}_{\mathrm{DIGEST}}\!\left[
s_{i,t+1,q}\mid H_{it},\,\text{candidate }j
\right],
\qquad q\in\{\GI,\MH\}.
\end{equation}
Predictions for all 36 candidates are made before the next outcome is
observed. The recommendation ranks foods by a weighted burden
\[
\widehat B^{(w)}_{ijt}
=
w\,\hat p_{ijt,\GI}+(1-w)\,\hat p_{ijt,\MH},\qquad w\in[0,1],
\]
where $w$ states how much the patient cares about GI relative to MH
symptoms. We distinguish three uses of this weight. The
\emph{benchmark weight} $w=0.5$ defines the oracle, and we write
$\widehat B_{ijt}=\widehat B^{(0.5)}_{ijt}$; all method comparisons use
it. A \emph{patient-specific weight} $w_i$ is the patient's true
preference, and its \emph{learned estimate} $\hat w_i$ comes from a few
preference questions (Section~\ref{sec:decision}); these two appear only
in the preference analyses of Section~\ref{sec:weights}.

In the simulator, one food is logged uniformly at random at each transition.
The state that follows that logged food is the factual outcome, used for
training the population model or updating the patient's response
coefficients. Outcomes for the other candidate foods are counterfactual for
that trajectory. The simulator stores noise-integrated expected outcomes
for all candidate foods in a separate oracle file, used for evaluation only;
oracle outcomes and hidden patient parameters are not used for fitting,
hyperparameter selection, or factual-history updates.

\subsection{DIGEST Architecture Overview}\label{sec:arch}

DIGEST separates what is shared from what is patient-specific. The shared population model is a 195-feature action-centered ridge transition with separate GI and MH coefficient vectors. It uses the current state, time-varying context, and four baseline drivers, together with named food descriptors represented by linear, positive-part, squared, pairwise, and food-by-context terms. The patient layer is an additive online-ridge correction over the 16 menu-centered food descriptors, estimated from that patient's factual history.

\begin{figure*}[t]
    \centering
    \includegraphics[width=\textwidth]{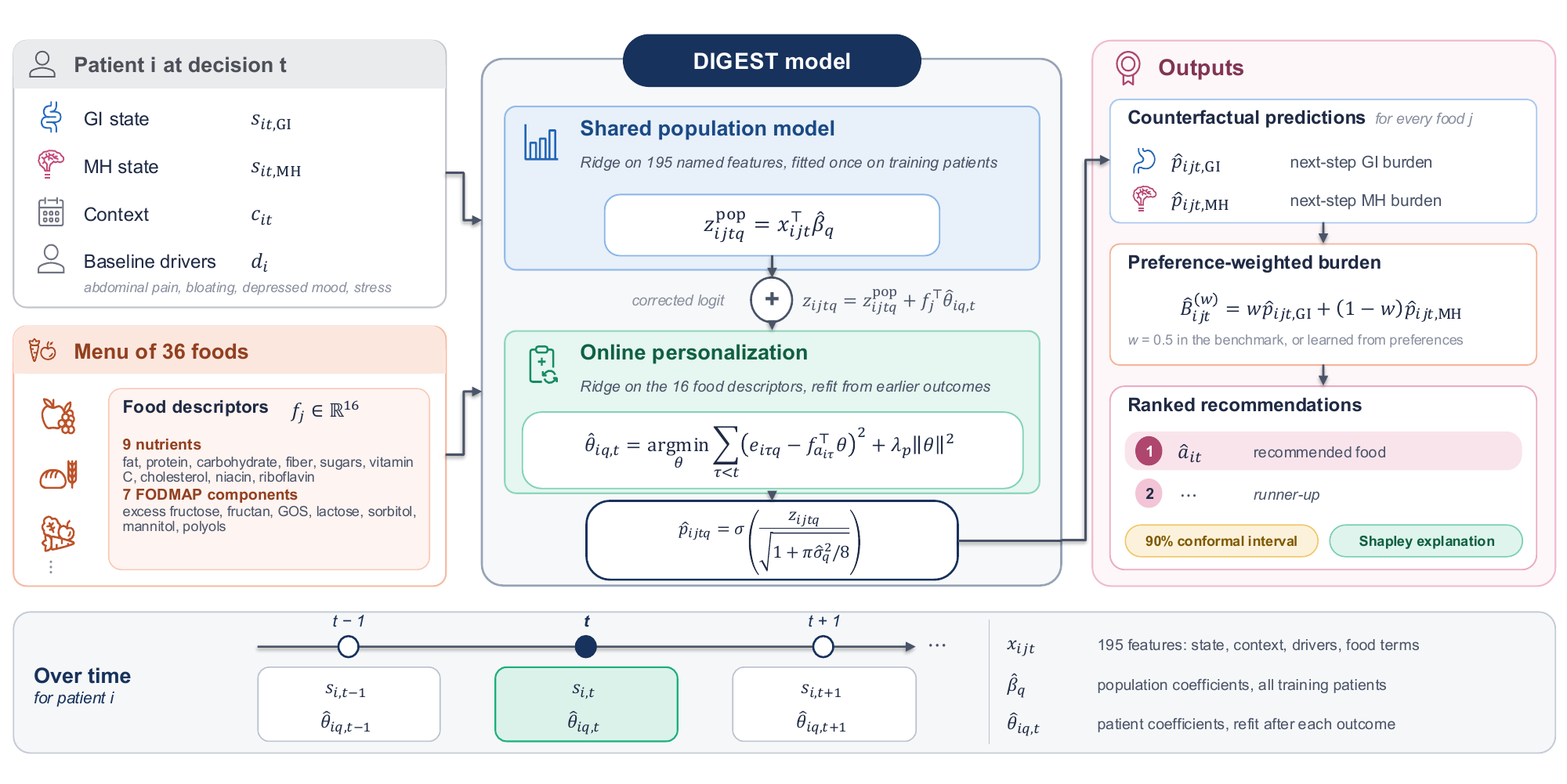}
    \caption{Overview of the DIGEST architecture. A shared population model predicts gastrointestinal (GI) and mental-health (MH) outcomes from patient states, contextual information, baseline drivers, and food descriptors. An online ridge layer personalizes these predictions using previously observed patient outcomes. DIGEST evaluates all candidate foods, combines predicted GI and MH burdens according to patient preferences, and ranks foods accordingly. The patient-specific coefficients are updated as new factual outcomes become available.}
    \label{fig:gbdt_architecture}
\end{figure*}

Figure~\ref{fig:gbdt_architecture} shows the flow at one decision. The predictor uses the 16 menu-mean-imputed food descriptors, current observed state, context, and four baseline drivers. Catalog missingness masks are not model inputs (Section~\ref{sec:model}). The population fit is shared, and the patient correction uses only the individual's factual prefix.

\begin{table}[t]\centering
\begin{tabular}{@{}>{\raggedright\arraybackslash}p{\dimexpr0.188\linewidth-2\tabcolsep\relax}>{\raggedright\arraybackslash}p{\dimexpr0.260\linewidth-2\tabcolsep\relax}>{\raggedright\arraybackslash}p{\dimexpr0.234\linewidth-2\tabcolsep\relax}>{\raggedright\arraybackslash}p{\dimexpr0.299\linewidth-2\tabcolsep\relax}@{}}\toprule
Component & Inputs & Parameters & Estimated from\\\midrule
Population model & 195 features (11 shared, 184 food) & 195 ridge coefficients per head & factual training transitions; frozen at test\\
Patient layer & 16 centered food descriptors & $\hat\theta_{iq,t}\in\R^{16}$ per patient and head & the patient's own factual prefix\\
Probability mapping & corrected logits & residual variance $\hat\sigma^2_q$ per head & factual training residuals\\
Decision rule & GI/MH probabilities & GI/MH weight $w$ & fixed at $w=0.5$ in the benchmark; optionally learned per patient from preference answers\\
Uncertainty & patient-layer leverage & conformal half-widths per head & factual validation residuals\\
Explanation & fitted coefficients & none (closed form) & none\\\bottomrule
\end{tabular}
\caption{Components of DIGEST.}\label{tab:components}
\end{table}

\paragraph{Order of operations.}
At each decision: (1) predict outcomes for all 36 candidates; (2) observe the logged food and its next-state outcome; and (3) update the online-ridge patient correction using the expanded factual prefix for the next decision. The current transition never informs its own candidate predictions.

\subsection{Population Transition Model}\label{sec:model}

\paragraph{Food descriptors and missing FODMAP values.}
DIGEST represents each candidate food by 16 standardized, menu-centered features: nine nutrients (fat, protein, carbohydrate, fiber, sugars, vitamin~C, cholesterol, niacin, and riboflavin) and seven FODMAP
components. Unavailable component values are imputed to their menu mean, equivalent to zero after
standardization. The catalog records a missingness mask, but the DIGEST predictor does not use it; the mask is used only in a separate sensitivity analysis. DIGEST also excludes the catalog's quantified FODMAP load, a potentially partial sum of available components, from its population and patient food-response features.

All evaluated methods receive the same 16 food descriptors, scalar context, and four baseline drivers, supporting an input-matched comparison. The simulator additionally uses the catalog’s quantified FODMAP load, a partial sum when component values are missing; this provides a modest difference between simulator and model inputs. Catalog construction and sources are described in Section~\ref{sec:synthetic_benchmark}.

\paragraph{Features.}
For patient $i$ at decision $t$, let
$\ell_{it}=\operatorname{logit}(s_{it})\in\mathbb{R}^2$ be the component-wise logit of the current GI/MH state, and let $c_{it}$ be the scalar decision-time context and
$d_i\in\mathbb{R}^4$ the static baseline drivers.

The observed GI and MH burdens summarize the patient's condition at the start of the decision; both are supplied to each outcome head, including their product to represent their current joint configuration. The generic scalar context may explain decision-to-decision outcome variation not
captured by symptoms or food composition, and its contribution is learned from factual rows. The four baseline drivers provide stable patient-level information without introducing a separate population coefficient vector for every patient.

The shared, food-invariant feature block is
\begin{equation}
u_{it}
=
[1,\ \ell_{it},\ \tanh(\ell_{it}),\
  \ell_{it,\GI}\ell_{it,\MH},\ c_{it},\ d_i]
\in\mathbb{R}^{11}.
\end{equation}
It contains an intercept, current symptoms on the logit scale, bounded
nonlinear transforms of those logits, a GI--MH state product, scalar context, and four baseline drivers. These terms are common to all candidate foods at a given decision.

For candidate food $j$, DIGEST constructs a 184-dimensional
food-dependent feature vector:
\begin{equation}
v_{ijt}
=
\operatorname{concat}\!\left(
f_j,\,
(f_j)_+,\,
f_j\odot f_j,\,
c_{it}f_j,\,
\{f_{jk}f_{jr}\}_{1\leq k<r\leq16}
\right)\in\mathbb{R}^{184},
\end{equation}
where $f_j\in\mathbb{R}^{16}$ is the standardized, menu-centered food
descriptor, $(f_j)_+$ applies $\max(x,0)$ elementwise, and $\odot$
denotes elementwise multiplication. The five blocks represent the
descriptors, their positive parts, their squares, their interactions
with context, and all 120 pairwise descriptor products.

DIGEST omits food-by-state interactions because the available factual data provide limited evidence for estimating food effects across symptom states. It omits exposure-memory features because the simulator's exposure state is hidden and unavailable to the model. Current state still enters through the shared feature block $u_{it}$, while context-dependent food contrasts are captured by $c_{it}f_j$. The feature map is nonlinear in food descriptors but linear in its fitted coefficients.

At each decision, the model constructs $v_{ijt}$ for all 36 menu foods using the same state, context, and baseline drivers, then centers each food-dependent feature across the menu:
\begin{equation}
\tilde v_{ijt}
=
v_{ijt}-\frac{1}{36}\sum_{k=1}^{36}v_{ikt},
\qquad
x_{ijt}=\operatorname{concat}(u_{it},\tilde v_{ijt})
\in\mathbb{R}^{195}.
\end{equation}
At each decision, $\tilde v_{ijt}$ shows how food $j$ differs from the average of all 36 menu foods on each food feature. The shared vector $u_{it}$ describes the patient's current state, context, and baseline drivers; it is the same for every candidate food at that decision. The model combines these shared and food-specific features using coefficients fitted on factual training transitions. Its food terms describe predicted
differences between menu options, not causal effects. A separate patient layer adjusts predictions using that patient's factual history. Before validation and test, the 195 design features are standardized using means and scales from factual training transitions.

\paragraph{Population-model ridge fit.}
This stage learns one shared set of coefficients from transitions where the food and next symptoms were actually observed. At each decision, it applies those coefficients to all 36 candidate foods, then uses the patient’s observed history to adjust the predictions.
Let $\mathcal{T}_{\mathrm{train}}$ be the patient-transition pairs in the training split. At each pair $(i,t)$, the model constructs one 195-dimensional design row $x_{ijt}$ for each candidate food $j$,
combining the shared patient-and-time features with that candidate's menu-centered food features. If $a_{it}$ is the food actually logged, the factual design row used for fitting is
\[
x^{\mathrm{fact}}_{it}=x_{i,a_{it},t}\in\mathbb{R}^{195}.
\]

For feature column $r$, let $\mu_{x,r}$ and $\sigma_{x,r}$ be its mean and standard deviation across these factual training rows. The standardized design is
\[
x^{\mathrm{std}}_{ijt,r}
=
\frac{x_{ijt,r}-\mu_{x,r}}{\max(\sigma_{x,r},0.05)}.
\]
The intercept column is handled specially: its mean is set to zero and its scale to one. The training-row means and scales are then held fixed for validation and test data. This standardization is distinct from the candidate-menu centering used to construct the food-dependent features.

For each outcome head $q\in\{\GI,\MH\}$, define the factual training target
\[
z_{itq}
=
\logit\!\left(
\clip(s_{i,t+1,q},10^{-5},1-10^{-5})
\right),
\]
where $s_{i,t+1,q}$ is the observed next GI or MH burden. Let $\beta_q\in\mathbb{R}^{195}$ be the population coefficient vector
for outcome head $q$, with $\beta_{q,\mathrm{int}}$ denoting its intercept coefficient. The population model's candidate-specific logit is
\[
z^{\mathrm{pop}}_{ijtq}
=
(x^{\mathrm{std}}_{ijt})^\top\beta_q.
\]
 The coefficient vector is estimated by ridge
regression on factual rows:
\[
\hat\beta_q
=
\argmin_{\beta_q}
\sum_{(i,t)\in\mathcal{T}_{\mathrm{train}}}
\left[
z_{itq}-
(x^{\mathrm{std}}_{i,a_{it},t})^\top\beta_q
\right]^2
+
\lambda\sum_{r\ne\mathrm{int}}\beta_{q,r}^2
+
10^{-6}\beta_{q,\mathrm{int}}^2.
\]
Here, $\lambda$ is the population ridge penalty. It is selected jointly with the online-ridge patient penalty from their prespecified grids using factual validation probability MSE. The intercept coefficient $\beta_{q,\mathrm{int}}$ receives penalty $10^{-6}$; all other
coefficients receive penalty $\lambda$.

There are 195 coefficients per outcome head, or 390 in total. The GI and MH heads have separate coefficient vectors and use the same factual design rows. Only the logged food's row and observed outcome enter the population fit; outcomes for unlogged candidate foods are not used. At prediction time, the fitted population coefficients are applied to a separately constructed feature row for each menu food. After adding the patient correction, predicted logits are converted to probabilities with the logistic--normal mapping of
Equation~(\ref{eq:probit}) in Section~\ref{sec:patient}.

\paragraph{Why ridge on engineered features.}
Engineered features let a linear model represent nonlinear food responses and interactions between food descriptors. Because these features can be correlated, ridge regression shrinks their coefficients to reduce overfitting and stabilize predictions. This gives the model a richer response shape while keeping estimation convex.

\paragraph{Why these transformations.}
Positive-part and squared terms allow nonlinear relationships between food descriptors and outcomes. Pairwise products represent combinations of food attributes, while food-by-context terms allow predicted differences between foods to vary with context. DIGEST omits food-by-state and FODMAP-by-state interactions; current state remains available to both outcome heads as a shared predictor.

\subsection{Patient-Specific Adaptation}\label{sec:patient}

The shared model already gives patient-dependent predictions through current symptoms, baseline drivers, and context. Online-ridge
personalization adds a patient-specific correction for residual
food-response differences. Before decision $t$, the model compares each of the patient's previously observed outcomes with the population prediction for the food actually logged. For outcome
$q\in\{\GI,\MH\}$, the logit-scale residual at an earlier decision
$\tau<t$ is
\[
e_{i\tau q}
=
\operatorname{logit}\!\left(
\operatorname{clip}(s_{i,\tau+1,q},10^{-5},1-10^{-5})
\right)
-z^{\mathrm{pop}}_{i,a_{i\tau},\tau,q},
\]
where $a_{i\tau}$ is the food logged at decision $\tau$.

The model fits these residuals against the corresponding 16-dimensional food descriptors $f_j$. These are the standardized, menu-centered catalog descriptors, not columns of the separately standardized 195-dimensional population design, and the same vectors are used to fit the correction, to apply it to every candidate and to compute the leverage of Section~\ref{sec:uncertainty}.  Let $\theta_{iq,t}\in\mathbb{R}^{16}$ denote the patient-specific coefficient vector for outcome $q$ at decision $t$, estimated from transitions observed before $t$. It maps food descriptors to the patient-specific correction in logit-scale residuals:
  \begin{equation}
  \hat\theta_{iq,t}
  =
  \arg\min_{\theta\in\mathbb{R}^{16}}
  \left\{
  \sum_{\tau<t}
  \left(e_{i\tau q}-f_{a_{i\tau}}^\top\theta\right)^2
  +\lambda_p\|\theta\|_2^2
  \right\},
  \end{equation}
where $\lambda_p>0$ is the patient ridge penalty. With no prior transitions, as at $t=0$, the correction is zero. After the current logged food and outcome are observed, that transition is added to the history used for the next decision.

For candidate food $j$, the corrected logit is
\begin{equation}
z_{ijtq}
=
z^{\mathrm{pop}}_{ijtq}
+f_j^\top\hat\theta_{iq,t}.
\end{equation}
GI and MH have separate patient coefficient vectors; the population
coefficients remain fixed. The correction is linear in the 16 food
descriptors and does not model patient-specific state dynamics,
nonlinear food responses, or state/context interactions. Because the descriptors can be correlated, its coefficients are conditional
predictive adjustments, not isolated or causal nutrient effects.
Corrected logits are converted to probabilities with a
logistic--normal (probit) approximation. Treating the next-step logit as
Gaussian with mean $z_{ijtq}$ and variance $\hat\sigma^2_q$,
$\mathbb E[\sigma(Z)]\approx\sigma\bigl(z/\sqrt{1+\pi\hat\sigma^2_q/8}\bigr)$,
so
\begin{equation}
\hat p_{ijtq}=\sigma\!\left(\frac{z_{ijtq}}{\sqrt{1+\pi\hat\sigma^2_q/8}}\right),
\qquad
\hat\sigma^2_q=\max\Bigl(\widehat{\operatorname{Var}}_{(i,t)\in\mathcal T_{\mathrm{train}}}\bigl[z_{itq}-z^{\mathrm{pop}}_{i,a_{it},t,q}\bigr],\,0.03\Bigr).
\label{eq:probit}
\end{equation}
The variance is the residual variance of the population fit on the
factual training transitions of head $q$, floored at 0.03, and it is
fixed at test time. The same mapping is used for personalized and
population-only predictions, for the factual MSE, for every
counterfactual candidate and for the conformal intervals. It is common
to all foods within a head, so it does not change the order of foods for
one outcome, but it pulls extreme probabilities toward 0.5 and so affects
the GI/MH trade-off in the burden. The patient coefficients
$\hat\theta_{iq,t}$ are point estimates: no posterior covariance is
maintained or propagated into $\hat p_{ijtq}$. Section~\ref{sec:uncertainty}
instead derives an analytical uncertainty proxy from the same ridge
system. For brevity we call $\hat p_{ijtq}$ a probability. It is the
predicted normalized symptom burden in $(0,1)$, the expected next state of
head $q$, not the probability of a binary event.

At each test decision, predictions for all 36 candidate foods are made
before the logged outcome is observed. Only the logged food and its outcome update the patient's history for the next decision.
\subsection{Recommendation Rule and Interpretability}\label{sec:decision}

\paragraph{Decision rule.}
Both outcome heads use the current observed state to score each candidate before the next factual outcome is available. For a GI weight $w\in[0,1]$, the recommendation minimizes the weighted burden:
\begin{equation}
\hat a_{it}
=
\arg\min_{j\in\{1,\dots,36\}}\widehat B^{(w)}_{ijt},
\qquad
\widehat B^{(w)}_{ijt}
=
w\,\hat p_{ijt,\GI}
+(1-w)\,\hat p_{ijt,\MH}.\label{eq:decision}
\end{equation}
All comparisons of DIGEST with the baselines, the ablations and the
analyses of uncertainty and explanations fix the benchmark weight
$w=0.5$, which also defines the oracle. Only the preference analyses of
Section~\ref{sec:weights} replace it with the learned estimate
$\hat w_i$ described next. Because DIGEST predicts both heads for every
candidate, changing $w$ requires no refitting.

\paragraph{Learning the GI/MH weight.}
The weight is a preference, so symptom data do not identify it. The
benchmark oracle is also defined at $w=0.5$, so fitting $w_i$ to oracle
outcomes would leak the evaluation target. DIGEST instead learns $w_i$
from preference feedback. Each question shows the patient two outcome
profiles $A=(A_\GI,A_\MH)$ and $B=(B_\GI,B_\MH)$ and asks which one the
patient would rather have. The profiles are drawn from the patient's own
predicted candidate outcomes, so they are realistic for that patient.
Answers follow a logistic choice model on the weighted burden,
\begin{equation}
\Pr(\text{prefer }A\mid w)=\operatorname{logistic}\!\left(\frac{\bigl[wB_\GI+(1-w)B_\MH\bigr]-\bigl[wA_\GI+(1-w)A_\MH\bigr]}{\tau}\right),
\end{equation}
with choice noise $\tau=0.03$ on the burden scale. A Beta(2,2) prior on a
201-point grid over $[0,1]$ is updated with the $k$ answers, and the
posterior mean $\hat w_i$ is the learned estimate that replaces $w=0.5$
in Equation~(\ref{eq:decision}). With no answers, $\hat w_i=0.5$.

\subsection{Uncertainty Quantification}\label{sec:uncertainty}

\paragraph{Decision confidence and leverage.}
DIGEST reports two uncertainty signals. The first is decision confidence,
the predicted burden margin between its first and second choice. The
second is the leverage of the patient layer for candidate $j$,
\begin{equation}
h_{ijt}=f_j^\top\bigl(F_{i,<t}^\top F_{i,<t}+\lambda_pI_{16}\bigr)^{-1}f_j,
\end{equation}
where
\[
F_{i,<t}=\begin{bmatrix} f_{a_{i0}}^\top\\ \vdots\\ f_{a_{i,t-1}}^\top\end{bmatrix}\in\mathbb{R}^{t\times16}
\]
stacks the descriptors of the foods the patient logged before decision $t$.
At $t=0$ the history is empty and $h_{ij0}=\|f_j\|^2/\lambda_p$. Leverage is
computed from the same 16 menu-centered descriptors used to fit and
apply the patient correction, and it can be evaluated for any candidate.
We use two versions: the leverage of the \emph{recommended} food, which
measures how much evidence supports the recommendation, and the leverage
of the \emph{logged} food, which scales and stratifies the interval for the
factual outcome that is actually observed. Leverage is an analytical, ridge-based
uncertainty proxy. It equals the posterior variance of the correction
$f_j^\top\theta_{iq}$, divided by $\sigma^2$, only under an auxiliary
Bayesian model with Gaussian residuals of variance $\sigma^2$ and prior
$\theta_{iq}\sim\mathcal N(0,\sigma^2\lambda_p^{-1}I_{16})$, whose posterior
mean is the online-ridge estimate. DIGEST does not maintain this posterior;
it uses $h_{ijt}$ only to rank decisions by uncertainty and to scale the
conformal intervals below. Leverage is high when the patient's history
contains little evidence about foods with descriptors like $f_j$, for
example at cold start or for foods unlike any the patient has logged.

\paragraph{Split-conformal intervals.}
Following split (inductive) conformal prediction~\cite{papadopoulos2002inductive,lei2018distribution},
for each cohort and head the absolute factual residuals
$|\hat p_{i,a_{i\tau},\tau,q}-s_{i,\tau+1,q}|$ of the validation patients
give the half-width $\hat q_q$ at level $\lceil(n+1)(1-\alpha)\rceil/n$,
with $\alpha=0.1$ and $n$ validation transitions. The standard interval is
$\hat p_{ijtq}\pm\hat q_q$. The leverage-scaled interval divides the
validation residuals by $\sqrt{1+h}$ before taking the quantile $\tilde q_q$
and returns $\hat p_{ijtq}\pm\tilde q_q\sqrt{1+h_{ijt}}$, because under
the auxiliary model above the predictive standard deviation is
proportional to $\sqrt{1+h}$. The scaling is a heuristic choice of
nonconformity score. Split-conformal calibration assures marginal
coverage only when calibration and test residuals are exchangeable. Here
transitions within a patient are dependent and the patient layer changes
with the history, so the 90\% level is a target instead of a formal
finite-sample guarantee; we report the coverage actually observed on the
test patients, overall and by subgroup. Both intervals are
computed before the outcome is observed. They also support
selective recommendation: a clinician can act on confident
recommendations and review the rest.

\subsection{Explanations}\label{sec:explain}

\paragraph{Interpretable structure.}
The model is interpretable in the sense that each candidate prediction can be traced to named terms in an explicit feature map. On the logit scale, the population prediction is a sum of contributions from shared state, context, and baseline-driver features and from food-descriptor features. The latter are represented by named linear, positive-part, squared, pairwise, and food-by-context terms, with menu-centering expressing candidate effects relative to the 36-food menu. The personalized adjustment is also explicit:
$\sum_{k=1}^{16}f_{jk}\hat\theta_{iq,t,k}$ shows how each named descriptor contributes to that candidate's patient-specific logit correction. The online-ridge equation shows how the patient's factual history determines these correction coefficients. 

\paragraph{Exact Shapley explanations.}
Explanations are computed for each head's logit $z_{ijtq}$ at a fixed
decision, where the shared block $u_{it}$, the context and the patient
coefficients are fixed. We use interventional Shapley \cite{lundberg2017unifiedapproachinterpretingmodel} values with the 36
menu foods as the background: for a coalition $S$ of descriptors, the
value is $v_{jq}(S)=\frac1{36}\sum_{m=1}^{36}z_q(f_{j,S},f_{m,\bar S})$,
the logit when the descriptors in $S$ take food $j$'s values and the rest
take the values of each menu food in turn, averaged over the menu. Every
column of the food block depends on one descriptor (linear, positive-part,
squared and food-by-context terms) or on two (pairwise products), and
each is centered by its own menu mean. For a single-descriptor column,
the whole contribution goes to that descriptor. For a pairwise column
$g=f_kf_r-\overline{f_kf_r}$, the descriptors $f_k$ and $f_r$ have menu
mean zero, so $v(\{k\})=v(\{r\})=-\overline{f_kf_r}$, $v(\emptyset)=0$ and
$v(\{k,r\})=g$. The two descriptors are therefore symmetric and each
receives $g/2$, whether or not they are correlated over the menu. Summing
over columns gives the closed form
\begin{equation}
\phi_{ijtqk}=\sum_{c\in\mathcal S_k}\frac{\hat\beta_{qc}}{\sigma_{x,c}}\tilde v_{ijt,c}
+\frac12\sum_{r\neq k}\frac{\hat\beta_{q,(kr)}}{\sigma_{x,(kr)}}\tilde v_{ijt,(kr)}
+f_{jk}\hat\theta_{iq,t,k},
\end{equation}
where $\mathcal S_k$ are the four single-descriptor columns of $k$ and
$(kr)$ is the pairwise column of $k$ and $r$. The values sum exactly to
the food's logit minus the menu-average logit and split into a
population part and a patient part. The closed form agrees with
brute-force evaluation of this value function over all $2^{16}$
coalitions and with the \texttt{shap} exact explainer
(Section~\ref{sec:explain_results}).

These are exact Shapley values for the GI and MH logits only. The
recommendation is made on the probability-scale burden, which is
nonlinear in the logits, so we explain the choice of food $A$ over food $B$
with a separate additive decomposition rather than with Shapley values of
the burden: within each head, the probability difference
$\hat p_{iAtq}-\hat p_{iBtq}$ is split across descriptors in proportion to
their logit-scale differences $\phi_{iAtqk}-\phi_{iBtqk}$ (the rescale
rule), and the weighted head contributions are added. These contrastive
contributions sum exactly to the burden difference, but they follow the
rescale convention and are not Shapley values of the burden. 

Coefficients and attributions remain conditional predictive
associations, not identified causal effects. Correlated descriptors, such
as riboflavin and lactose in dairy foods, can share credit, so a named
contribution describes the model's decomposition rather than an isolated
nutrient effect.

\subsection{Synthetic Benchmark Construction}
\label{sec:synthetic_benchmark}

Real-world dietary records contain outcomes only for consumed foods,
preventing direct evaluation of counterfactual recommendations.
We therefore construct a synthetic benchmark that generates
longitudinal gastrointestinal (GI) and mental-health (MH)
trajectories while providing oracle expected outcomes for every
candidate food. The benchmark enables evaluation of complete food
rankings without exposing counterfactual outcomes during model
fitting or selection. 

\paragraph{Food catalog and patient characteristics.}
The benchmark contains 36 foods with specified serving sizes.
Nutrient values are obtained from USDA FoodData Central Standard
Reference Legacy~\cite{usda2018srlegacy}, while quantitative FODMAP values
are drawn from published measurements where available.
Unmeasured components remain missing in the source catalog
and are imputed to the fixed menu mean before standardization.

Each food is represented by 17 standardized features: nine
nutrients, seven FODMAP components, and an aggregate FODMAP
load calculated from available component measurements.
The aggregate is computed before imputation as the sum of the
measured components only: it is complete for 4 foods, a partial sum for
24, and itself missing, and then imputed to the menu mean, for the 8 foods
with no measured component. Because a partial sum is smaller than the
complete load, the aggregate carries some information about which
components are missing; the models, which receive only the 16 imputed
components, do not see this information.
Let $\mathbf{x}_j=[\mathbf{f}_j^\top,L_j]^\top
\in\mathbb{R}^{17}$, where $\mathbf{f}_j\in\mathbb{R}^{16}$
contains the nutrient and FODMAP descriptors and $L_j$
denotes the standardized aggregate load. The simulator uses
all 17 features, whereas DIGEST and the comparison models
receive only $\mathbf{f}_j$. The catalog missingness mask
and hidden simulator parameters are excluded from the primary
model inputs.

Synthetic patients are initialized by sampling GI/MH burdens
and 20 static baseline descriptors, with replacement, from
training-patient source templates. Source food logs and
longitudinal outcomes are not reused. Four baseline descriptors
(abdominal pain, bloating, depressed mood, and stress) are
available to the fitted models.

\paragraph{Patient heterogeneity and symptom dynamics.}
The simulator generates patient-specific food sensitivities,
baseline symptom effects, and GI-to-MH coupling. Three scenarios
control the strength of phenotype-dependent food responses:
No Predictive ($\gamma=0$), Weak ($\gamma=0.35$), and
Moderate ($\gamma=0.9$). Independent patient-level variation
remains present in all scenarios, including when $\gamma=0$.

At each decision, the next symptom state depends on the current
GI/MH burdens, a time-varying scalar context, the candidate
food descriptors, and a hidden two-dimensional exposure state.
Nonlinearity is introduced through 32 randomly parameterized
sinusoidal features, while patient-specific food-response
coefficients introduce heterogeneity. GI sensitivities to
FODMAP-derived features are constrained to be nonnegative.
The MH transition additionally depends on the realized
same-transition GI outcome through a patient-specific
coupling coefficient.

Independent Gaussian observation noise with standard deviation
$0.20$ is added on the logit scale before mapping outcomes
to $(0,1)$. After each factual transition, the hidden
exposure state is updated using the preceding exposure state, current symptoms, and logged food. This memory influences subsequent simulated outcomes but is not observed by DIGEST or the comparison models. The complete transition equations and parameter distributions are provided in Online Resource~1.

\paragraph{Randomized logging and counterfactual oracle.}
At every transition, one food is selected uniformly at random
from the 36-food menu, independently of the patient state,
context, hidden memory, and preceding actions:
\begin{equation}
    \Pr(a_{it}=j\mid\mathcal{H}_{it}^{\mathrm{sim}})
    =\frac{1}{36},
    \qquad j\in\{1,\ldots,36\},
\end{equation}
where $\mathcal{H}_{it}^{\mathrm{sim}}$ denotes the simulator
information available before the factual action.

Before the factual transition is realized, the simulator
computes the noise-integrated expected next outcome for
every candidate food:
\begin{equation}
    \mu^{\star}_{ijtq}
    =
    \mathbb{E}_{\epsilon}
    \left[
        s_{i,t+1,q}
        \mid
        a_{it}=j,\,
        s_{it},c_{it},g_{it},
        \mathbf{b}_{i},\boldsymbol{\delta}_{i},
        \kappa_i
    \right],
    \label{eq:oracle_expected_outcome}
\end{equation}
where $q\in\{\mathrm{GI},\mathrm{MH}\}$, $g_{it}$ is the
hidden exposure state, and the remaining patient-specific parameters govern baseline effects, food sensitivities, and GI-to-MH coupling. Expectations are approximated using order-8 Gauss--Hermite quadrature over the two independent observation-noise terms (64 weighted point pairs).

Only the randomly logged food produces an observed factual
transition. Oracle outcomes for all candidate foods are
stored separately and used exclusively for evaluation.

\paragraph{Benchmark cohorts and data splits.}
Each synthetic patient has 30 observed symptom states and 29 factual
transitions. The benchmark contains 45 cohorts: 15 simulator seeds
(303101--303115), each run under the three patient-response scenarios.
Every cohort has 1{,}000 patients, split into 700 training, 150
validation and 150 test patients, so the benchmark holds 31{,}500
training patients, 6{,}750 held-out test patients and 195{,}750 test
decisions. Patients are disjoint across the splits of a cohort.

All observed trajectories and oracle outcomes are saved
separately, preserving the distinction between information
available to the prediction models and counterfactual
ground truth used for scoring.

\subsection{Experimental Design and Baseline Adaptations}
\label{sec:design}

\paragraph{Cohorts and source profiles.}
A cohort is one simulator seed run under one patient-response scenario,
and each seed, with its three scenarios, forms one bootstrap cluster, so
all intervals rest on 15 clusters. Baseline and phenotype source rows are
sampled with replacement from 70 source templates before patients are
split. We verified for all 45 cohorts that every held-out patient shares
a source profile with at least one training patient. Response parameters,
food assignments, contexts and noise are drawn anew for every synthetic
patient, so trajectories and outcomes are never shared. Baseline and phenotype profiles are sampled from a fixed set of 70 source templates, with replacement, before patients are assigned to splits. Thus, held-out patients come from the same source-profile population as training patients, while their response parameters, food assignments, contexts, and noise are independently generated. This design tests whether models generalize to new patient trajectories drawn from the benchmark population. 

\paragraph{DIGEST fitting and selection.}
The evaluated model is DIGEST with online-ridge personalization.
Its 195-feature population model is fitted on factual training
transitions. For each cohort, the population ridge penalty is selected
from $\{10,100\}$ and the online-ridge personalization penalty from
$\{1,10,100,1000\}$ by joint minimization of factual validation
probability-scale MSE:
\begin{equation}
\mathrm{MSE}_{\mathrm{val}}
=
\frac{1}{2N_{\mathrm{val}}}
\sum_{(i,t)\in\mathrm{val}}
\sum_{q\in\{\GI,\MH\}}
\left(
\hat p_{i,a_{it},t,q}-s_{i,t+1,q}
\right)^2 ,
\end{equation}
where $N_{\mathrm{val}}$ is the number of factual patient-transition
pairs in the validation split.
The selected settings are cohort-specific. No counterfactual outcomes
enter this fitting or validation-selection step. 

\paragraph{Primary-contrast identification.}
For each cohort, the same-fit comparison reconstructs the
saved population fit using its already-selected population ridge penalty,
then scores candidate foods with the factual-prefix online-ridge patient
correction and with that correction set to zero. No penalty or other
hyperparameter is retuned between arms. Reconstructed personalized
predictions matched the saved predictions exactly (maximum absolute
difference $0$). Consequently, paired
same-fit differences isolate the predictive contribution of the patient
correction conditional on the selected population fit. By contrast, the
no-personalization ablation independently refits and selects the
population ridge penalty, and so compares two tuned pipelines.

\paragraph{Component ablations.}
Eight variants each remove or restrict one component of DIGEST: the patient
layer, the food-by-context, positive-part, squared or pairwise food terms,
all nonlinear food terms, the FODMAP descriptors, or the baseline drivers.
Every variant is refitted on each cohort and retuned on the same factual
validation patients, with the same grids as DIGEST.

\paragraph{Alternative personalization baselines.}
To test whether sharing information through food properties is what makes
personalization work, we add two families of baselines. The per-food patient layer keeps DIGEST's fitted population model but
replaces the 16-descriptor correction with a separate offset for each food,
$b_{ijq,t}=\sum_{\tau<t:\,a_{i\tau}=j} r_{i\tau q}/(n_{ij,t}+\lambda_f)$, where
$n_{ij,t}$ counts the patient's earlier logs of food $j$; foods the patient
has not logged receive no correction. The neural baselines with a
patient layer add DIGEST's online-ridge correction over the 16 descriptors
to each neural baseline, fitted to that baseline's own logit residuals.
Penalties are selected per cohort by factual validation MSE
($\lambda_f\in\{0.01,\dots,100\}$; $\lambda_p\in\{1,10,100,1000\}$).
We do not add a separate linear contextual bandit~\cite{li2010contextual,agrawal2013thompson}.
DIGEST's patient layer is the posterior mean of a linear-Gaussian bandit
over food features, and the per-food layer is the corresponding per-arm
model. Bandit algorithms add an exploration bonus or a posterior draw when
choosing actions to collect data. Here data are collected by randomized
logging and each recommendation is scored by its one-step regret, so an
exploration term could only raise expected regret. The greedy posterior mean is the appropriate comparator.

\paragraph{Baseline adaptations.}
The comparator run used the same 16 centered food descriptors, scalar
time context, four baseline drivers, factual histories, and
candidate-food interface. G-Transformer and G-Net did not use learned
food-identity embeddings. The logged action selected the factual
outcome contribution; for the Causal Transformer, it also supplied the
label for the factual treatment-discriminator loss. No
counterfactual outcome labels were supplied.

All four comparators were trained on every cohort's 700 training
patients and tuned on its 150 validation patients, and their test
predictions were saved before any oracle outcome was read. These comparator systems are
task-specific adaptations, not full reproductions of their upstream
methods. \textbf{DoFlow} uses its released continuous normalizing flow
(CNF) and recurrent neural network (RNN) components with an adapter that
maps the 16 food descriptors to dose and evidence channels; its
four-configuration grid uses finite flow sampling at prediction.
\textbf{G-Transformer} uses a Transformer history encoder and
\textbf{G-Net} a long short-term memory (LSTM) history encoder, each with
a candidate-conditioned outcome head. \textbf{Causal Transformer} uses our
implementation of its multi-stream causal attention,
representation-balancing and treatment-discriminator components, adapted
to this task.

Each comparator configuration
was trained once per cohort without replicate-seed search.

\subsection{Evaluation Metrics and Statistical Analysis}\label{sec:eval}

\paragraph{Metrics.}
Let $B^\star_{ijt}$ be the oracle equal-weight burden,
$a^\star_{it}=\argmin_j B^\star_{ijt}$ the oracle-best food,
and $\widehat{\mathcal S}_{it,k}$ the $k$ lowest-predicted-burden foods.
We report five metrics. \textbf{Top-1 oracle agreement} is the fraction
of decisions with $\hat a_{it}=a^\star_{it}$. \textbf{Top-$k$ shortlist
inclusion} ($k=3,5$) is the fraction of decisions with
$a^\star_{it}\in\widehat{\mathcal S}_{it,k}$. \textbf{Top-1 expected
oracle regret} is the mean of $B^\star_{i\hat a_{it}t}-B^\star_{ia^\star_{it}t}$.
\textbf{Factual probability mean squared error (MSE)} is the mean squared
error of the predicted next-outcome probabilities for the logged food,
averaged across the GI and MH heads and the test transitions.
Under a uniformly random ranking of 36 foods, expected top-1
agreement is $1/36=2.78\%$, top-3 shortlist inclusion is
$3/36=8.33\%$, and top-5 shortlist inclusion is $5/36=13.89\%$.
Random-ranking expected regret is not supplied because it would
require calculation from the oracle burdens. These ranking metrics
are simulator-specific diagnostics rather than clinical utilities.

\paragraph{Statistical analysis.}
Cohorts sharing a seed are not independent, so we use a paired percentile bootstrap over the 15 seed clusters with 10{,}000 resamples, keeping the three scenarios of a seed together, and report 95\% intervals with methods paired on identical cohorts and decisions. The primary contrast compares personalized and zero-correction predictions from the same fitted cohort-specific population model (Section~\ref{sec:samefit}), with no hyperparameter retuning between arms. The separately refitted no-personalization ablation is reported as a secondary comparison of independently tuned pipelines (Section~\ref{sec:ablres}).

\paragraph{Preference, uncertainty and explanation analyses.}

(i) \emph{GI/MH weight.} Every assumed weight
$w\in\{0,0.1,\dots,1\}$ is scored against every true weight on the same
grid, with oracle burdens recomputed at the true weight. To learn
weights, each test patient receives a latent weight
$w_i\sim\mathrm{Beta}(2,2)$ and answers $k\in\{0,1,2,3,5,10,20\}$
simulated questions under the choice model of Section~\ref{sec:decision}.
Recommendations use $\hat w_i$, regret is scored at the true $w_i$, and
the simulation is repeated five times. The preference model is an
assumption of this analysis, not a property of the benchmark.
(ii) \emph{Uncertainty.} Performance is stratified by current symptom
severity, by quintiles of decision confidence and leverage, by
patient-response scenario and by decision index. Interval coverage is
measured on the factual outcomes of test patients. Learning curves refit
the population model on nested subsets of 10 to 700 training patients
per cohort, with penalties reselected on the same validation patients.
(iii) \emph{Explanations.} Exact Shapley values are computed for the
recommended food and the runner-up at every test decision. The closed
form is compared with brute-force enumeration and the shap exact explainer, and with LIME \cite{ribeiro2016should} (5{,}000 samples, ten random seeds, three
settings) on 60 decisions.


\section{Results}\label{sec:results}

We evaluate DIGEST on the full benchmark of 45 cohorts (15 seeds $\times$ 3
scenarios, 6{,}750 test patients and 195{,}750 test decisions). We compare
it with four adapted neural counterfactual baselines, isolate the
contribution of online personalization, test each model component, report
computational cost, and assess preference learning, uncertainty
quantification and explanations. All intervals are 95\% bootstrap
intervals over the 15 seed clusters.

\subsection{Comparison with Adapted Baselines}
\label{sec:devres}

\begin{figure}[!htbp]
\centering
\includegraphics[width=\linewidth]{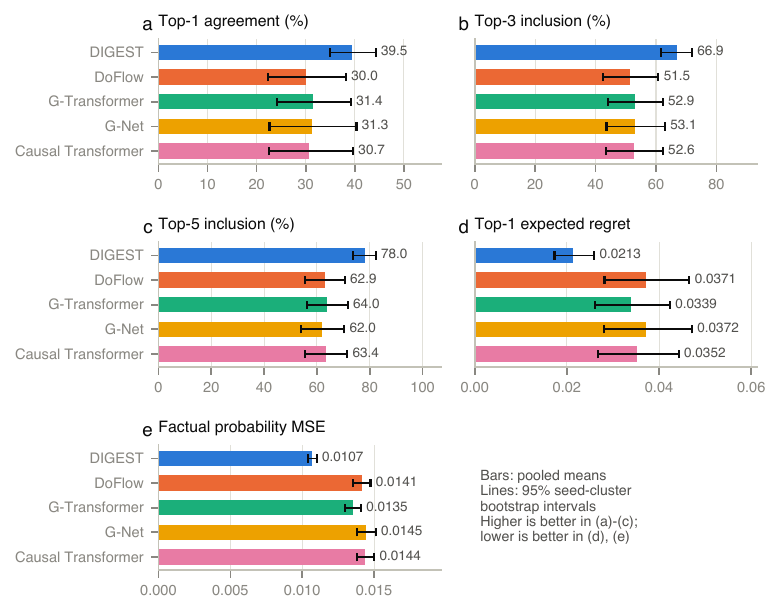}
\caption{Comparison of DIGEST and four adapted baselines on the 45 cohorts
(15 seeds $\times$ 3 scenarios, 6{,}750 test patients, 195{,}750
decisions). (a) Top-1 oracle agreement, (b, c) top-3 and top-5 inclusion
of the oracle-best food, (d) mean top-1 expected oracle regret, and (e)
factual next-outcome probability MSE. Bars are pooled means and lines are
95\% seed-cluster bootstrap intervals; the value of each bar is printed to
its right.}
\label{fig:development_primary_metrics}
\end{figure}

\paragraph{Overall performance.}
Figure~\ref{fig:development_primary_metrics} shows all five metrics.
DIGEST reaches the highest top-1 oracle agreement (39.49\%, 95\% CI
34.96--44.25\%), against 29.97--31.45\% for the baselines, a gain of 8.04
points over the strongest comparator, G-Transformer, and 9.51 points over
DoFlow. The gain is larger for shortlists: the oracle-best food is among
DIGEST's top three in 66.86\% of decisions (baselines 51.45--53.05\%) and
among its top five in 78.01\% (62.03--63.95\%). DIGEST also has the lowest
mean regret (0.0213 against 0.0339--0.0372, a 37.1--42.7\% reduction) and
the lowest factual probability MSE (0.01068 against 0.01352--0.01446), so the higher agreement comes with lower average decision cost instead of
only more exact matches.

\paragraph{Paired comparisons.}
Table~\ref{tab:dev-paired} gives paired differences. Every top-1, top-3,
regret and factual-MSE interval favors DIGEST, and none crosses zero.
Top-1 gains range from $+8.04$ points over G-Transformer to $+9.51$ over
DoFlow, and regret differences from $-0.0126$ against G-Transformer to
$-0.0159$ against G-Net. The comparison with G-Net has the least
separation for top-1 (lower bound $+2.98$ points).

\begin{table}[!htbp]
\centering
\caption{Paired seed-cluster differences, DIGEST minus each adapted
baseline. Values are means $\pm$ the half-width of the 95\% bootstrap
interval. Positive top-$k$ differences (percentage points) and negative
regret and MSE differences favor DIGEST. In each column, bold marks the
largest advantage of DIGEST and underline the second largest.}
\label{tab:dev-paired}
\setlength{\tabcolsep}{4pt}
\begin{tabular}{@{}lcccc@{}}
\toprule
Comparator & Top-1 (pp) & Top-3 (pp) & Regret & Factual MSE \\
\midrule
DoFlow & \textbf{+9.51}\,{\scriptsize$\pm$4.39} & \textbf{+15.41}\,{\scriptsize$\pm$4.64} & \underline{$-$0.0158}\,{\scriptsize$\pm$0.0056} & $-$0.0035\,{\scriptsize$\pm$0.0003} \\
G-Transformer & +8.04\,{\scriptsize$\pm$3.87} & +13.91\,{\scriptsize$\pm$4.49} & $-$0.0126\,{\scriptsize$\pm$0.0043} & $-$0.0028\,{\scriptsize$\pm$0.0003} \\
G-Net & +8.21\,{\scriptsize$\pm$5.14} & +13.80\,{\scriptsize$\pm$4.98} & \textbf{$-$0.0159}\,{\scriptsize$\pm$0.0058} & \textbf{$-$0.0038}\,{\scriptsize$\pm$0.0003} \\
Causal Transformer & \underline{+8.76}\,{\scriptsize$\pm$4.98} & \underline{+14.21}\,{\scriptsize$\pm$4.72} & $-$0.0138\,{\scriptsize$\pm$0.0050} & \underline{$-$0.0037}\,{\scriptsize$\pm$0.0003} \\
\bottomrule
\end{tabular}
\end{table}

\begin{figure}[!htbp]
\centering
\includegraphics[width=\linewidth]{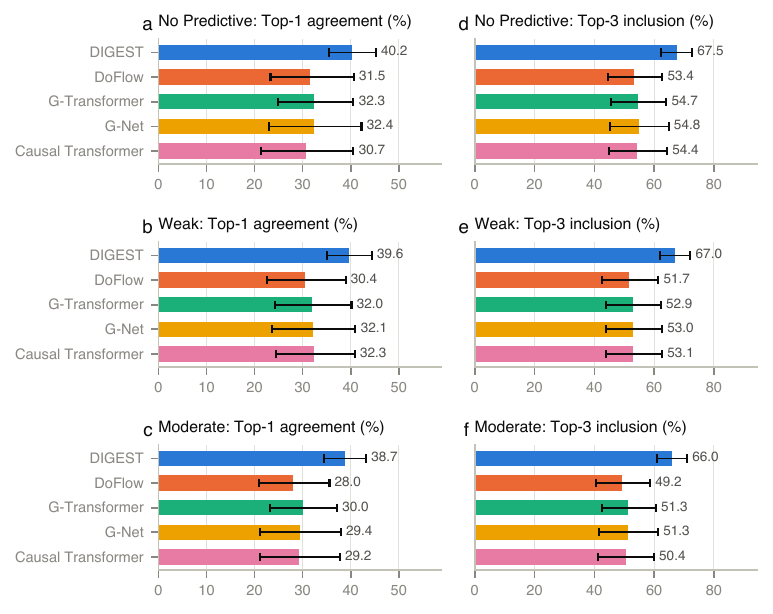}
\caption{Results by patient-response scenario. (a to c) Top-1 oracle
agreement and (d to f) top-3 inclusion of the oracle-best food under the
No Predictive, Weak and Moderate scenarios (15 cohorts and 65{,}250
decisions each). Bars are means and lines are 95\% seed-cluster bootstrap
intervals. DIGEST is highest in every scenario.}
\label{fig:development_by_scenario}
\end{figure}

\paragraph{Patient-response scenarios.}
DIGEST has the highest top-1 agreement in every scenario (40.2\%, 39.6\%
and 38.7\% for No Predictive, Weak and Moderate), ahead of the strongest
baseline in each scenario (G-Net 32.4\%, the Causal Transformer 32.3\% and
G-Transformer 30.0\%) by 7.8, 7.3 and 8.7 points. Top-3 inclusion follows
the same pattern (67.5\%, 67.0\% and 66.0\% against 54.8\%, 53.1\% and
51.3\% for the best baseline; Figure~\ref{fig:development_by_scenario}).

\begin{figure}[!htbp]
\centering
\includegraphics[width=\linewidth]{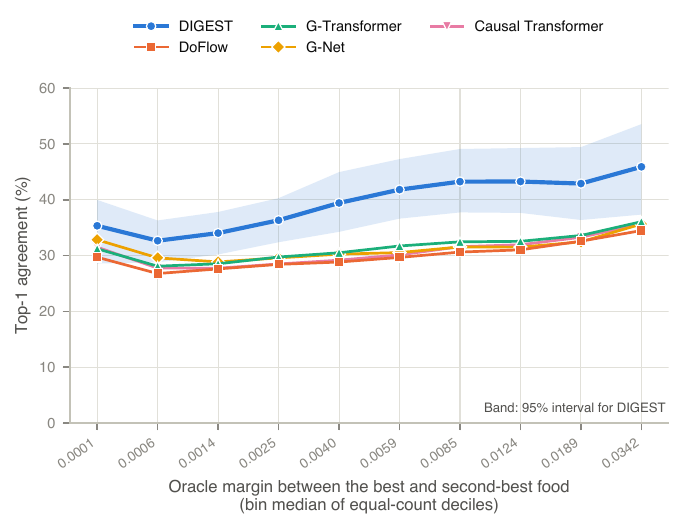}
\caption{Top-1 oracle agreement by the oracle margin between the best and
second-best food, in equal-count deciles of the 195{,}750 test decisions
(the axis shows each decile's median margin). The band is the 95\%
seed-cluster interval for DIGEST.}
\label{fig:development_oracle_margin}
\end{figure}

\paragraph{Oracle decision margin.}
DIGEST's top-1 agreement is above all four baselines in every equal-count
decile of the oracle margin between the best and second-best food. It is
lowest for near-ties (32.7--36.3\% in the four smallest-margin deciles)
and rises to 41.8--45.9\% in the five largest, where the best baseline
reaches 31.7--36.1\% (Figure~\ref{fig:development_oracle_margin}). Each
decile holds 19{,}575 decisions.

\subsection{Same-Fit Personalization Contrast}\label{sec:samefit}

To isolate patient adaptation, we compared DIGEST with the same
cohort-specific population model and its online-ridge correction set to
zero ($\hat\theta_{iq,t}=0$ at every decision), reusing each cohort's
selected population penalty and retuning neither arm. Table~\ref{tab:samefit-personalization}
shows that all five metrics favor personalization. Top-1 agreement is
higher by 7.80 points (95\% CI $+2.92$ to $+12.46$), top-3 inclusion by
14.68 points and top-5 inclusion by 13.65 points, and expected regret is
lower by 0.0121 ($-0.0169$ to $-0.0077$). Without its patient layer,
DIGEST (31.69\% top-1, 0.0334 regret) performs about as well as the best
baseline (31.45\%, 0.0339), so most of DIGEST's ranking advantage comes
from the patient correction. The separately
refitted no-personalization pipeline (Section~\ref{sec:ablres}) gives
nearly the same gap ($+7.79$ points, $-0.0121$ regret), because validation
selects the same population penalty in most cohorts.

\begin{table}[!htbp]
\centering
\setlength{\tabcolsep}{8pt}
\begin{tabular}{@{}lc@{}}
\toprule
Metric & Personalized $-$ population-only \\
\midrule
Top-1 agreement (pp) & $+7.80$\,{\scriptsize$\pm$4.77} \\
Top-3 inclusion (pp) & $+14.68$\,{\scriptsize$\pm$4.50} \\
Top-5 inclusion (pp) & $+13.65$\,{\scriptsize$\pm$3.57} \\
Top-1 expected regret & $-0.0121$\,{\scriptsize$\pm$0.0046} \\
Factual probability MSE & $-0.0039$\,{\scriptsize$\pm$0.0003} \\
\bottomrule
\end{tabular}
\caption{Paired same-fit contrast of DIGEST with factual-prefix
online-ridge personalization versus the identical fitted population model
with the patient correction set to zero. Values are means $\pm$ the
half-width of the 95\% seed-cluster bootstrap interval. Positive agreement
and shortlist-inclusion differences and negative regret and MSE
differences favor personalization.}
\label{tab:samefit-personalization}
\end{table}

\subsection{Where the Personalization Advantage Comes From}\label{sec:alternatives}

The same-fit contrast shows that DIGEST's patient layer drives most of its
gain. Two further comparisons ask why (Table~\ref{tab:alternatives}). The
first replaces the property-level patient layer with a per-food layer on
the same population model, so that a patient's outcome after one food
updates only that food. The second adds DIGEST's patient layer to each
neural baseline, so that the neural models also personalize over food
properties.

\paragraph{Sharing through food properties.}
The per-food layer improves on no personalization for shortlists and
regret (top-3 inclusion 55.88\% against 52.17\%, regret 0.0255 against
0.0334) but not for top-1 agreement (30.28\% against 31.69\%), because most
foods have been logged at most once by a patient. DIGEST's property-level
layer is better on every metric: top-1 agreement is higher by +9.21 points
(95\% CI +7.57 to +10.97), regret lower by 0.0041 and factual MSE lower by
0.0012, all with intervals excluding zero. Transferring each outcome
to every food through shared composition is therefore what makes
personalization effective with 29 transitions per patient.

\paragraph{A patient layer on the neural baselines.}
Adding DIGEST's patient layer to the neural baselines raises their top-1
agreement by 6.5 to 7.9 points, to 37.8--38.9\%, and lowers their regret to
0.0227--0.0233. Property-level personalization therefore helps whichever
model it corrects, and it accounts for most of the gap between DIGEST and
the original baselines. DIGEST remains best on ranking: its regret is lower
than every personalized neural model's (by 0.0014 to 0.0020, every interval
excluding zero), and its top-1 agreement is higher by 0.6 to 1.6 points
(interval excluding zero except against G-Net). DoFlow and G-Transformer
with the patient layer reach slightly lower factual MSE than DIGEST (by
0.0003 and 0.0001). DIGEST achieves this ranking with 390 population
coefficients instead of 27{,}000--81{,}000 parameters and with a
population model whose terms are themselves interpretable.

\begin{table}[!htbp]
\centering
\caption{Alternative ways to personalize, on the 45 cohorts. Values are
means $\pm$ the half-width of the 95\% seed-cluster bootstrap interval.
``$+$ patient layer'' adds DIGEST's 16-descriptor patient layer to a neural baseline; the per-food layer uses DIGEST's population model with a separate offset per food. Every patient layer is tuned on factual validation MSE. In each column,
bold marks the best value and underline the second best.}
\label{tab:alternatives}
\footnotesize
\setlength{\tabcolsep}{3pt}
\begin{tabular}{@{}lcccc@{}}
\toprule
Method & Top-1 (\%) & Top-3 (\%) & Regret & Factual MSE \\
\midrule
\textbf{DIGEST} & \textbf{39.49}\,{\scriptsize$\pm$4.65} & \textbf{66.86}\,{\scriptsize$\pm$5.10} & \textbf{0.0213}\,{\scriptsize$\pm$0.0043} & 0.0107\,{\scriptsize$\pm$0.0003} \\
\midrule
Per-food patient layer & 30.28\,{\scriptsize$\pm$4.94} & 55.88\,{\scriptsize$\pm$6.69} & 0.0255\,{\scriptsize$\pm$0.0046} & 0.0119\,{\scriptsize$\pm$0.0004} \\
DIGEST, no patient layer & 31.69\,{\scriptsize$\pm$8.62} & 52.17\,{\scriptsize$\pm$9.26} & 0.0334\,{\scriptsize$\pm$0.0084} & 0.0146\,{\scriptsize$\pm$0.0006} \\
G-Net $+$ patient layer & \underline{38.85}\,{\scriptsize$\pm$5.28} & \underline{66.34}\,{\scriptsize$\pm$5.81} & 0.0231\,{\scriptsize$\pm$0.0050} & 0.0107\,{\scriptsize$\pm$0.0004} \\
Causal Transformer $+$ patient layer & 38.04\,{\scriptsize$\pm$5.09} & 65.72\,{\scriptsize$\pm$5.46} & 0.0233\,{\scriptsize$\pm$0.0045} & 0.0107\,{\scriptsize$\pm$0.0003} \\
G-Transformer $+$ patient layer & 37.93\,{\scriptsize$\pm$4.46} & 65.19\,{\scriptsize$\pm$5.18} & 0.0229\,{\scriptsize$\pm$0.0047} & \underline{0.0106}\,{\scriptsize$\pm$0.0004} \\
DoFlow $+$ patient layer & 37.84\,{\scriptsize$\pm$4.51} & 65.07\,{\scriptsize$\pm$5.08} & \underline{0.0227}\,{\scriptsize$\pm$0.0046} & \textbf{0.0103}\,{\scriptsize$\pm$0.0003} \\
\bottomrule
\end{tabular}
\end{table}

\subsection{DIGEST Component Ablations}
\label{sec:ablres}

\begin{figure}[!htbp]
\centering
\includegraphics[width=\linewidth]{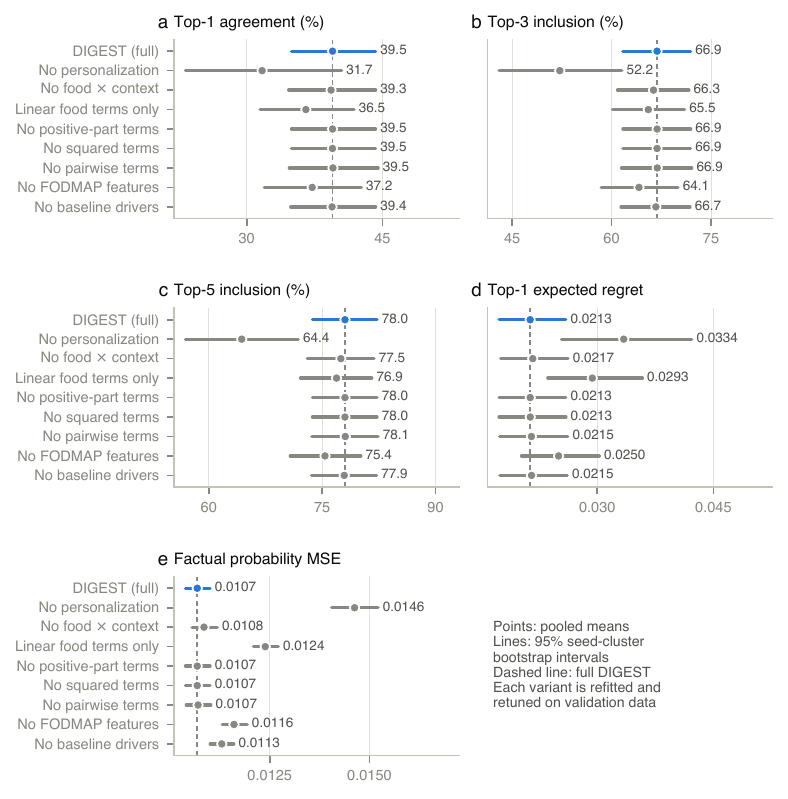}
\caption{Absolute test metrics of full DIGEST and its eight refitted
component ablations. Points are pooled means, lines are 95\% seed-cluster
intervals, and the dashed line marks full DIGEST. Each variant removes one
block and is refitted and retuned on factual validation data.}
\label{fig:development_ablation_metrics}
\end{figure}

\begin{figure}[!htbp]
\centering
\includegraphics[width=\linewidth]{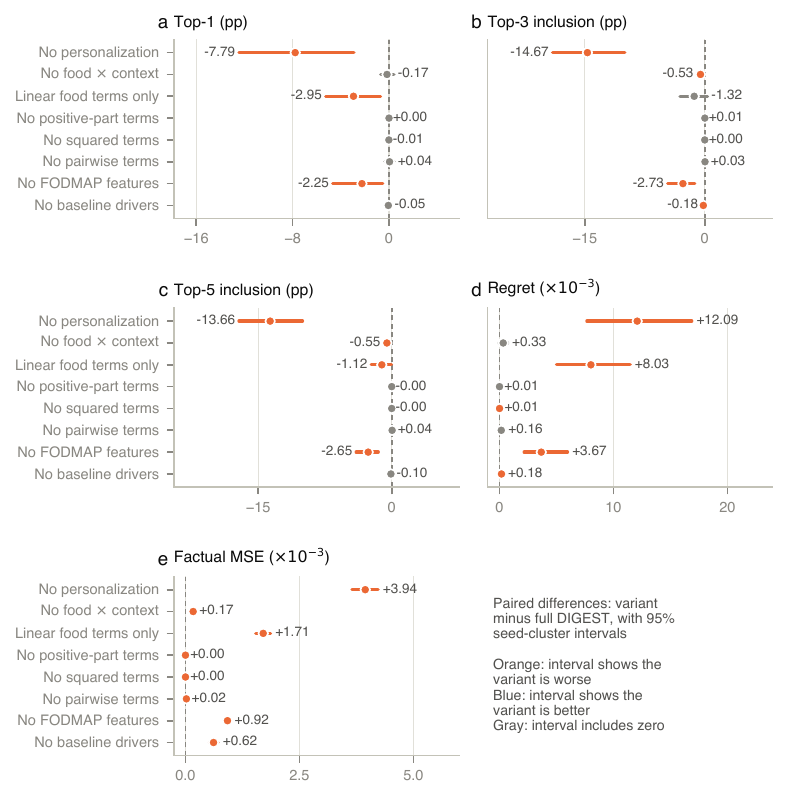}
\caption{Paired seed-cluster differences, variant minus full DIGEST, with
95\% bootstrap intervals. Top-$k$ differences are in percentage points.
Orange marks variants whose interval shows them to be worse than full
DIGEST, blue marks variants shown to be better, and gray marks intervals
that include zero.}
\label{fig:development_paired_ablation}
\end{figure}

Each variant removes one block of DIGEST and is refitted and retuned on
factual validation data; the no-personalization variant therefore differs
from full DIGEST in its population coefficients and penalty as well as
the patient correction, unlike the same-fit contrast above.
Figures~\ref{fig:development_ablation_metrics}
and~\ref{fig:development_paired_ablation} show absolute and paired
results.

\paragraph{Personalization.}
Removing personalization causes the largest loss: full DIGEST minus the
refitted no-personalization pipeline is $+7.79$ points top-1 (95\% CI
$+2.91$ to $+12.45$), $+14.67$ top-3 ($+9.99$ to $+19.02$), $+13.66$ top-5
($+10.03$ to $+17.16$), $-0.0121$ regret ($-0.0169$ to $-0.0077$) and
$-0.0039$ factual MSE ($-0.0042$ to $-0.0037$).

\paragraph{Food-response features.}
The FODMAP descriptors and the nonlinear food basis both matter. Removing
the FODMAP descriptors lowers top-1 agreement by 2.25 points ($-4.67$ to
$-0.52$), top-3 and top-5 inclusion by 2.7 points each, and raises regret
by 0.0037 and factual MSE by 0.0009, all with intervals excluding zero.
Restricting the model to linear food terms lowers top-1 agreement by 2.95
points ($-5.26$ to $-0.70$) and raises regret by 0.0080 and MSE by 0.0017.
Among the individual nonlinear blocks, removing food-by-context terms
slightly lowers top-3 and top-5 inclusion (by 0.5 points each) and raises
MSE, whereas removing the positive-part, squared or pairwise terms leaves
ranking and regret unchanged within their intervals and raises MSE only
negligibly. Nevertheless, the richer basis helps as a whole by making the model more interpretable. The model becomes interpretable because the model's explanations can be traced to quantities measuring these interactions. Food-by-state and exposure-memory terms
are absent from DIGEST, so this ablation says nothing about them.

\paragraph{Baseline drivers.}
Removing the four static drivers barely changes ranking (top-1 $-0.05$
points, interval including zero) and raises factual MSE by 0.0006 (interval
above zero). We retain them for this predictive benefit, not because they
improve food ranking.

\subsection{Prediction Sensitivity to Refitted DIGEST Ablations}
\label{sec:prediction_sensitivity}

\begin{figure}[!htbp]
\centering
\includegraphics[width=\linewidth]{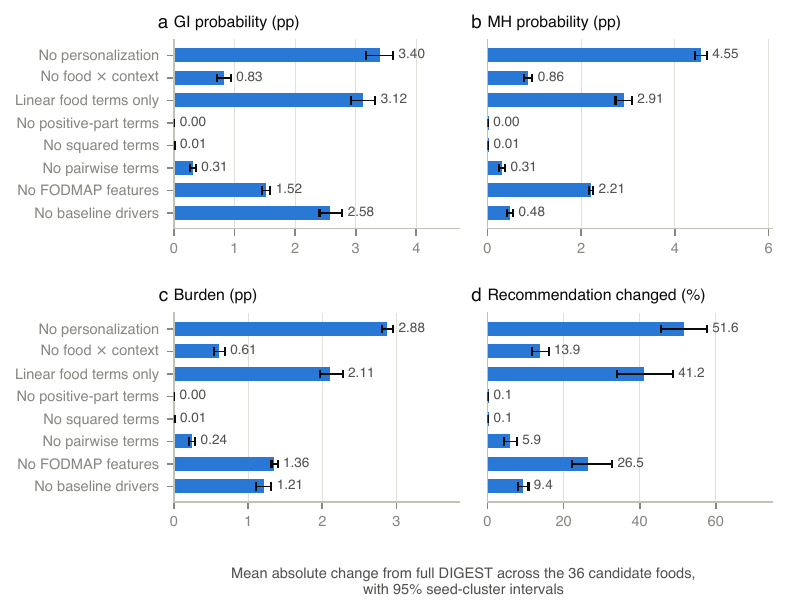}
\caption{Prediction sensitivity to refitted component ablations. (a to c)
Mean absolute change from full DIGEST in candidate-food GI and MH
probabilities and in equal-weight burden, in percentage points, averaged
over the 36 candidates; (d) share of decisions whose recommended food
changes. Lines are 95\% seed-cluster intervals.}
\label{fig:pruned_prediction_sensitivity}
\end{figure}

Refitting without personalization changes candidate predictions the most
(mean absolute change 3.40 points for GI, 4.55 for MH and 2.88 for
equal-weight burden) and changes the recommended food in 51.6\% of
decisions (Figure~\ref{fig:pruned_prediction_sensitivity}). Linear-only
food terms (recommendation changed in 41.2\% of decisions) and removing
FODMAP features (26.5\%) also shift predictions substantially, while
removing positive-part or squared terms barely does (0.1\%). These
quantities measure sensitivity to refitted specifications, not feature
attribution or accuracy. Therefore, a shift can reflect compensation by the remaining
coefficients.

\subsection{Computational Cost}\label{sec:compute}

DIGEST uses substantially fewer parameters than the neural baselines and has competitive fitting and selection time, although G-Net is faster in the reported measurements (Table~\ref{tab:compute}). Hardware differences limit direct runtime comparisons. Its population model has 390 coefficients (195
per head), and the patient layer adds 32 coefficients per patient (16 per
head), recomputed in closed form before each decision. Fitting and
selecting DIGEST over its full grid takes a median of 15.3\,s per cohort on
a laptop CPU, and scoring all 4{,}350 test decisions of a cohort takes
1.0\,s. The neural baselines have 27{,}306 to 80{,}836 parameters and were
trained on a GPU; their median training-and-selection time per cohort
ranges from 9.8\,s (G-Net) to 487.7\,s (DoFlow), with peak GPU memory up
to 11.6\,GB.

\begin{table}[!htbp]
\centering
\caption{Model size and computational cost per cohort (median over the 45
cohorts). DIGEST ran on a CPU; the neural baselines ran on a
CUDA GPU. Times include fitting and selection over each method's full
configuration grid. In each column, bold marks the smallest value and
underline the second smallest.}
\label{tab:compute}
\footnotesize
\setlength{\tabcolsep}{4pt}
\begin{tabular}{@{}lrrrl@{}}
\toprule
Method & Parameters & Time (s) & Peak GPU memory & Device \\
\midrule
\textbf{DIGEST} & \textbf{390} $+$ 32 per patient & \underline{15.3} & --- & CPU \\
G-Net & 80{,}452 & \textbf{9.8} & 1.10\,GB & GPU \\
G-Transformer & 80{,}836 & 18.1 & 1.11\,GB & GPU \\
Causal Transformer & \underline{27{,}306} & 110.6 & 0.25\,GB & GPU \\
DoFlow & 56{,}658 & 487.7 & 11.61\,GB & GPU \\
\bottomrule
\end{tabular}
\end{table}

\subsection{Sensitivity to and Learning of the GI/MH Weight}\label{sec:weights}

\begin{figure}[!htbp]
\centering
\includegraphics[width=\linewidth]{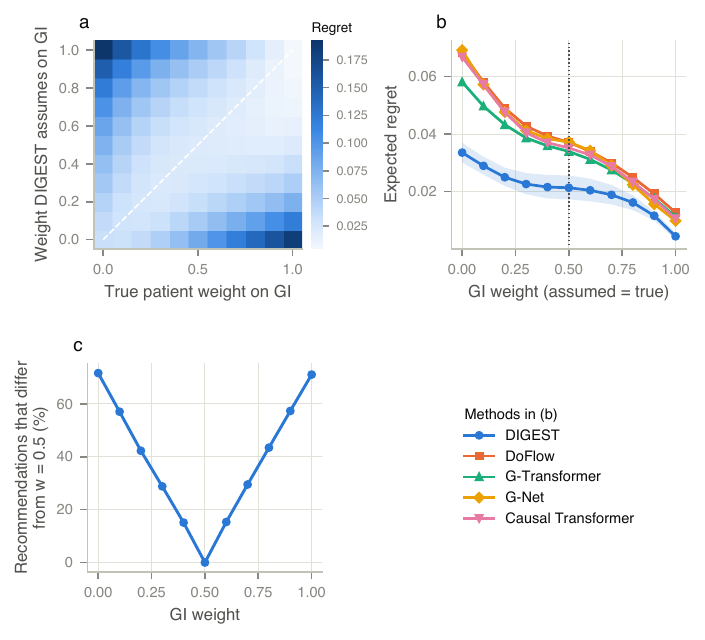}
\caption{Sensitivity to the GI/MH weight. (a) DIGEST regret when it
assumes one weight and the patient's true weight is another; the dashed
diagonal marks a correct assumption. (b) Regret of each method when the
assumed weight equals the true weight. (c) Share of DIGEST's
recommendations that change relative to $w=0.5$.}
\label{fig:weights_sensitivity}
\end{figure}

\paragraph{Sensitivity to the weight.}
We first score every assumed weight $w$ against every true weight
(Figure~\ref{fig:weights_sensitivity}). The share of DIGEST's
recommendations that change relative to $w=0.5$ forms a symmetric V
(panel c): about 15\% at $w=0.4$ or $0.6$, 29\% at $0.3$ or $0.7$, and
71\% at $0$ or $1$. Leaning toward GI or toward MH therefore changes a
similar share of choices, and only strong preferences change most of
them. A wrong weight is costly: for a patient who cares only about MH
($w=0$), assuming 50/50 gives regret 0.074 against 0.034 with the
correct weight (panel a).

When the assumed weight is correct, DIGEST has the lowest regret of the
five methods at every weight (panel b), so its advantage does not depend
on the 50/50 convention. Regret falls for every method as the weight moves
toward GI, because the food descriptors drive GI responses more strongly
than MH responses. The absolute gap is therefore widest at the MH end
(0.034 against 0.058--0.069 at $w=0$) and narrowest at the GI end, where
all methods approach zero (0.004 against 0.010--0.013 at $w=1$). The
wider MH gap is consistent with MH food responses being more
patient-specific: the patient layer carries more of the MH explanation
than of the GI explanation (34\% against 25\%;
Section~\ref{sec:explain_results}), and removing it shifts MH predictions
more than GI predictions (4.55 against 3.40 points;
Section~\ref{sec:prediction_sensitivity}). The baselines represent
patient differences only implicitly, so they lose most where
personalization matters most.

\begin{figure}[!htbp]
\centering
\includegraphics[width=\linewidth]{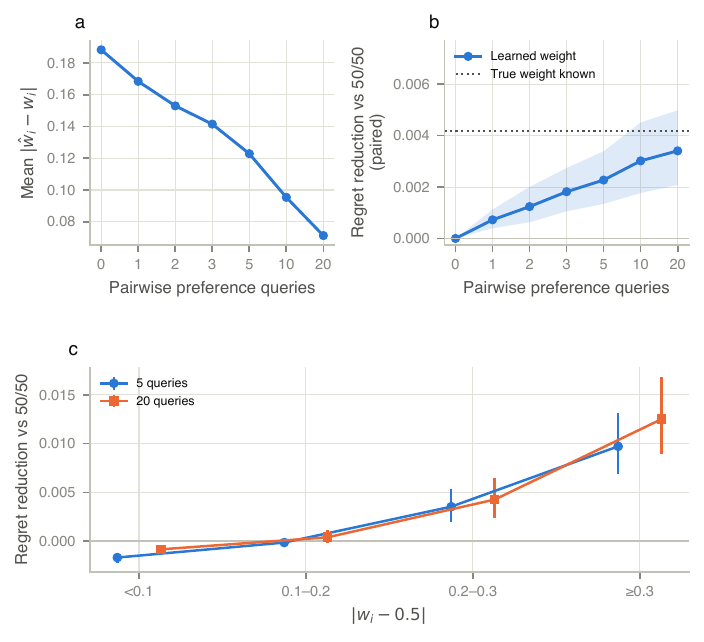}
\caption{Learning a per-patient GI/MH weight from pairwise preference
questions. Each test patient has a latent weight
$w_i\sim\mathrm{Beta}(2,2)$ and answers $k$ questions with logistic
choice noise; a Beta(2,2) grid posterior gives $\hat w_i$, which DIGEST
uses for ranking, and scoring uses the true $w_i$. Five repetitions.
(a) Estimation error of $\hat w_i$. (b) Paired regret reduction against
a fixed 50/50 weight; the dotted line is the reduction when $w_i$ is
known, which does not depend on the number of questions. (c) Reduction by distance of the patient's true weight from
50/50.}
\label{fig:weights_learning}
\end{figure}

\paragraph{Learning the weight.}
We then learn a weight for each patient
(Figure~\ref{fig:weights_learning}). Each test patient receives a latent
weight $w_i\sim\mathrm{Beta}(2,2)$ and answers $k$ simulated preference
questions built from their own predicted outcomes; recommendations use
$\hat w_i$, and regret is scored at the true $w_i$. The mean absolute
error of $\hat w_i$ falls from 0.19 with no questions to 0.12 after five
and 0.07 after 20. The paired regret reduction against a fixed 50/50
weight is positive from the first question, with a seed-cluster interval
that excludes zero. Five questions recover about 54\% of the gain from
knowing $w_i$ exactly, and 20 recover about 82\% (0.0034 against 0.0042).
Almost all of the gain goes to patients whose preferences are far from
50/50; for patients near 50/50, noisy estimates cost slightly more than
they gain.

\subsection{Uncertainty, Cold Start and Learning}\label{sec:unc_results}

These analyses use DIGEST's test predictions; extended figures are
in Online Resource~2.

\begin{figure}[!htbp]
\centering
\includegraphics[width=\linewidth]{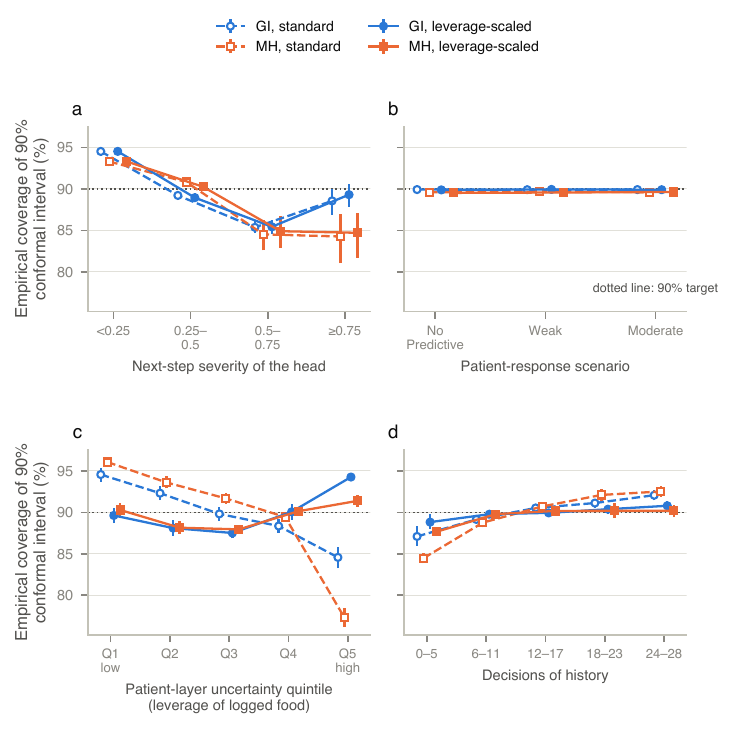}
\caption{Empirical coverage of 90\% split-conformal intervals for DIGEST's
factual next-step predictions on the test patients, by next-step severity,
patient-response scenario, leverage of the logged food and decision index.
Standard intervals use a constant half-width per cohort and head;
leverage-scaled intervals widen with $\sqrt{1+h}$. Lines are 95\%
seed-cluster intervals.}
\label{fig:main_conformal}
\end{figure}

\paragraph{Conformal intervals.}
Standard 90\% split-conformal intervals covered 89.9\% (GI) and 89.6\% (MH)
of factual test outcomes (Figure~\ref{fig:main_conformal}), close to the
target despite the dependence within patients. They under-cover where the
patient layer is uncertain: in the highest quintile of logged-food
leverage, coverage is 84.6\% for GI and 77.3\% for MH. Leverage scaling
raises coverage there to 94.3\% (GI) and 91.4\% (MH) at similar mean width
(GI 0.302 against 0.293; MH 0.372 against 0.379). Both variants still
under-cover outcomes between 0.5 and 0.75 (about 85\%), which suggests
outcome-dependent noise that leverage does not capture. The 90\% coverage
is therefore a marginal property, not an assurance for every severity
level, patient or food, and it is observed instead of guaranteed under
this longitudinal design.

\paragraph{Confidence and selective recommendation.}
Decision confidence is informative: top-1 agreement rises from 25.8\% in
the least confident quintile to 59.1\% in the most confident. If DIGEST
acts only on its most confident 25\% of decisions, regret falls from
0.0213 to 0.0155, while every baseline at 25\% coverage (0.0276 to 0.0322)
still has higher regret than DIGEST at full coverage. The leverage of the
recommended food also flags risk: regret is 0.014--0.020 in its three
lowest quintiles and 0.032 in the highest, where the patient's history
holds little evidence about the recommended food.

\paragraph{Cold-start priors.}
We compared the zero-mean prior of the online-ridge layer with four priors
learned from training patients: a meta-learned global prior, a prior
regressed on the baseline profile, and point and Bayesian similar-patient
priors (Online Resource~2). None improves on the zero-mean prior. The
global prior ties it (paired regret difference $-0.0001$, 95\% interval
$[-0.0006,+0.0002]$), so the validation-selected shrinkage is already close
to the empirical-Bayes optimum. The similar-patient priors are slightly
worse ($+0.0002$ regret each), and the profile-regressed prior is worst at
cold start (regret 0.0316 against 0.0309 at $t\le1$). Validation chose the
largest neighborhood offered ($k=350$, half of the training patients) in
all 45 cohorts, finding no local similarity signal; this matches a
simulator in which the baseline profile explains only a small share of the
variance of food-response coefficients. The Bayesian variants' 90\%
intervals cover only 84\% to 86\% of outcomes, because a covariance
estimated from noisy coefficient vectors understates uncertainty; the
conformal intervals do not have this problem.

\begin{figure}[!htbp]
\centering
\includegraphics[width=\linewidth]{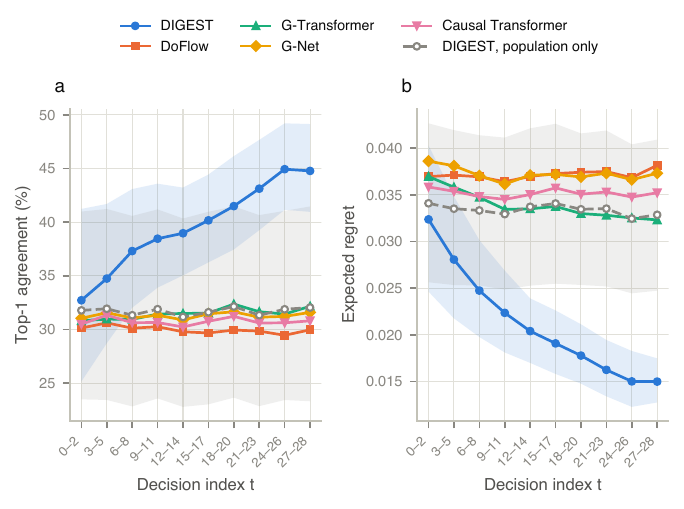}
\caption{Performance by decision index $t$, the number of factual
transitions the patient layer has seen, on the test patients. Shaded bands
are 95\% seed-cluster intervals for DIGEST and its same-fit
population-only arm.}
\label{fig:main_history}
\end{figure}

\paragraph{Learning within and across patients.}
With almost no history, DIGEST and its population-only arm are close
(32.7\% and 31.8\% top-1 at $t\le2$; Figure~\ref{fig:main_history}).
DIGEST then improves to 44.9\% at $t=24$ to 26, and its regret falls from
0.032 to 0.015, while the population-only arm and the four baselines stay
flat (Causal Transformer 30.5\% to 30.8\%), so the gain comes from the
patient layer rather than from the neural models' history encoders. Across
patients, DIGEST trained on only 25 patients per cohort reaches 34.7\%
top-1 agreement and 0.028 regret, already better than every baseline
trained on all 700, and it gains little beyond 200 patients (38.5\% at 200
and 39.5\% at 700; Online Resource~2).

\subsection{Explanations}\label{sec:explain_results}

\begin{figure}[!htbp]
\centering
\includegraphics[width=\linewidth]{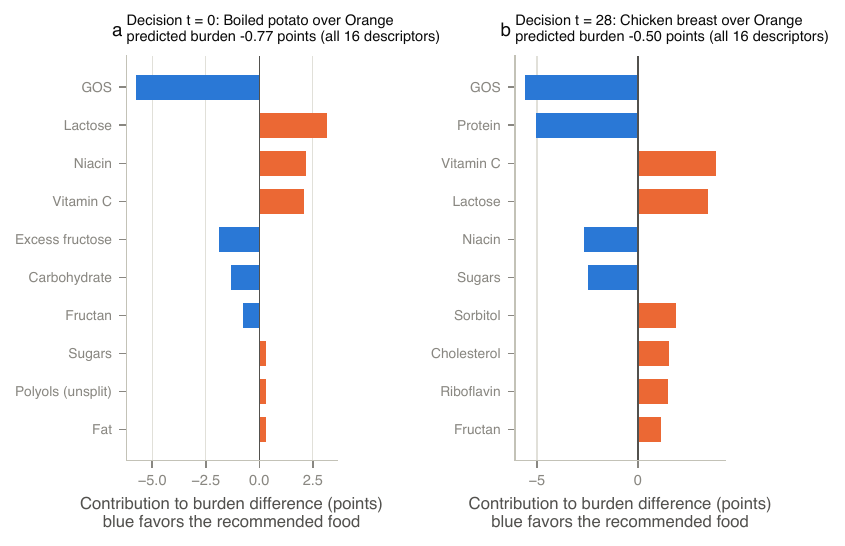}
\caption{Contrastive explanations for one test patient (the patient with
the median personalization gain). Each bar is one descriptor's
contribution to the burden difference between the recommended food and
the runner-up, in burden points (one point is one percentage point on the
normalized burden scale); blue favors the recommendation and the bars add
up to the difference in each panel title. Individual contributions can
exceed the net difference in magnitude because contributions favoring the
two foods offset one another. (a) The first decision. (b) The last
decision.}
\label{fig:main_explain_contrastive}
\end{figure}

\paragraph{Why this food instead of another?}
DIGEST's main explanation answers the question a patient or clinician asks
about a recommendation: why this food instead of the runner-up? The burden
difference between the two foods is split exactly across the 16
descriptors (Section~\ref{sec:explain}).
Figure~\ref{fig:main_explain_contrastive} shows two such explanations for
the median-gain patient. At the first decision, boiled
potato is preferred to orange by 0.77 burden points, mainly through its
lower GOS and excess-fructose contributions; at the last decision, chicken
breast is preferred to orange by 0.50 points, mainly through GOS and
protein, with lactose and vitamin~C favoring the orange. The full
explanation report, with reading guides for every figure, is Online Resource~5.

Each choice rests on a few large contributions pulling in opposite
directions, so the explanation shows the trade-off behind a recommendation,
not only its reasons, and a clinician can see when a recommendation is a
close call that could reasonably be overridden.

\begin{figure}[!htbp]
\centering
\includegraphics[width=\linewidth]{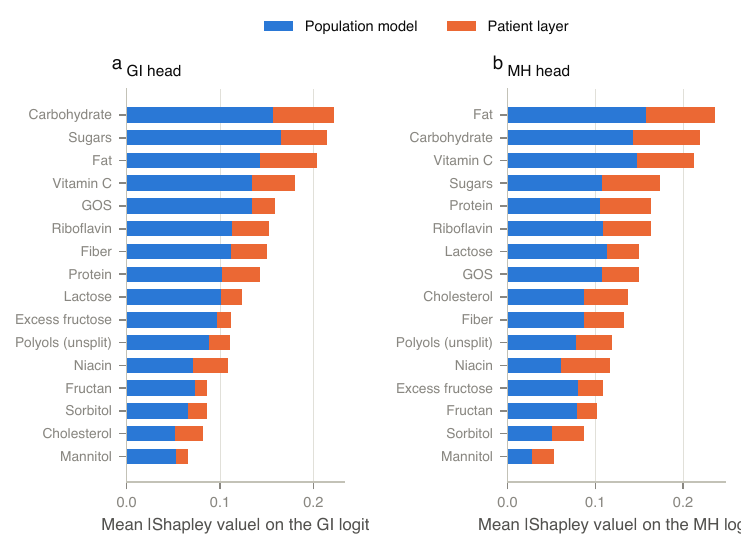}
\caption{Global explanation of DIGEST's recommendations: for each food
descriptor, the mean absolute population attribution (blue) and the mean
absolute patient-layer attribution (orange) for the recommended food,
relative to the average menu food, over all test decisions. The two parts
are averaged separately, so their sum is not the mean absolute total
Shapley value, because the two parts can have opposite signs.}
\label{fig:main_explain_global}
\end{figure}

\paragraph{What drives recommendations overall.}
Across the 195{,}750 test decisions, carbohydrate, sugars and fat carry the
most weight for the GI head, and fat, carbohydrate and vitamin~C for the MH
head; no single descriptor accounts for more than about 10\% of the total
(Figure~\ref{fig:main_explain_global}). The patient layer contributes 25\%
of the GI explanation and 34\% of the MH explanation on average. Its share
grows from 6\% (GI) and 8\% (MH) at the first decisions to 32\% and 41\% at
the last, so explanations become personal as the history grows. The share
of decisions whose largest reason for the recommendation over the runner-up
is a FODMAP component stays between 25\% and 30\%, with overlapping
intervals.

\paragraph{Exactness and cost.}
The closed-form Shapley values match brute-force enumeration over all
$2^{16}$ descriptor coalitions to within $2.2\times10^{-16}$ and the
\texttt{shap} exact explainer to within $1.3\times10^{-14}$, and they sum to the
logit difference with a maximum error of $1.2\times10^{-14}$ over all 195{,}750
test decisions. They take 0.4\,ms for all 36 foods, against
5.3\,s for brute force and 17.9\,s for the
\texttt{shap} library.




\section{Discussion}\label{sec:discussion}

Within the synthetic benchmark, DIGEST gave stronger one-step food
recommendations than the four adapted baselines: 39.5\% top-1 oracle
agreement, 78.0\% top-5 inclusion and mean expected regret of 0.0213, a
37--43\% reduction against the comparators, with a population model of 390
coefficients against 27{,}000--81{,}000 parameters for the neural models.
The ablations identify where the advantage comes from. Without the patient
layer, DIGEST reaches 31.7\% top-1 and 52.2\% top-3 agreement, level with
the best baseline (31.5\% and 53.1\%). The same-fit contrast, which holds
the population model fixed, attributes $+7.8$ points of top-1 agreement to
the patient correction. The FODMAP descriptors and the nonlinear food basis
as a whole also improve ranking, but the positive-part, squared and
pairwise terms show no measurable ranking benefit individually, so not
every block of the 195-feature population basis is shown to be necessary. Two further comparisons locate the source of the
gain. A per-food patient layer on the same population model, which
updates only the foods a patient has logged, is 9.2 points of top-1
agreement worse than DIGEST's property-level layer, so sharing each outcome
across foods through their composition is what makes personalization work
from 29 transitions. Adding DIGEST's patient layer to the neural baselines
lifts them by 6.5 to 7.9 points, to within 0.6 to 1.6 points of DIGEST:
most of DIGEST's advantage over the original baselines comes from this
property-level personalization rather than from its population model.
DIGEST still has the lowest regret of all personalized models, with about
70 to 200 times fewer population parameters and an interpretable
population model, but the patient layer is the transferable idea. The
simulator also generates patient-specific food responses over food
features that largely overlap DIGEST's descriptors, so some of the
advantage may follow from the benchmark's structure.

DIGEST separates shared population dynamics from individualized
food-response corrections. The explicit feature basis and online-ridge
coefficients permit inspection of each candidate's prediction, although
they are conditional predictive associations, not causal nutrient effects.
Exact Shapley values explain the GI and MH logits at negligible cost and
show the reasons shifting from population knowledge to the patient's own
responses as history accumulates. The choice between two foods is explained
by a separate additive decomposition of the burden difference, not by
Shapley values of the burden. The simulator's nonlinear responses, latent
exposure memory and same-transition GI-to-MH coupling are not reproduced
by DIGEST.

The same structure supports decisions for one patient. Because both
outcomes are predicted for every food, the GI/MH trade-off can follow the
patient's own priorities: five simulated preference questions recovered
about 54\% of the regret reduction from knowing the weight, and twenty
recovered about 82\%, almost all of it for patients whose priorities are
far from an equal split. Leverage identifies recommendations that rest on
little evidence, and leverage-scaled conformal intervals restore coverage
in the high-leverage quintile where standard intervals under-cover,
although some subgroups remain under-covered. Coverage was assessed on
factual outcomes only, and the guarantee is marginal and holds
approximately for sequential patient data. These results rest on a
simulated preference model and synthetic outcomes, so they show what the
design makes possible, not its clinical value.

\section{Limitations and Future Work}\label{sec:limitations_future}

The principal limitation is the synthetic evaluation
environment. Although the simulator enables direct
comparison against counterfactual oracle outcomes,
its response mechanisms are not clinically calibrated.
The equal-weight GI/MH burden is also a benchmark
objective rather than a validated clinical utility.
Per-patient weights learned from preference questions
reduced regret in simulation (Section~\ref{sec:weights}),
but the preference model was assumed. Future work should
elicit weights from real patients, for example with
discrete-choice questions, and should examine longer
decision horizons and prospective evaluation using real
longitudinal dietary data. All patients in a cohort are drawn from the
same 70 source baseline profiles, so every held-out patient shares a
profile with some training patient; the results therefore show
generalization to new patients from the same population, not to unseen
baseline profiles, and testing on newly generated, source-profile-disjoint
populations would provide stronger evidence.

The FODMAP data are incomplete, which matters because the
FODMAP descriptors are among the most useful inputs
(Section~\ref{sec:ablres}). Only 4 of the 36 foods have every
FODMAP component measured; 24 have a partial set, and 8 have no
measured component at all. Missing values are imputed to the
menu mean without missingness indicators, so a missing value and
an observed menu-average value look identical to the models, and
the simulator additionally uses a partial aggregate FODMAP load
that the models do not receive. The benchmark therefore cannot
show how DIGEST behaves when FODMAP content is truly unknown, and
its FODMAP attributions are least reliable for the foods with the
fewest measurements. More complete composition data and
missingness-aware food representations are needed before the
FODMAP findings can be taken beyond this benchmark.

Personalization is also limited.
Online-ridge adaptation uses additive
corrections over 16 food descriptors and does not
explicitly represent nonlinear or time-varying
patient-specific responses. Future extensions could
investigate missingness-aware food representations,
uncertainty-aware personalization, and richer
longitudinal adaptation.

\section{Conclusion}\label{sec:conclusion}

This paper introduced DIGEST, an interpretable
food recommendation framework combining a structured
population transition model with online-ridge
patient personalization. Using only factual
observations for learning and adaptation, the
framework predicts GI and MH outcomes for candidate
foods and ranks them by expected symptom burden.

Across 45 synthetic cohorts of 1{,}000 patients, DIGEST
outperformed four adapted baselines in oracle
agreement, shortlist inclusion, expected regret,
and factual prediction accuracy, and its
property-level patient layer also improved the
neural baselines when added to them. These
computational results show the potential of
combining explicit food-response representations
with lightweight sequential personalization. Independent evaluation and validation using real longitudinal data remain necessary to establish broader generalizability and practical applicability.

\bibliography{related_work_refs}

\section*{Statements and Declarations}

\bmhead{Funding}
No funding was received for conducting this study.

\bmhead{Competing interests}
The authors have no relevant financial or non-financial interests to disclose.

\bmhead{Ethics approval and consent to participate}
Not applicable. This study used only synthetic patients generated by a simulator and publicly available food composition data. No human participants were recruited and no identifiable personal data were used.

\bmhead{Consent for publication}
Not applicable.

\bmhead{Data availability}
The synthetic benchmark cohorts and the food catalog generated in this study are available at \url{https://github.com/ymoghadd/DIGEST}. Food composition values were derived from USDA FoodData Central (SR Legacy, April 2018) and published FODMAP analyses, which are publicly available.

\bmhead{Materials availability}
Not applicable.

\bmhead{Code availability}
The model, simulator and analysis code are available at \url{https://github.com/ymoghadd/DIGEST}.

\bmhead{Author contributions}

Yasamin Moghaddas contributed to conceptualization, methodology, development of the main experiments, and analysis of the results. Arshia Ilaty contributed to implementation, validation, experimental design and execution, analysis and interpretation of results, and the preparation of all supplementary materials. Yasamin Moghaddas and Arshia Ilaty contributed to
writing the original draft and reviewing and editing the manuscript.
Amir M. Rahmani provided supervision. All authors read and approved the final manuscript.

\paragraph{Pathway to deployment.}
This study is a computational, simulation-based validation; it provides
no evidence of clinical effectiveness. Using DIGEST with patients would
require several further steps. Recommendations must respect nutritional
and medical constraints (allergies, energy and nutrient needs,
comorbidities), which can be imposed by restricting the candidate menu
before ranking. A clinician or dietitian should review recommendations,
supported by the contrastive explanations, which state why one food is
preferred to another. DIGEST should abstain or defer to the clinician
when the recommended food has high leverage or the decision margin is
small, which the uncertainty analysis supports (Section~\ref{sec:unc_results}).
The GI/MH weight should be elicited from each patient rather than fixed.
Finally, prospective studies with real symptom diaries are needed to
calibrate the model, to collect patient feedback on the recommendations,
and to test whether following them improves symptoms.

\paragraph{Use of large language models}\label{sec:llm_use}
A large language model assistant (Claude, Anthropic) was used to help draft and edit sections of the manuscript text, to write analysis and plotting code for the supplementary analyses, and to prepare figures directly from the study data. All model fitting, evaluation and statistics were computed by code that the authors reviewed and ran, and every reported number was checked against the saved results. The authors reviewed and edited all generated text and code and take full responsibility for the content of this article.

\backmatter

\bmhead{Supplementary information}

\noindent\textbf{Online Resource 1} (ESM\_1.pdf). Benchmark design, stored variables, empirical distributions, food descriptors, the 36-food menu with FODMAP coverage, and simulator settings.\par
\noindent\textbf{Online Resource 2} (ESM\_2.pdf). Data distributions; performance by food and symptom severity and by uncertainty; conformal interval coverage by food; learning curves; and learned cold-start priors.\par
\noindent\textbf{Online Resource 3} (ESM\_3.pdf). Step-by-step worked examples of the DIGEST patient layer on a reduced menu, including one decision, two contrasting patients, the GI/MH trade-off, and the information available to the model.\par
\noindent\textbf{Online Resource 4} (ESM\_4.pdf). Oracle rank of each model's first choice, food-group confusion matrices, per-patient regret distributions, subgroup personalization gains, personalization coefficients, two patient case studies, and bar-chart views of the ablations.\par
\noindent\textbf{Online Resource 5} (ESM\_5.pdf). Exact closed-form Shapley attributions of DIGEST predictions over the 16 food descriptors, verified against brute-force enumeration and the shap library; global, per-food, per-patient and over-history explanations; contrastive explanations of recommendations; and a comparison with LIME. Each figure includes a guide to reading it.\par

\begin{appendices}
\section{Neural Comparator Training and Reproducibility}\label{app:neural_replication}
\sloppy
\paragraph{Comparator training protocol.}
Each cohort has 700 training, 150 validation and 150 test patients, and
each batch comprises complete patient sequences (29 factual transitions per
patient). Each grid configuration is trained once per cohort, without
replicate-seed search. Checkpoint and configuration selection use factual
validation probability-scale MSE exclusively.

\paragraph{Comparator configurations.}
Table~\ref{tab:comp-arch} summarizes the architecture settings searched for
each comparator, and Table~\ref{tab:comp-train} summarizes the training
protocol. Each configuration was trained once per cohort. Configuration
selection was based exclusively on factual validation probability-scale
MSE (logged-action validation MSE for DoFlow). Checkpoint selection and
early stopping followed the model-specific protocols in
Table~\ref{tab:comp-train}.

\begin{table}[!htbp]
\centering
\caption{Architecture settings searched for each comparator. DoFlow
configurations are the Cartesian product of the listed hidden widths and
epoch counts (15 or 32 $\times$ 50 or 150). Dashes indicate parameters
that do not apply.}
\label{tab:comp-arch}
\footnotesize
\setlength{\tabcolsep}{5pt}
\begin{tabular}{@{}llccccc@{}}
\toprule
Method & Cfg & Hidden & Layers & Heads & Dropout & LR \\
\midrule
G-Transformer & 1 & 32 & 1 & 4 & 0.1 & 0.001 \\
              & 2 & 64 & 2 & 4 & 0.1 & 0.001 \\
\addlinespace
G-Net         & 1 & 32 & 1 & --- & 0.1 & 0.001 \\
              & 2 & 64 & 2 & --- & 0.1 & 0.001 \\
\addlinespace
Causal Transformer & 1 & 16 & 1 & 1 & 0.2 & 0.01 \\
                   & 2 & 32 & 2 & 2 & 0.1 & 0.001 \\
\addlinespace
DoFlow & 1--4 & 15 or 32 & --- & --- & --- & 0.001 \\
\bottomrule
\end{tabular}
\end{table}

\begin{table}[!htbp]
\centering
\caption{Training protocol for the comparators.
GN-NLL: Gaussian negative log likelihood on standardized logit outcomes;
EMA: exponential moving average.}
\label{tab:comp-train}
\footnotesize
\setlength{\tabcolsep}{4pt}
\begin{tabular}{@{}lcccc@{}}
\toprule
 & G-Trans. & G-Net & Causal Trans. & DoFlow \\
\midrule
Optimizer         & AdamW & AdamW & Adam & Adam \\
Weight decay      & $10^{-4}$ & $10^{-4}$ & 0 & --- \\
Gradient clip     & norm 2.0 & norm 2.0 & norm 1.0 & value 1.0 \\
Max epochs        & 80 & 80 & 50 & 50 or 150 \\
Batch             & 32 seq. & 32 seq. & 32 seq. & 4 per epoch \\
Patience (epochs) & 10 & 10 & 8 & none \\
Min.\ improvement & $10^{-7}$ & $10^{-7}$ & $10^{-7}$ & --- \\
Checkpoint        & best & best & best (EMA) & final \\
Main-model loss   & GN-NLL & GN-NLL & outcome $+$ balancing & --- \\
\bottomrule
\end{tabular}
\end{table}

\paragraph{Further details.}
\textbf{Causal Transformer.} The two settings also differ in bottleneck
size (4 and 8) and fully connected hidden size (16 and 32). The main model
optimizes the factual outcome loss and a scheduled representation-balancing
term (maximum coefficient $0.01$), while the treatment discriminator is
trained separately on logged actions. The two Adam optimizers (main model
and discriminator) each use the setting's learning rate and zero weight
decay. The EMA decay is $0.99$, and validation and early stopping use the
EMA weights. \textbf{DoFlow.} Every setting completes its full epoch budget without
early stopping, and the final fit is scored on validation. Prediction uses
64 antithetic Sobol-normal flow samples per candidate and decision, with 20
fourth-order Runge--Kutta (RK4) integration steps.
\paragraph{Deterministic initialization seeds.}
Let $r\in\{303101,\ldots,303115\}$ denote the cohort seed, $s\in\{0,1,2\}$ denote the scenario-loop index (No Predictive, Weak, Moderate), and $g$ the zero-based grid index. Initialization seeds are
\begin{align*}
\text{G-Transformer:}\quad&r+100000s+131(g+1),\\
\text{G-Net:}\quad&r+100000s+41000+131(g+1),\\
\text{Causal Transformer:}\quad&r+100000s+82000+1009g,\\
\text{DoFlow:}\quad&r+100000s+17000+g.
\end{align*}
No oracle outcomes or hidden patient parameters are used in any comparator's training, validation or model selection.
\end{appendices}

\end{document}


\begin{center}
{\large\bfseries Online Resource 1: Benchmark and dataset tables}\\[4pt]
Supplementary information for ``DIGEST: Personalized Counterfactual Diet Recommendation with a Gut--Brain Explainable Structural Twin''\\[2pt]
\textit{Journal of Healthcare Informatics Research}\\[2pt]
Yasamin Moghaddas, Arshia Ilaty and Amir M. Rahmani\\[2pt]
{\small Corresponding author: Yasamin Moghaddas, Department of Electrical Engineering and Computer Science, University of California, Irvine, Irvine, CA, USA. Email: ymoghaddas@uci.edu}
\end{center}
\bigskip
\FloatBarrier

\begin{table}[!h]\centering\small
\renewcommand{\arraystretch}{1.12}
\begin{tabular}{@{}L{4.6cm}C{3.6cm}L{5.6cm}@{}}
\toprule
Property & Value & Notes\\
\midrule
\group{3}{Cohorts}
Simulator seeds & 303101--303115 & Each seed is one bootstrap cluster\\
Scenarios per seed & 3 & No Predictive, Weak, Moderate ($\alpha=0,0.35,0.9$)\\
Cohorts & 45 & Seeds $\times$ scenarios\\
\addlinespace
\group{3}{Patients}
Patients per cohort & 1{,}000 & Baselines resampled from 70 train-only templates\\
Train / val / test split & 700 / 150 / 150 & Patient-disjoint within each cohort\\
Total patients & 45{,}000 & \\
Train / val / test patients & 31{,}500 / 6{,}750 / 6{,}750 & \\
\addlinespace
\group{3}{Sequences}
States per patient & 30 & $t=0,\dots,29$\\
Decisions per patient & 29 & One logged food per decision\\
Observed states & 1{,}350{,}000 & \\
Factual transitions & 1{,}305{,}000 & Training uses factual rows only\\
Training transitions & 913{,}500 & \\
Test decisions & 195{,}750 & Scored against the oracle\\
Test candidate scores per head & 7{,}047{,}000 & Test decisions $\times$ 36 foods\\
\addlinespace
\group{3}{Menu and oracle}
Candidate foods & 36 & Same catalog in every cohort\\
Food descriptors & 17 & 16 enter the models\\
Oracle means per transition & 72 & 36 foods $\times$ 2 heads\\
Total oracle means & 93{,}960{,}000 & Order-8 Gauss--Hermite\\
\addlinespace
\group{3}{Reference rates (top-1 agreement)}
Uniform random choice & 2.78\% & $1/36$\\
Best single fixed food & 19.2\% & Olive oil; chosen with the oracle\\
\bottomrule
\end{tabular}
\caption{The synthetic benchmark at a glance. Counts follow from the design in Section 3.9 of the main text. The fixed-food reference is computed on the test decisions and uses oracle knowledge, so it is an upper bound for any policy that ignores the patient.}
\label{tab:dataset_glance}
\end{table}

\begin{table}[t]\centering\small
\renewcommand{\arraystretch}{1.12}
\begin{tabular}{@{}L{3.3cm}L{2.0cm}L{1.9cm}L{3.6cm}L{3.6cm}@{}}
\toprule
Variable & Shape & Range & Generation & Use by models\\
\midrule
\group{5}{Observed data}
GI burden $s_{t,\GI}$ & $1000\times30$ & $(0,1)$ & Logistic of simulator logit plus noise & Input; logit-scale target\\
MH burden $s_{t,\MH}$ & $1000\times30$ & $(0,1)$ & Logistic, given same-step GI & Input; logit-scale target\\
Food features & $1000\times30\times17$ & Standardized & Fixed catalog row of the logged food & 16 used; FODMAP sum dropped\\
Logged food $a_t$ & $1000\times30$ & $\{0,\dots,35\}$ & Uniform, independent of state & Selects the factual row\\
Context $c_t$ & $1000\times30$ & $\mathbb{R}$ & $\mathcal{N}(0,0.6^2)$ & All models\\
Static descriptors & $1000\times20$ & $[0,1]$ & Resampled from training templates & 4 drivers used; 16 zeroed\\
\addlinespace
\group{5}{Oracle data (scoring only)}
Candidate means & $1000\times29\times36\times2$ & $(0,1)$ & Noise-integrated by quadrature & Top-1, regret, shortlists\\
Simulator memory $g_t$ & $1000\times30\times2$ & $\mathbb{R}^2$ & Recursive, Table~\ref{tab:dataset_sim} & Never seen by models\\
\bottomrule
\end{tabular}
\caption{Variables stored in each cohort (1{,}000 patients). The four drivers are GI abdominal pain, GI bloating, MH depressed mood and MH stress. All methods receive the same drivers, and the other 16 static fields are set to zero. Hidden patient parameters are not saved.}
\label{tab:dataset_vars}
\end{table}

\begin{table}[t]\centering\small
\renewcommand{\arraystretch}{1.1}
\setlength{\tabcolsep}{5pt}
\begin{tabular}{@{}lrrrrrrr@{}}
\toprule
Quantity & Mean & SD & Min & 5\% & Median & 95\% & Max\\
\midrule
\group{8}{Observed (all 30 states)}
GI burden $s_{t,\GI}$ & 0.398 & 0.229 & 0.008 & 0.081 & 0.368 & 0.806 & 0.986\\
MH burden $s_{t,\MH}$ & 0.385 & 0.244 & 0.002 & 0.058 & 0.346 & 0.831 & 0.994\\
Baseline GI $s_{0,\GI}$ & 0.370 & 0.172 & 0.039 & 0.122 & 0.359 & 0.670 & 0.855\\
Baseline MH $s_{0,\MH}$ & 0.309 & 0.145 & 0.095 & 0.095 & 0.301 & 0.548 & 0.667\\
Context $c_t$ & $-0.000$ & 0.601 & $-2.81$ & $-0.99$ & $-0.001$ & 0.99 & 2.77\\
\addlinespace
\group{8}{Oracle burden $B^\star=\tfrac12(\GI+\MH)$, per decision}
All 36 candidates & 0.393 & 0.161 & 0.009 & 0.134 & 0.392 & 0.670 & 0.978\\
Best candidate & 0.230 & 0.106 & 0.009 & 0.074 & 0.221 & 0.419 & 0.848\\
Best-to-second margin & 0.010 & 0.013 & 0.000 & 0.000 & 0.005 & 0.035 & 0.177\\
Best-to-worst spread & 0.358 & 0.078 & 0.045 & 0.232 & 0.357 & 0.489 & 0.564\\
\bottomrule
\end{tabular}

\medskip
\begin{tabular}{@{}lccc@{}}
\toprule
By scenario & No Predictive & Weak & Moderate\\
\midrule
Mean MH burden & 0.377 & 0.384 & 0.394\\
GI--MH correlation (same state) & $-0.01$ & $-0.04$ & $-0.09$\\
Median best-to-second margin & 0.0048 & 0.0050 & 0.0054\\
Oracle-best food changes between decisions & 19.1\% & 19.5\% & 20.0\%\\
Foods that are ever oracle-best & 36 & 36 & 36\\
Share of decisions won by olive oil, egg or chicken & 45.6\% & 45.0\% & 43.9\%\\
\bottomrule
\end{tabular}
\caption{Empirical distributions in the 45 cohorts (1{,}305{,}000 transitions; 94.0 million candidate oracle means). Baseline states and context are identical across scenarios because the same resampled patients are used. The median best-to-second margin is 0.005 on the burden scale, so many decisions are near-ties. Logged foods are close to uniform: each food accounts for 2.73\% to 2.83\% of decisions.}
\label{tab:dataset_empirical}
\end{table}

\begin{table}[t]\centering\small
\renewcommand{\arraystretch}{1.08}
\setlength{\tabcolsep}{5pt}
\begin{tabular}{@{}rllcrrrrl@{}}
\toprule
\# & Descriptor & Unit & Known & Zero & Min & Median & Max & Highest serving\\
\midrule
\group{9}{Nutrients (USDA FoodData Central, SR Legacy)}
1 & Fat & g & 36 & 0 & 0.015 & 0.45 & 16.4 & Peanut butter\\
2 & Protein & g & 36 & 1 & 0 & 2.11 & 26.7 & Chicken breast\\
3 & Carbohydrate & g & 36 & 3 & 0 & 11.7 & 44.5 & White rice\\
4 & Fiber & g & 36 & 7 & 0 & 1.90 & 15.6 & Lentils\\
5 & Sugars & g & 36 & 3 & 0 & 1.87 & 21.4 & Dried apricots\\
6 & Vitamin C & mg & 35 & 10 & 0 & 1.46 & 124 & Orange juice\\
7 & Cholesterol & mg & 36 & 30 & 0 & 0 & 186 & Hard-boiled egg\\
8 & Niacin & mg & 36 & 1 & 0 & 0.74 & 11.8 & Chicken breast\\
9 & Riboflavin & mg & 36 & 1 & 0 & 0.065 & 0.45 & 2\% milk\\
\addlinespace
\group{9}{FODMAP components (Liljebo et al., 2020)}
10 & Excess fructose & g & 15 & 11 & 0 & 0 & 6.46 & Pear\\
11 & Fructan & g & 15 & 6 & 0 & 0.039 & 6.93 & Onion\\
12 & GOS & g & 11 & 6 & 0 & 0 & 3.01 & Green peas\\
13 & Lactose & g & 8 & 6 & 0 & 0 & 12.0 & 2\% milk\\
14 & Sorbitol & g & 7 & 4 & 0 & 0 & 7.30 & Pear\\
15 & Mannitol & g & 5 & 4 & 0 & 0 & 3.17 & Cauliflower\\
16 & Unresolved polyols & g & 11 & 6 & 0 & 0 & 1.92 & White mushrooms\\
\addlinespace
\group{9}{Simulator only}
17 & Partial FODMAP sum & g & 28 & 7 & 0 & 0.54 & 13.8 & Pear\\
\bottomrule
\end{tabular}
\caption{Food descriptors per serving. Known counts foods with a value; Zero counts known values equal to zero. Min, median and max use known values only. Servings range from 3\,g (garlic) to 248\,g (orange juice), with a median of 108.5\,g. Nutrients come from USDA FoodData Central SR Legacy (April 2018 release), and FODMAP values from Liljebo et al. (BMC Nutrition, 2020). Known FODMAP counts include four source-based structural zeros (chicken, salmon, egg, olive oil). Unknown cells are imputed to the menu mean, which is zero after standardization, and the mask is not a model input. Descriptor 17 sums the known components of each serving and is used only by the simulator.}
\label{tab:dataset_catalog}
\end{table}

\begin{table}[p]\centering\footnotesize
\renewcommand{\arraystretch}{1.02}
\setlength{\tabcolsep}{3.2pt}
\begin{tabular}{@{}rllccccccc r@{}}
\toprule
& & & \multicolumn{7}{c}{FODMAP component} & Sum\\
\cmidrule(lr){4-10}
ID & Food & Serving & Fru & Fan & GOS & Lac & Sor & Man & Pol & (g)\\
\midrule
0 & Golden delicious apple with skin & 1 medium (169 g) & \fm & \fm & \fx & \fx & \fx & \fx & \fm & 6.93\\
1 & Pear & 1 medium (178 g) & \fm & \fx & \fx & \fx & \fm & \fx & \fx & 13.76\\
2 & Banana & 1 medium (118 g) & \fz & \fm & \fx & \fx & \fx & \fx & \fx & 0.59\\
3 & Orange & 1 medium (131 g) & \fz & \fm & \fx & \fx & \fx & \fx & \fx & 0.04\\
4 & Orange juice & 1 cup (248 g) & \fz & \fz & \fz & \fz & \fx & \fx & \fz & 0.00\\
5 & Strawberries & 1 cup (152 g) & \fx & \fx & \fx & \fx & \fx & \fx & \fx & n/a\\
6 & Tomato & 1 medium (123 g) & \fz & \fm & \fx & \fx & \fx & \fx & \fx & 0.11\\
7 & Cucumber & \textonehalf{} cup sliced (52 g) & \fz & \fx & \fx & \fx & \fx & \fx & \fx & 0.00\\
8 & Onion & 1 medium (110 g) & \fz & \fm & \fx & \fx & \fx & \fx & \fx & 6.93\\
9 & Garlic & 1 clove (3 g) & \fx & \fm & \fx & \fx & \fx & \fx & \fx & 0.52\\
10 & Asparagus & \textonehalf{} cup pieces (90 g) & \fx & \fx & \fx & \fx & \fx & \fx & \fx & n/a\\
11 & Cauliflower & 1 cup chopped (107 g) & \fx & \fx & \fx & \fx & \fx & \fm & \fx & 3.17\\
12 & White mushrooms & 1 cup sliced (70 g) & \fx & \fx & \fx & \fx & \fx & \fx & \fm & 1.92\\
13 & Raw spinach & 1 cup (30 g) & \fx & \fx & \fx & \fx & \fx & \fx & \fx & n/a\\
14 & Cooked green peas & 1 cup (160 g) & \fx & \fx & \fm & \fx & \fx & \fx & \fx & 3.01\\
15 & Cooked kidney beans & 1 cup (177 g) & \fx & \fx & \fm & \fx & \fx & \fx & \fx & 2.55\\
16 & Cooked lentils & 1 cup (198 g) & \fx & \fx & \fm & \fx & \fx & \fx & \fx & 0.91\\
17 & Canned chickpeas, drained & 1 cup (164 g) & \fx & \fx & \fx & \fx & \fx & \fx & \fx & n/a\\
18 & Boiled potato & 1 medium (167 g) & \fz & \fz & \fz & \fz & \fx & \fx & \fz & 0.00\\
19 & Cooked white rice & 1 cup (158 g) & \fx & \fx & \fx & \fx & \fx & \fx & \fx & n/a\\
20 & Cooked wheat pasta & 1 cup (140 g) & \fx & \fm & \fx & \fx & \fx & \fx & \fx & 0.48\\
21 & Rye bread & 1 regular slice (32 g) & \fm & \fm & \fm & \fx & \fx & \fx & \fm & 0.57\\
22 & Commercial whole-wheat bread & 1 slice (32 g) & \fm & \fm & \fm & \fx & \fx & \fx & \fx & 0.52\\
23 & 2\% milk & 1 cup (244 g) & \fx & \fx & \fx & \fm & \fx & \fx & \fx & 11.96\\
24 & Plain whole-milk yogurt & 1 container (170 g) & \fx & \fx & \fx & \fm & \fx & \fx & \fx & 4.59\\
25 & Cheddar cheese & 1 oz (28.35 g) & \fx & \fx & \fx & \fx & \fx & \fx & \fx & n/a\\
26 & Roasted chicken breast, meat only$^\dagger$ & \textonehalf{} breast (86 g) & \fz & \fz & \fz & \fz & \fz & \fz & \fz & 0.00\\
27 & Cooked Atlantic salmon$^\dagger$ & 3 oz (85 g) & \fz & \fz & \fz & \fz & \fz & \fz & \fz & 0.00\\
28 & Hard-boiled egg$^\dagger$ & 1 large (50 g) & \fz & \fz & \fz & \fz & \fz & \fz & \fz & 0.00\\
29 & Avocado & 1 NLEA serving (50 g) & \fx & \fx & \fx & \fx & \fx & \fx & \fm & 0.33\\
30 & Smooth peanut butter & 2 tbsp (32 g) & \fx & \fx & \fx & \fx & \fx & \fx & \fx & n/a\\
31 & Red bell pepper & 1 cup sliced (92 g) & \fx & \fx & \fx & \fx & \fx & \fx & \fm & 0.34\\
32 & Dried apricots & 40 g & \fx & \fx & \fx & \fx & \fm & \fx & \fx & 2.40\\
33 & Dried prunes & 40 g & \fx & \fx & \fx & \fx & \fm & \fx & \fx & 4.32\\
34 & Cooked oatmeal & 1 cup (234 g) & \fx & \fx & \fx & \fx & \fx & \fx & \fx & n/a\\
35 & Olive oil$^\dagger$ & 1 tbsp (13.5 g) & \fz & \fz & \fz & \fz & \fz & \fz & \fz & 0.00\\
\midrule
\multicolumn{3}{@{}l}{Foods with a known value (of 36)} & 15 & 15 & 11 & 8 & 7 & 5 & 11 & 28\\
\bottomrule
\end{tabular}
\caption{The 36 candidate foods and their FODMAP coverage. \fm{} known and positive, \fz{} known zero, \fx{} unknown (imputed to the menu mean). The simulator generates outcomes from the same imputed catalog, so the benchmark is internally consistent and no model is scored against unseen FODMAP values; the imputed entries are, however, not measured values, which we discuss as a limitation in the main text. Fru: excess fructose; Fan: fructan; Lac: lactose; Sor: sorbitol; Man: mannitol; Pol: polyols the source did not split into sorbitol and mannitol. Sum adds the known components only, so it is a lower bound when any component is unknown; n/a marks foods with no known component. $^\dagger$Structural zero: the source excludes non-carbohydrate foods. Only these four foods have all seven components; 8 foods have none. Food IDs index logged actions and the oracle candidate axis.}
\label{tab:dataset_menu}
\end{table}

\begin{table}[t]\centering\small
\renewcommand{\arraystretch}{1.12}
\begin{tabular}{@{}L{3.7cm}L{6.3cm}L{5.6cm}@{}}
\toprule
Component & Setting & Effect\\
\midrule
\group{3}{Patient heterogeneity}
Scenario slope $\alpha$ & $\{0,\ 0.35,\ 0.9\}$ & How strongly phenotype predicts food sensitivity\\
Phenotype scores $x_\GI,x_\MH$ & Pain + bloating; depressed + stress & Centered at 0.5 per item\\
Food sensitivity mean & $0.40\,\alpha\, x_q\, w_q/\lVert w_q\rVert$ & $w_q\sim\mathcal{N}(0,0.22^2 I_{17})$\\
Food sensitivity noise & $\mathcal{N}(0,0.32^2)$ per head and food & Individual variation beyond phenotype\\
GI FODMAP sensitivity & $\mathrm{softplus}(Z)$, $Z\sim\mathcal{N}(-1+0.45\alpha x_\GI,\,0.55^2)$ & Nonnegative; 8 channels incl.\ the sum\\
Baseline offset $b_{iq}$ & $0.25\,\mathrm{logit}(s_{i0})+\mathcal{N}(0,0.15^2)$ & Patient-level symptom level\\
GI-to-MH coupling $\kappa_i$ & $\mathrm{clip}_{[-1.5,1.5]}\,\mathcal{N}(0.25\alpha(x_\GI+x_\MH),\,0.90^2)$ & Signed; can be harmful or protective\\
\addlinespace
\group{3}{Transition}
Random Fourier features & 32 per head on $[f,s_t,c_t,g_t]\in\mathbb{R}^{22}$, $\sqrt{2/32}\sum_k A_k\sin(\omega_k^\top x+\phi_k)$ & Nonlinear food$\times$state response\\
Food response & $\tanh(\text{RFF}+(w_q+\theta^\star_{iq})^\top f)$ & Bounded; $\theta^\star_{iq}$ is the patient's hidden food sensitivity\\
RFF parameters & $\omega\sim\mathcal{N}(0,0.65^2)$, $\phi\sim\mathrm{U}[-\pi,\pi]$, $A\sim\mathcal{N}(0,0.62^2)$ & Frequencies, phases, amplitudes\\
State persistence & $0.55\,\mathrm{logit}(s_{tq})$, $s$ clipped to $[0.01,0.99]$ & Symptoms carry over\\
Memory and context & $0.30\tanh(g_{tq})$, $0.25\,c_t r_q$, $r=(1,-1)$ & Context raises GI and lowers MH\\
Logit clip & $[-6,6]$ & Noise-free GI mean in $[0.0025,0.9975]$\\
Observation noise & $\mathcal{N}(0,0.2^2)$ per head, logit scale & \\
Simulator memory & $g_{t+1}=0.65g_t+0.35(s_t-0.5)+0.15\tanh(Mf)$ & $M_{kl}\sim\mathcal{N}(0,0.20^2)$; not copied by DIGEST\\
\addlinespace
\group{3}{Logging and oracle}
Logging policy & Uniform over 36 foods & No confounding by state\\
Oracle & Order-8 Gauss--Hermite over both noise terms & Computed before the logged draw\\
\bottomrule
\end{tabular}
\caption{Simulator settings. These are design choices that make the benchmark harder than a linear model, not calibrated clinical mechanisms. Only the food catalog is sourced.}
\label{tab:dataset_sim}
\end{table}


\begin{center}
{\large\bfseries Online Resource 2: Robustness, uncertainty and adaptation analyses}\\[4pt]
Supplementary information for ``DIGEST: Personalized Counterfactual Diet Recommendation with a Gut--Brain Explainable Structural Twin''\\[2pt]
\textit{Journal of Healthcare Informatics Research}\\[2pt]
Yasamin Moghaddas, Arshia Ilaty and Amir M. Rahmani\\[2pt]
{\small Corresponding author: Yasamin Moghaddas, Department of Electrical Engineering and Computer Science, University of California, Irvine, Irvine, CA, USA. Email: ymoghaddas@uci.edu}
\end{center}
\bigskip

\section{Data Distributions}\label{app:data_distributions}

All panels use the 45 cohorts (45{,}000 patients, 1{,}305{,}000 transitions).

\begin{figure}[H]\centering
\includegraphics[width=\linewidth]{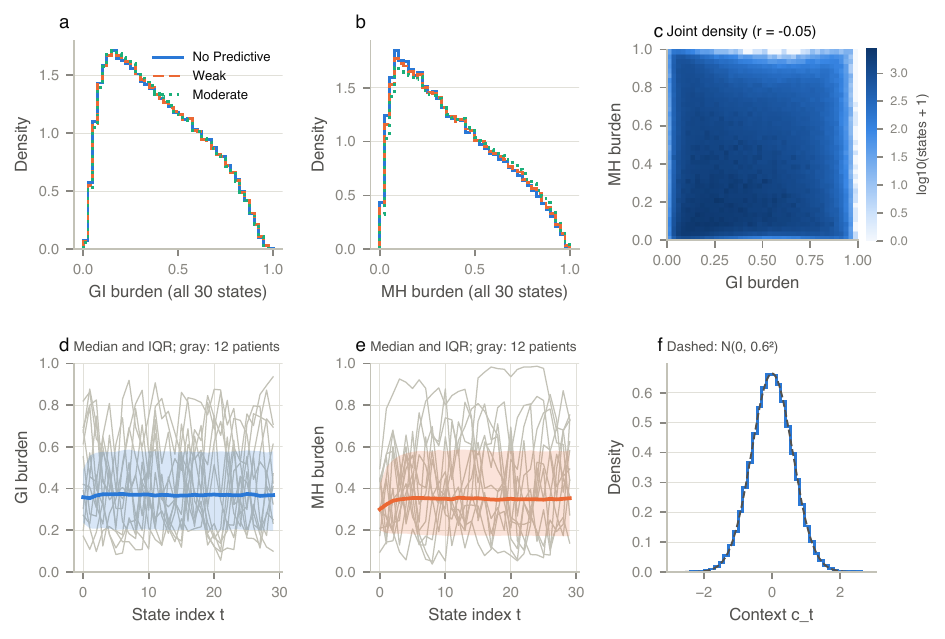}
\caption{Symptom states and context. (a, b) GI and MH burden over all 30 states, by scenario. The three scenarios have nearly identical marginal distributions, because they differ only in how phenotype shapes food sensitivity. (c) Joint density of GI and MH burden; the two are almost uncorrelated at the same time point (mean within-cohort $r=-0.05$). (d, e) Median and interquartile range of GI and MH burden over time, with 12 random patients in gray. Trajectories are stationary at the population level but vary strongly within patients. (f) Decision-time context follows its design distribution $\mathcal N(0,0.6^2)$.}
\label{fig:data_states}
\end{figure}

\begin{figure}[H]\centering
\includegraphics[width=\linewidth]{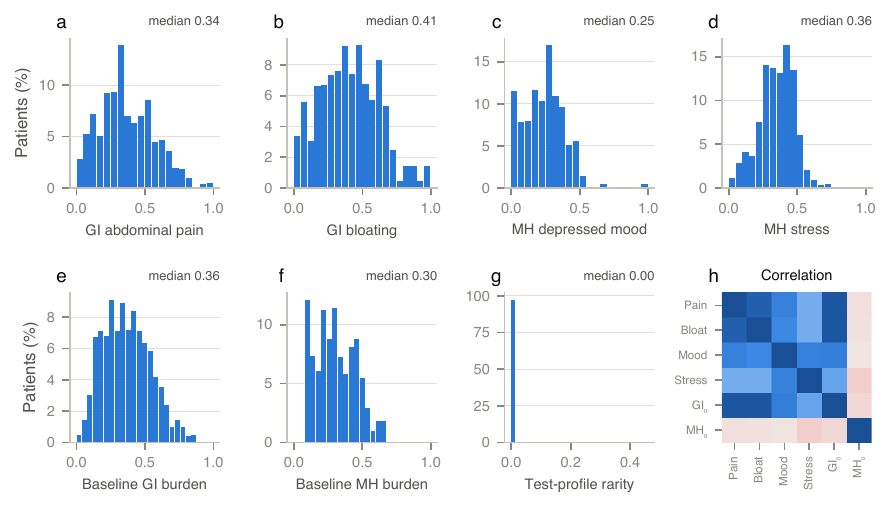}
\caption{Patient profiles. (a to d) The four phenotype drivers that all methods receive. (e, f) Baseline GI and MH burden. (g) Profile rarity of test patients, the mean standardized distance to the five nearest training patients in the space of the four drivers and two baseline states. Because every cohort draws its 1{,}000 patients from 70 source profiles, every test patient shares a profile with at least one training patient, and with at least five for 97\% of test decisions, so rarity is zero for most of them. (h) Correlation among drivers and baseline states. GI drivers track baseline GI closely, while baseline MH is nearly independent of all drivers.}
\label{fig:data_patients}
\end{figure}

\begin{figure}[H]\centering
\includegraphics[width=\linewidth]{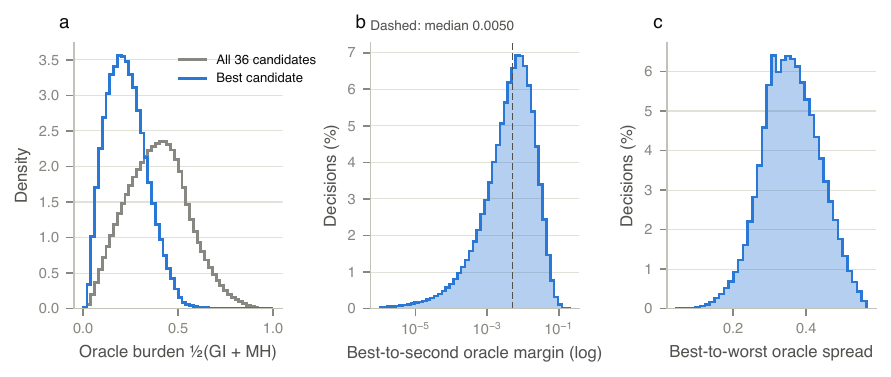}
\caption{The oracle burden landscape at each decision. (a) Burden of all 36 candidates and of the best candidate. (b) Margin between the best and second-best food, on a log scale. The median margin is 0.0050, so many decisions are near-ties and top-1 agreement is a strict metric. (c) Spread between the best and worst food. The typical spread is 0.36, so a poor choice costs far more than a near-miss.}
\label{fig:data_oracle}
\end{figure}

\begin{figure}[H]\centering
\includegraphics[width=\linewidth]{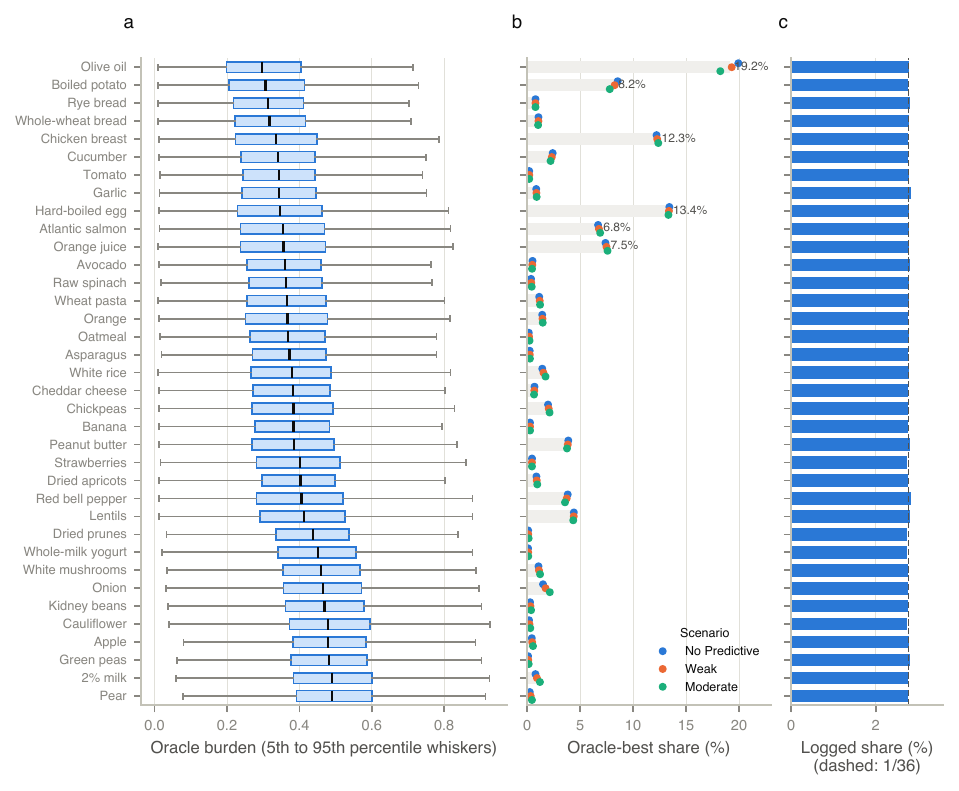}
\caption{Oracle burden by food. (a) Burden distribution of each food across all decisions, sorted by median. (b) Share of decisions in which each food is oracle-best; dots show the three scenarios. Olive oil, egg and chicken together are best in about 45\% of decisions. (c) Share of decisions in which each food was logged. Logging is close to uniform (2.73\% to 2.83\% per food against $1/36=2.78\%$), so every food has comparable factual support.}
\label{fig:data_foods}
\end{figure}

\begin{figure}[H]\centering
\includegraphics[width=0.9\linewidth]{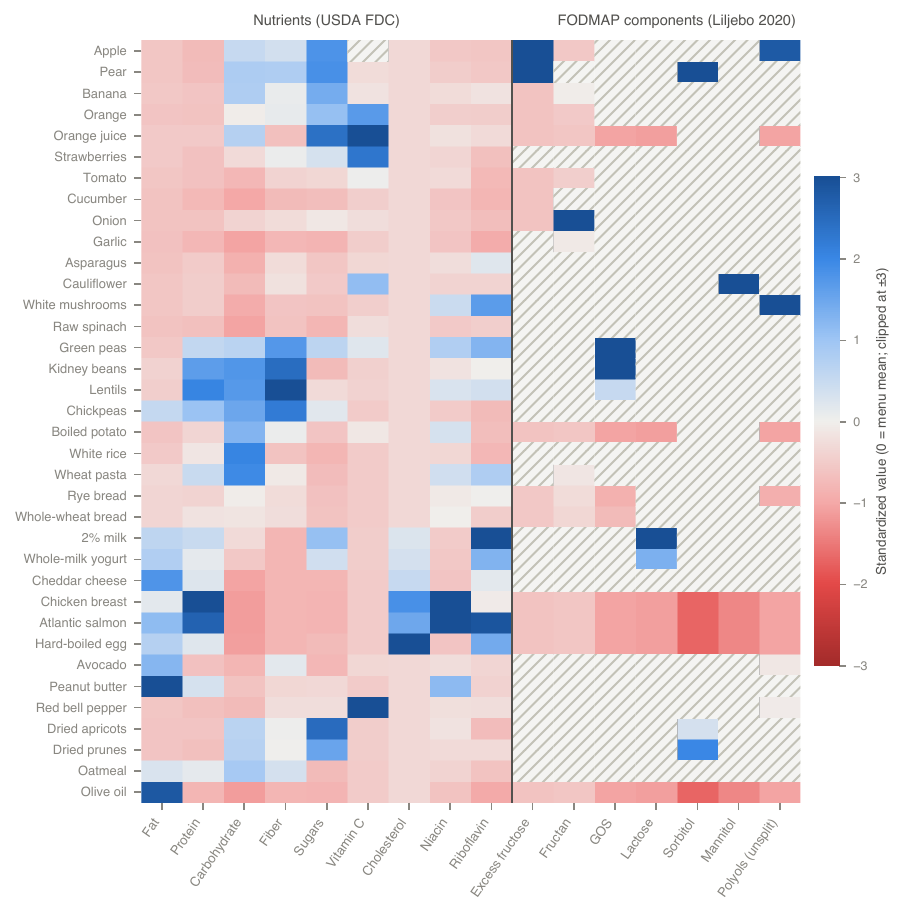}
\caption{The 16 food descriptors the models receive, standardized over the menu (blue above the menu mean, red below). Hatched cells are unknown and enter the models as the menu mean. FODMAP values are known for few foods, and the four structural zeros (chicken, salmon, egg, olive oil) are the only foods with every component known.}
\label{fig:data_catalog}
\end{figure}

\section{Robustness and Uncertainty}\label{app:robustness}

All panels use the 6{,}750 test patients (195{,}750 decisions). Intervals are 95\% percentile bootstraps over the 15 seed clusters. ``DIGEST, population only'' is the same fitted population model without the online-ridge patient layer; it reaches 31.7\% top-1 agreement and 0.0334 regret, against 39.5\% and 0.0213 with personalization.

\begin{figure}[H]\centering
\includegraphics[width=\linewidth]{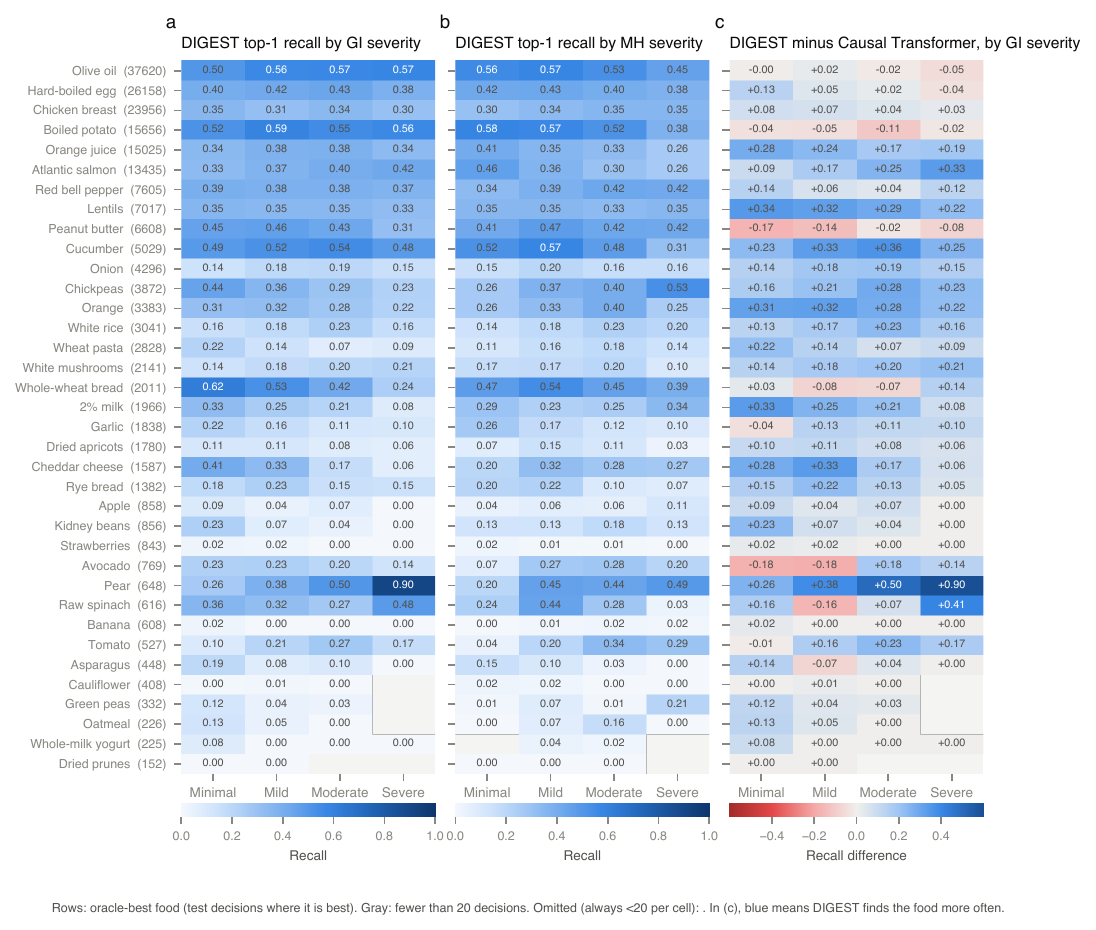}
\caption{Coverage across food $\times$ symptom-severity bins. Each row is a food, restricted to decisions where it is oracle-best; each column is the current GI or MH burden. (a, b) DIGEST top-1 recall, the share of those decisions in which DIGEST recommends that food. (c) DIGEST minus the Causal Transformer, the strongest baseline on top-1 agreement. Cells with fewer than 20 decisions are gray.}
\label{fig:cov_food_sev}
\end{figure}

\paragraph{Food $\times$ severity.} DIGEST's recall is stable across GI severity for the foods that are most often best: olive oil is found in 50\% to 57\% of its decisions in every GI bin. Recall is near zero for foods that are rarely best and lie close to better alternatives, such as dried prunes, bananas, cauliflower and strawberries. Compared with the Causal Transformer, DIGEST finds pears, lentils, cucumber, oranges, milk and chickpeas far more often (by 22 to 51 points of recall), while the Causal Transformer finds peanut butter and boiled potato slightly more often. DIGEST's advantage therefore comes mainly from foods whose benefit depends on the patient, not from the common low-carbohydrate defaults.

\begin{figure}[H]\centering
\includegraphics[width=\linewidth]{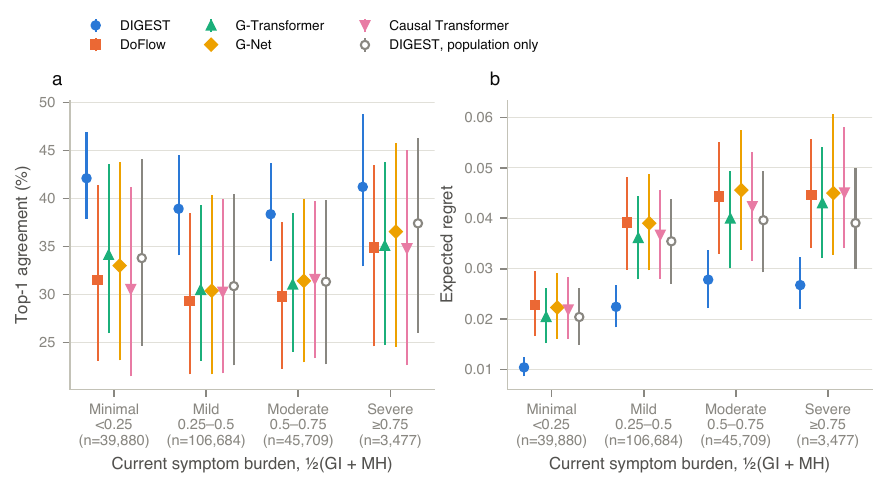}
\caption{Performance by current symptom burden, $\tfrac12(\mathrm{GI}+\mathrm{MH})$. The severe bin holds 3{,}477 decisions, so its intervals are wider than the others.}
\label{fig:perf_sev}
\end{figure}

\paragraph{Severity.} DIGEST has the lowest regret in every severity bin, from 0.010 (Causal Transformer 0.022) in the minimal bin to 0.027 (0.045) in the severe bin. Without personalization, regret rises to 0.039 in the severe bin, so the patient layer matters across the whole range of burden.

\paragraph{Rare profiles.} Profile rarity cannot be studied on this benchmark. Every cohort draws its 1{,}000 patients with replacement from 70 source profiles, so every test patient shares a profile with at least one training patient, and the mean distance to the five nearest training patients is zero for 97\% of test decisions. Test patients still have newly drawn response parameters, food assignments, contexts and noise, so the results measure generalization to new patients from the same source population, not to unseen baseline profiles.

\begin{figure}[H]\centering
\includegraphics[width=\linewidth]{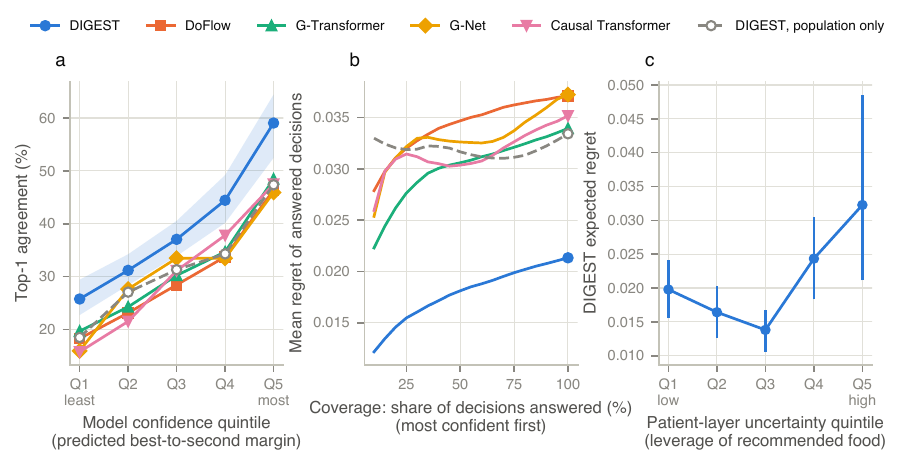}
\caption{Performance by uncertainty level. (a) Top-1 agreement by quintile of each model's own confidence, the predicted burden margin between its first and second choice. (b) Risk--coverage curves: mean regret over the most confident share of decisions. (c) DIGEST regret by quintile of the patient-layer leverage $h_j=f_j^\top(F^\top F+\lambda_pI)^{-1}f_j$ of the recommended food, an analytical ridge-based proxy for the uncertainty of that food's patient correction.}
\label{fig:perf_unc}
\end{figure}

\paragraph{Uncertainty.} Confidence is informative for every method. DIGEST's top-1 agreement rises from 25.8\% in its least confident quintile to 59.1\% in its most confident one (Causal Transformer 15.8\% to 47.5\%). If DIGEST answers only its most confident 25\% of decisions, regret falls from 0.0213 to 0.0155, while every baseline still has higher regret at 25\% coverage (0.0276 to 0.0322) than DIGEST has at full coverage. DIGEST's own leverage also flags risk: regret is 0.014 to 0.020 in the three lowest leverage quintiles and 0.032 in the highest, where the patient's history contains little evidence about the recommended food.

\begin{figure}[H]\centering
\includegraphics[width=0.78\linewidth]{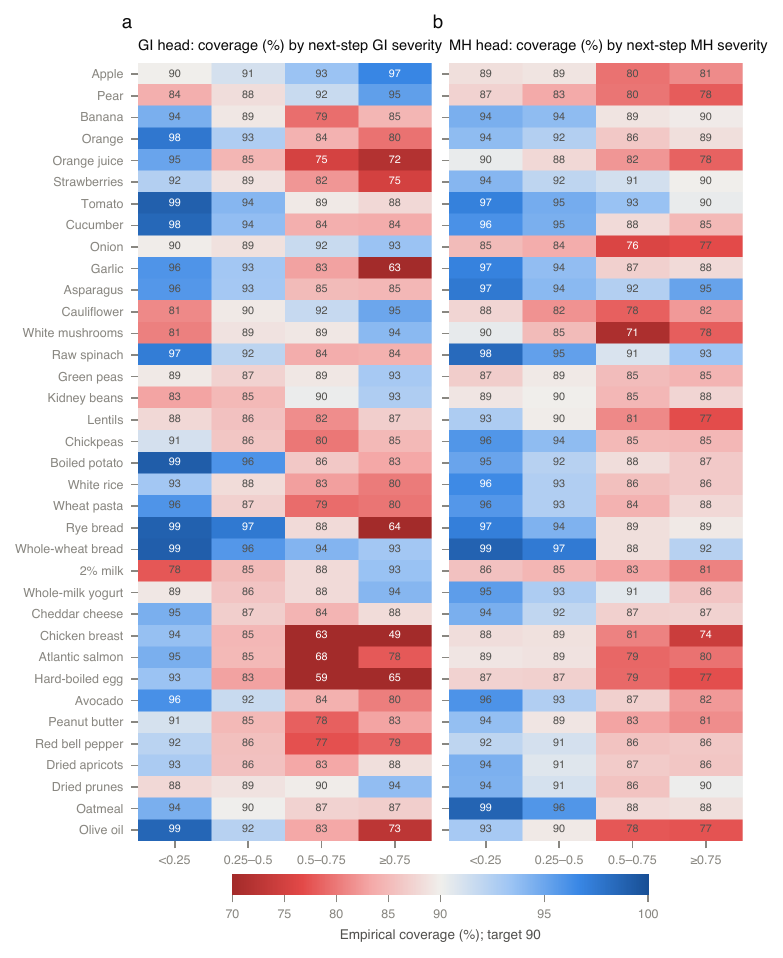}
\caption{Coverage (\%) of standard 90\% conformal intervals by logged food and next-step severity, for the GI head (a) and MH head (b). Red cells under-cover and blue cells over-cover. Cells with fewer than 20 decisions are gray.}
\label{fig:conformal_food}
\end{figure}

\paragraph{Conformal intervals.} Coverage by group is shown in the main text (Results, ``Uncertainty, Cold Start and Learning''). Standard intervals reach 89.9\% (GI) and 89.6\% (MH) coverage overall and are stable across the three scenarios. They under-cover when the patient layer is uncertain: in the highest-leverage quintile, coverage is 84.6\% for GI and 77.3\% for MH. Scaling by $\sqrt{1+h}$ restores 94.3\% and 91.4\% there, at nearly the same mean width (0.302 against 0.293 for GI; 0.372 against 0.379 for MH). Both variants under-cover outcomes in the 0.5 to 0.75 range (about 85\%), which points to outcome-dependent noise that leverage does not capture. Food-level coverage is in Figure~\ref{fig:conformal_food}.

\paragraph{Learning within a patient.} Performance by decision index is shown in the main text (Results, ``Uncertainty, Cold Start and Learning''). At the first decisions, DIGEST and its population-only model are close (32.7\% and 31.8\% top-1 at $t\le2$), as expected with almost no history. DIGEST then improves steadily, to 44.9\% at $t=24$ to 26, and its regret falls from 0.032 to 0.015 by the last decisions. The population-only model and the four baselines stay flat (Causal Transformer 30.5\% to 30.8\%), so the gain comes from the patient layer rather than from the history encoders of the neural models.

\begin{figure}[H]\centering
\includegraphics[width=\linewidth]{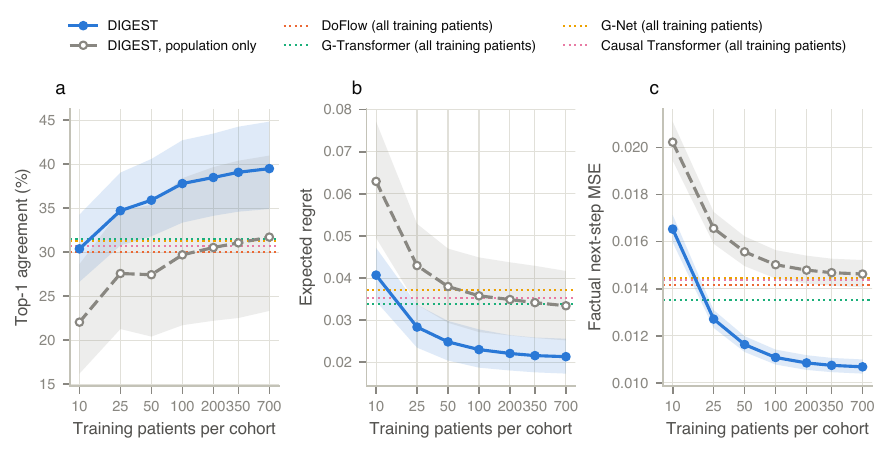}
\caption{Learning curves over the number of training patients per cohort. DIGEST and its population-only model are refit on nested random subsets (three per size; the full 700 once), with hyperparameters reselected on the same validation patients and scored on the same test patients. Dotted lines show the four baselines trained on all 700 patients.}
\label{fig:learning_curve}
\end{figure}

\paragraph{Learning across patients.} With only 25 training patients per cohort, DIGEST reaches 34.7\% top-1 agreement, 0.028 regret and 0.013 factual MSE. This already beats every baseline trained on all 700 patients on top-1 agreement and regret (top-1 30.0\% to 31.5\%, regret 0.034 to 0.037) and has lower factual MSE (0.013 against 0.014). Gains flatten after about 200 patients (38.5\% top-1 at 200, 39.5\% at 700). The patient layer adds a similar amount at every size, about 7 to 9 points of top-1 agreement and 0.012 to 0.022 regret, so personalization does not depend on a large training cohort. With 10 patients, DIGEST reaches 30.4\% top-1 and 0.041 regret, slightly below the baselines, which marks the lower limit of the population model.

\section{Cold-Start Priors and Few-Shot Adaptation}\label{app:coldstart}

The online-ridge patient layer equals a Bayesian linear update with a zero-mean isotropic prior, $\theta_i\sim\mathcal N(0,\sigma^2\lambda_p^{-1}I)$. We test whether a prior learned from training patients helps a new patient, especially in the first decisions. All variants share the fitted population model and the predict-before-update rule. \textbf{Current DIGEST} uses the zero-mean isotropic prior and reproduces the saved predictions exactly. The \textbf{meta-learned global prior} uses the empirical-Bayes mean and covariance of the training patients' coefficients. The \textbf{phenotype-regressed prior} predicts the prior mean from the patient's profile by ridge regression. The \textbf{similar-patient point prior} uses the kernel-weighted mean of the $k$ nearest training patients, with the current isotropic shrinkage around it. The \textbf{similar-patient Bayesian prior} uses the same mean with a covariance equal to the neighbors' between-patient spread plus the uncertainty of the weighted mean, inflated by $1/\mathrm{ESS}$ (ESS, effective sample size) when few neighbors carry the weight; its posterior covariance gives each prediction's interval.
Training patients' coefficients come from 5-fold cross-fitted population residuals, and their sampling noise is removed from the estimated spread (method of moments, with shrinkage of the $16\times16$ covariance toward an isotropic one). Similarity uses only information available before the first decision: the four drivers and the baseline state. Neighbors are training patients only. The neighbor count $k$, the prior scale and the covariance shrinkage are chosen on validation factual error; the oracle is used only for scoring.

\begin{figure}[H]\centering
\includegraphics[width=\linewidth]{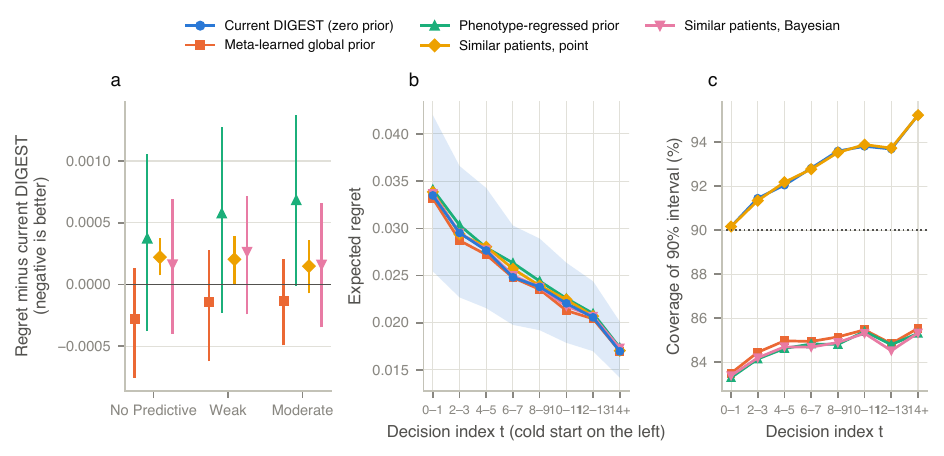}
\caption{Learned priors for the patient layer. (a) Paired regret difference from current DIGEST by scenario; negative values favor the learned prior. (b) Expected regret by decision index, from cold start ($t\le1$) onward; the band is the 95\% interval for current DIGEST. (c) Coverage of 90\% logit-scale predictive intervals for factual outcomes.}
\label{fig:coldstart}
\end{figure}

\paragraph{Findings.} No learned prior beats the zero-mean prior. The meta-learned global prior ties current DIGEST (regret difference $-0.0001$, 95\% interval $[-0.0006,+0.0002]$), so the validation-selected shrinkage is already close to the empirical-Bayes optimum. Similar-patient priors are slightly worse ($+0.0002$ regret each), and the phenotype-regressed prior is worst at cold start (regret 0.0316 against 0.0309 at $t\le1$). The result holds in all three scenarios, including Moderate, where phenotype is designed to shift food sensitivity. Validation chose the largest neighborhood offered ($k=350$, half of the training patients) in all 45 cohorts, which means it found no local similarity signal. This matches the simulator. Even in Moderate, phenotype shifts each food-sensitivity coefficient by only 0.02 to 0.04 (root mean square), against an individual spread of 0.32, so the profile explains about 1\% of the variance in a patient's food responses (the nonnegative GI FODMAP block has a somewhat larger shift). All variants converge after about four decisions.

\paragraph{Uncertainty in transferred coefficients.} Accounting for this uncertainty is necessary but not sufficient. The Bayesian variants' 90\% intervals cover only 84\% to 86\% of outcomes, even with the $1/\mathrm{ESS}$ inflation, because a covariance estimated from noisy coefficient vectors understates the true uncertainty. Intervals based on DIGEST's pooled residual variance cover 90\% at cold start and about 94\% overall. Model-based uncertainty for transferred coefficients should therefore be recalibrated, for example with the leverage-scaled conformal intervals of the main text.

\paragraph{When transfer could help.} Similar-patient initialization needs a pre-decision signal that predicts food response. Microbiome composition, prior food-challenge results or genotype could supply one in real data. The benchmark can test this directly by raising the phenotype-to-sensitivity slope beyond the Moderate scenario, which we leave to future work.


\begin{center}
{\large\bfseries Online Resource 3: Worked scenarios}\\[4pt]
Supplementary information for ``DIGEST: Personalized Counterfactual Diet Recommendation with a Gut--Brain Explainable Structural Twin''\\[2pt]
\textit{Journal of Healthcare Informatics Research}\\[2pt]
Yasamin Moghaddas, Arshia Ilaty and Amir M. Rahmani\\[2pt]
{\small Corresponding author: Yasamin Moghaddas, Department of Electrical Engineering and Computer Science, University of California, Irvine, Irvine, CA, USA. Email: ymoghaddas@uci.edu}
\end{center}
\bigskip

\section{Worked Scenarios}\label{app:scenarios}

This appendix walks through DIGEST on small examples. Each example uses a reduced menu of six foods and four of the 16 named descriptors, so every number can be followed by hand. The descriptor values, population logits and hidden sensitivities are chosen for illustration, as are the probabilities in Scenario~3. Everything else is computed with the online-ridge equations of Section 3.4 of the main text, using the penalty $\lambda_p=10$ (selected in all 45 cohorts) and residual variance $\hat R=0.06$. All scenarios rank foods by the benchmark burden with equal GI and MH weight ($w=0.5$), the convention used for every method comparison. The weight can be set per patient (learned from a few preference questions; main text): it changes only the final weighted sum of the two predicted outcomes, not the predictions or the patient layer, and Scenario~3 shows how it changes the choice. 

\begin{tcolorbox}[enhanced,colback=softgray,colframe=softgray,arc=2pt,left=6pt,right=6pt,fontupper=\small]
\textbf{Legend.}\enspace
\faIcon{user}~patient \quad
\faIcon{utensils}~food \quad
\GIb~gastrointestinal head \quad
\MHb~mental-health head \quad
\rec~recommended food \quad
\up/\down~predicted burden rises/falls \quad
\faIcon{lock}~hidden from the model \quad
\faIcon{sync-alt}~patient refit
\end{tcolorbox}

\begin{table}[h]\centering\small
\begin{tabular}{@{}l>{\centering\arraybackslash}p{1.5cm}>{\centering\arraybackslash}p{1.9cm}>{\centering\arraybackslash}p{1.5cm}>{\centering\arraybackslash}p{1.5cm}@{}}
\toprule
\faIcon{utensils}~Food & Fiber & Excess fructose & Sorbitol & Lactose\\\midrule
Apple & $+0.6$ & $+1.2$ & $+1.0$ & $-0.3$\\
Pear & $+0.9$ & $+1.4$ & $+1.3$ & $-0.3$\\
Mango & $+0.3$ & $+1.1$ & $-0.3$ & $-0.3$\\
Yogurt & $-0.7$ & $-0.6$ & $-0.4$ & $+2.2$\\
White rice & $-0.5$ & $-0.6$ & $-0.4$ & $-0.3$\\
Grilled chicken & $-0.8$ & $-0.6$ & $-0.4$ & $-0.3$\\\bottomrule
\end{tabular}
\caption{Reduced menu used in all scenarios. Values are standardized and menu-centered descriptors $f_j$, as DIGEST sees them. They are illustrative, not catalog values.}
\label{tab:toy_menu}
\end{table}

\Needspace{14\baselineskip}
\begin{scenario}{stopwatch}{Scenario 1. Anatomy of one decision}

\begin{infobox}{user}
\textbf{Patient P1}, decision $t$. Current state $s_{t,\GI}=0.55$, $s_{t,\MH}=0.47$, context $c_t=0.3$. This is the patient's first decision, so there is no history yet and $\theta_{\GI}=\theta_{\MH}=\bm 0$.
\end{infobox}

\medskip
\begin{center}
\begin{tikzpicture}[node distance=5mm,
  st/.style={draw=gbdtblue,fill=softblue,rounded corners=2pt,minimum height=9mm,text width=2.75cm,
  align=center,font=\scriptsize\sffamily},>={Stealth[length=2mm]}]
\node[st](a){\faIcon{calculator}\\\textbf{1. Predict}\\all 6 candidates};
\node[st,right=of a](b){\faIcon{check-circle}\\\textbf{2. Recommend}\\lowest burden};
\node[st,right=of b](c){\faIcon{eye}\\\textbf{3. Observe}\\logged food, outcome};
\node[st,right=of c](d){\faIcon{sync-alt}\\\textbf{4. Refit}\\$\theta$ from history};
\draw[->,thick,gbdtblue](a)--(b);\draw[->,thick,gbdtblue](b)--(c);\draw[->,thick,gbdtblue](c)--(d);
\draw[->,thick,dashed,gbdtgray](d.south) to[out=-150,in=-30] node[below,font=\scriptsize]{next decision}(a.south);
\end{tikzpicture}
\end{center}

\begin{stepbox}{Step 1}
The frozen population model gives a logit $z^{\rm pop}_{jq}$ for each food and head. The patient correction $f_j^\top\theta_q$ is zero, so the prediction equals the population prediction.
\end{stepbox}

\begin{stepbox}{Step 2}
The equal-weight burden $\widehat B_j=\tfrac12(\hat p_{j,\GI}+\hat p_{j,\MH})$ is lowest for Apple, so DIGEST recommends Apple (left half of Table~\ref{tab:s1}).
\end{stepbox}

\begin{stepbox}{Step 3}
The logging policy draws a food at random. Here it happens to be Apple. The patient's next state is $s_{t+1,\GI}=0.58$ and $s_{t+1,\MH}=0.44$. GI is much worse than predicted.
\end{stepbox}

\begin{stepbox}{Step 4}
The logged food and its population-model residual join the patient's history. Each head then refits its ridge coefficients from that history (Section 3.4 of the main text):
\[
y_\GI=\mathrm{logit}(0.58)=0.323,\qquad r_\GI=y_\GI-z^{\rm pop}_{\rm Apple,\GI}=0.323-(-0.350)=\mathbf{0.673}.
\]
With a single row $b=f_{\rm Apple}$, the ridge solution reduces to a scaled copy of $b$:
\[
\hat\theta_\GI=(bb^\top+\lambda_pI)^{-1}b\,r_\GI=\frac{r_\GI}{b^\top b+\lambda_p}\,b=\frac{0.673}{2.89+10}\,b
=(\underbrace{0.031}_{\text{fiber}},\ \underbrace{0.063}_{\text{fructose}},\ \underbrace{0.052}_{\text{sorbitol}},\ \underbrace{-0.016}_{\text{lactose}}).
\]
The MH residual is small ($r_\MH=0.059$), so $\hat\theta_\MH$ barely moves.
\end{stepbox}

\begin{center}\small
\setlength{\tabcolsep}{4.5pt}
\begin{tabular}{@{}l ccc c cccc@{}}
\toprule
& \multicolumn{3}{c}{Decision $t$ (no history)} && \multicolumn{4}{c}{Decision $t{+}1$ (after one refit)}\\
\cmidrule{2-4}\cmidrule{6-9}
\faIcon{utensils}~Food & $\hat p_\GI$ & $\hat p_\MH$ & $\widehat B$ && $f_j^\top\theta_\GI$ & $\hat p_\GI$ & $\hat p_\MH$ & $\widehat B$\\\midrule
\rowcolor{rowhl}Apple \rec & 0.414 & 0.426 & \textbf{0.420} && $+0.151$ & 0.451 & 0.430 & 0.440 \up\\
Pear & 0.426 & 0.431 & 0.429 && $+0.188$ & 0.472 & 0.435 & 0.454 \up\\
Mango & 0.439 & 0.451 & 0.445 && $+0.067$ & 0.455 & 0.452 & 0.454 \up\\
Yogurt & 0.402 & 0.463 & 0.433 && $-0.115$ & 0.375 & 0.461 & \cellcolor{rowhl}\textbf{0.418} \down\,\rec\\
White rice & 0.475 & 0.488 & 0.481 && $-0.069$ & 0.458 & 0.486 & 0.472 \down\\
Grilled chicken & 0.488 & 0.475 & 0.481 && $-0.079$ & 0.468 & 0.474 & 0.471 \down\\\bottomrule
\end{tabular}
\captionof{table}{Scenario 1 predictions before and after one online-ridge refit. Population logits are held fixed between the two decisions so that only the patient layer changes.}
\label{tab:s1}
\end{center}

\begin{insight}
A single reaction to Apple changed predictions for foods the patient has not eaten. Pear rose even more than Apple, because it carries more excess fructose and sorbitol, the directions that absorbed the error. Mango rose less, because it is high in fructose but low in sorbitol. A per-food model would have changed only Apple's estimate. The recommendation moved from Apple to Yogurt.
\end{insight}

\begin{caveat}
One observation cannot tell fructose from sorbitol or fiber. With one observation, the refit spreads credit along the full descriptor direction of the eaten food, in proportion to $b$. Because descriptors are menu-centered, foods low in these components (Yogurt, rice, chicken) also move, in the opposite direction. Separating the components requires more varied foods, as Scenario~2 shows.
\end{caveat}
\end{scenario}

\Needspace{14\baselineskip}
\begin{scenario}{users}{Scenario 2. Same menu, same foods, different patients}

Two patients start from the same population model and happen to log the same 12 foods with the same noise draws. Only their hidden sensitivities differ. We show the GI head.

\medskip
\noindent
\begin{minipage}[t]{0.485\linewidth}\vspace{0pt}
\begin{infobox}[softred]{user}
\textbf{Patient A}\quad fructose-sensitive\\[2pt]
\faIcon{lock}~Hidden $\delta_A=(0,\ 0.9,\ 0.3,\ 0)$\\
\faIcon{bullseye}~Oracle-best food: \textbf{Yogurt}
\end{infobox}
\end{minipage}\hfill
\begin{minipage}[t]{0.485\linewidth}\vspace{0pt}
\begin{infobox}[softblue]{user}
\textbf{Patient B}\quad lactose-sensitive\\[2pt]
\faIcon{lock}~Hidden $\delta_B=(0,\ 0,\ 0,\ 1.0)$\\
\faIcon{bullseye}~Oracle-best food: \textbf{Apple}
\end{infobox}
\end{minipage}

\medskip
\begin{infobox}[softgray]{random}
\textbf{Logged foods} (uniform draws): chicken, yogurt, rice, chicken, yogurt, rice, chicken, pear, apple, pear, pear, chicken.
\end{infobox}

\begin{center}\small
\setlength{\tabcolsep}{4pt}
\begin{tabular}{@{}c cc c cc c cc@{}}
\toprule
& \multicolumn{2}{c}{Patient A: $\hat\theta_\GI$} && \multicolumn{2}{c}{Patient B: $\hat\theta_\GI$} && \multicolumn{2}{c}{Eaten so far}\\
\cmidrule{2-3}\cmidrule{5-6}\cmidrule{8-9}
$t$ & (fib, fru, sor, lac) & \rec & & (fib, fru, sor, lac) & \rec & & Yogurt & Fruit\\\midrule
0 & $(0,\ 0,\ 0,\ 0)$ & \cellcolor{rowhl}Yogurt && $(0,\ 0,\ 0,\ 0)$ & Yogurt && 0 & 0\\
1 & $(.05,\ .03,\ .02,\ .02)$ & \cellcolor{rowhl}Yogurt && $(.02,\ .02,\ .01,\ .01)$ & Yogurt && 0 & 0\\
3 & $(.09,\ .08,\ .06,\ -.01)$ & \cellcolor{rowhl}Yogurt && $(-.07,\ -.06,\ -.04,\ \mathbf{.36})$ & \cellcolor{rowhl}Apple && 1 & 0\\
7 & $(.17,\ .15,\ .10,\ -.02)$ & \cellcolor{rowhl}Yogurt && $(-.07,\ -.06,\ -.04,\ .53)$ & \cellcolor{rowhl}Apple && 2 & 0\\
11 & $(.23,\ \mathbf{.33},\ \mathbf{.29},\ -.01)$ & \cellcolor{rowhl}Yogurt && $(-.07,\ -.06,\ -.05,\ .53)$ & \cellcolor{rowhl}Apple && 2 & 3\\\midrule
Truth & $(0,\ .9,\ .3,\ 0)$ & Yogurt && $(0,\ 0,\ 0,\ 1.0)$ & Apple && & \\\bottomrule
\end{tabular}
\captionof{table}{Scenario 2: patient coefficients and recommendations before each decision $t$. Shaded cells match the oracle-best food. The last two columns count yogurts and fruits (apple, pear) logged before decision $t$.}
\label{tab:s2}
\end{center}

\begin{center}\small
\setlength{\tabcolsep}{4pt}
\begin{tabular}{@{}l cc c cc@{}}
\toprule
& \multicolumn{2}{c}{Patient A} && \multicolumn{2}{c}{Patient B}\\
\cmidrule{2-3}\cmidrule{5-6}
\faIcon{utensils}~Food & $\hat p_\GI$ & Oracle && $\hat p_\GI$ & Oracle\\\midrule
Apple & 0.619 & 0.737 && \cellcolor{rowhl}\textbf{0.342} & \textbf{0.343}\\
Pear & 0.681 & 0.794 && 0.344 & 0.354\\
Mango & 0.527 & 0.657 && 0.384 & 0.366\\
Yogurt & \cellcolor{rowhl}\textbf{0.290} & \textbf{0.257} && 0.704 & 0.858\\
White rice & 0.370 & 0.319 && 0.455 & 0.401\\
Grilled chicken & 0.365 & 0.330 && 0.472 & 0.413\\\bottomrule
\end{tabular}
\captionof{table}{Scenario 2: GI predictions after 12 transitions against the oracle means. Bold marks the lowest value in each column.}
\label{tab:s2_end}
\end{center}

\begin{insight}
The same population model and the same logged foods lead to opposite recommendations. One yogurt is enough to flip Patient B's recommendation to Apple: the lactose coefficient reaches 0.36 after the first yogurt and 0.53 after the second. Patient A's fructose coefficient grows before any fruit is eaten, because lower-than-expected symptoms after low-fructose foods are evidence too when descriptors are menu-centered. It then jumps once pears and an apple are eaten. Patient A is matched to the oracle-best food at every decision, because the population model already favors Yogurt. Patient B is matched from $t=3$ onward.

The penalty sets how quickly DIGEST trusts a patient's own data. With $\lambda_p=10$, the coefficients stay well below their true size (0.53 against 1.0 for Patient B), yet the ranking is already correct. A smaller penalty would adapt faster but would also chase noise. DIGEST selects $\lambda_p$ on factual validation error only. The coefficients are point estimates; how much of the patient's history supports each food's prediction is reported separately by its leverage (main text).
\end{insight}

\begin{caveat}
After 12 steps Patient A's coefficients are still shrunken estimates: fiber is overestimated (0.23 against 0) and fructose underestimated (0.33 against 0.9), because fiber, fructose and sorbitol rise together in this menu and the penalty shrinks all of them. The coefficients always state exactly why DIGEST ranks the foods as it does, and here the ranking is already correct; separating correlated properties needs more varied foods, so early coefficients describe the patient's current evidence rather than a measured sensitivity profile.
\end{caveat}
\end{scenario}

\Needspace{14\baselineskip}
\begin{scenario}{balance-scale}{Scenario 3. Why GI and MH are predicted together}

Consider three foods for one patient at one decision, after personalization.

\begin{center}
\begin{tikzpicture}[x=9cm,y=4.6mm,font=\scriptsize\sffamily]
\foreach \name/\g/\m/\y in {Food X/0.30/0.62/4,Food Y/0.45/0.40/2,Food Z/0.55/0.35/0}{
  \node[anchor=east] at (-0.02,\y+0.5) {\name};
  \fill[gbdtteal!80] (0,\y+0.55) rectangle (\g,\y+1.15);
  \fill[gbdtpurple!75] (0,\y-0.15) rectangle (\m,\y+0.45);
  \node[anchor=west] at (\g+0.01,\y+0.85) {\g};
  \node[anchor=west] at (\m+0.01,\y+0.15) {\m};
}
\draw[gbdtgray] (0,-0.5)--(0,5.5);
\draw[gbdtgray] (0,-0.5)--(0.7,-0.5);
\foreach \x in {0,0.2,0.4,0.6}{\draw[gbdtgray](\x,-0.5)--(\x,-0.7) node[below]{\x};}
\node[below] at (0.35,-1.6) {predicted probability};
\fill[gbdtteal!80] (0.75,4.2) rectangle (0.78,4.8); \node[anchor=west] at (0.79,4.5) {GI};
\fill[gbdtpurple!75] (0.75,3.2) rectangle (0.78,3.8); \node[anchor=west] at (0.79,3.5) {MH};
\end{tikzpicture}
\end{center}

\begin{center}\small
\begin{tabular}{@{}lccccc@{}}
\toprule
\faIcon{utensils}~Food & \GIb~$\hat p_\GI$ & \MHb~$\hat p_\MH$ & $\widehat B$ & GI-only choice & MH-only choice\\\midrule
Food X & \textbf{0.30} & 0.62 & 0.460 & \faIcon{check} & \\
\rowcolor{rowhl}Food Y \rec & 0.45 & 0.40 & \textbf{0.425} & & \\
Food Z & 0.55 & \textbf{0.35} & 0.450 & & \faIcon{check}\\\bottomrule
\end{tabular}
\captionof{table}{Scenario 3: a GI-only recommender picks X and an MH-only recommender picks Z. The equal-weight burden picks Y, which is acceptable on both.}
\label{tab:s3}
\end{center}

\begin{insight}
A food that is best for one outcome can be poor for the other. Scoring both heads for every candidate lets the decision rule trade them off explicitly. The equal weighting is a benchmark convention (Section 3.5 of the main text). With a GI-leaning weight $w=0.7$ the same predictions favor Food X ($0.7\cdot0.30+0.3\cdot0.62=0.396$), and with an MH-leaning weight $w=0.3$ they favor Food Z ($0.410$, against $0.415$ for Y). A patient's own weight therefore changes the recommendation without refitting the model.
\end{insight}
\end{scenario}

\Needspace{14\baselineskip}
\begin{scenario}{shield-alt}{Scenario 4. What DIGEST never sees}

\begin{minipage}[t]{0.485\linewidth}\vspace{0pt}
\begin{infobox}[softteal]{eye}
\textbf{Available at decision $t$:} the current GI and MH state and the scalar context; the four baseline drivers $d_i$; past logged foods and their outcomes; and the 16 descriptors of every menu food.
\end{infobox}
\end{minipage}\hfill
\begin{minipage}[t]{0.485\linewidth}\vspace{0pt}
\begin{infobox}[softred]{eye-slash}
\textbf{Never available to DIGEST:} the outcome of decision $t$ before scoring; outcomes of foods that were not eaten; oracle means at any stage; the hidden sensitivities $\delta_i$ and coupling $\kappa_i$; and the simulator memory $g_t$ and response function.
\end{infobox}
\end{minipage}

\medskip
\begin{center}
\begin{tikzpicture}[>={Stealth[length=2mm]},font=\scriptsize\sffamily]
\draw[->,thick,gbdtgray] (0,0)--(13.2,0) node[right]{time};
\foreach \x/\l in {0.4/$t$,6.6/$t{+}1$,12.6/$t{+}2$}{\draw[thick,gbdtgray](\x,0.15)--(\x,-0.15) node[below]{\l};}
\node[fill=softblue,rounded corners=2pt,draw=gbdtblue] at (2.0,0.75) {\faIcon{calculator}~score 36 foods};
\node[fill=softteal,rounded corners=2pt,draw=gbdtteal] at (4.0,-0.85) {\faIcon{eye}~outcome seen};
\node[fill=softgray,rounded corners=2pt,draw=gbdtgray] at (5.6,0.75) {\faIcon{sync-alt}~refit};
\node[fill=softblue,rounded corners=2pt,draw=gbdtblue] at (8.2,0.75) {\faIcon{calculator}~score 36 foods};
\node[fill=softteal,rounded corners=2pt,draw=gbdtteal] at (10.2,-0.85) {\faIcon{eye}~outcome seen};
\node[fill=softgray,rounded corners=2pt,draw=gbdtgray] at (11.8,0.75) {\faIcon{sync-alt}~refit};
\node[fill=softred,rounded corners=2pt,draw=gbdtred,text width=3.2cm,align=center] at (6.6,-1.9)
  {\faIcon{lock}~oracle file: read once per cohort, after all predictions are frozen};
\end{tikzpicture}
\end{center}

\begin{insight}
Each recommendation is made before its own outcome exists for the model. The oracle is used only to score saved predictions, never to fit, tune or select a model. This rule applies equally to DIGEST and to every comparator.
\end{insight}
\end{scenario}


\begin{center}
{\large\bfseries Online Resource 4: Extended visualizations}\\[4pt]
Supplementary information for ``DIGEST: Personalized Counterfactual Diet Recommendation with a Gut--Brain Explainable Structural Twin''\\[2pt]
\textit{Journal of Healthcare Informatics Research}\\[2pt]
Yasamin Moghaddas, Arshia Ilaty and Amir M. Rahmani\\[2pt]
{\small Corresponding author: Yasamin Moghaddas, Department of Electrical Engineering and Computer Science, University of California, Irvine, Irvine, CA, USA. Email: ymoghaddas@uci.edu}
\end{center}
\bigskip

\section{Extended Visualizations}\label{esm4}

All panels use the 45 cohorts (seeds 303101--303115; 6{,}750 test patients, 195{,}750 decisions). ``DIGEST, population only'' is the same fitted population model without the online-ridge patient layer.

\begin{figure}[H]\centering
\includegraphics[width=\linewidth]{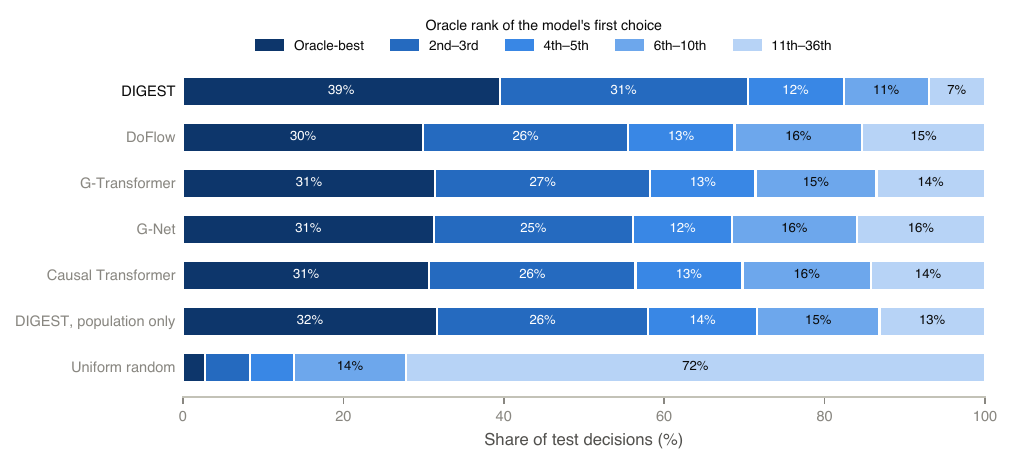}
\caption{Oracle rank of each model's first choice. DIGEST's recommendation is oracle-best or second to third best in 70\% of decisions, against 56\% to 58\% for the adapted baselines, and falls outside the oracle's top ten in 7\% of decisions, against 14\% to 16\%.}
\end{figure}

\begin{figure}[H]\centering
\includegraphics[width=\linewidth]{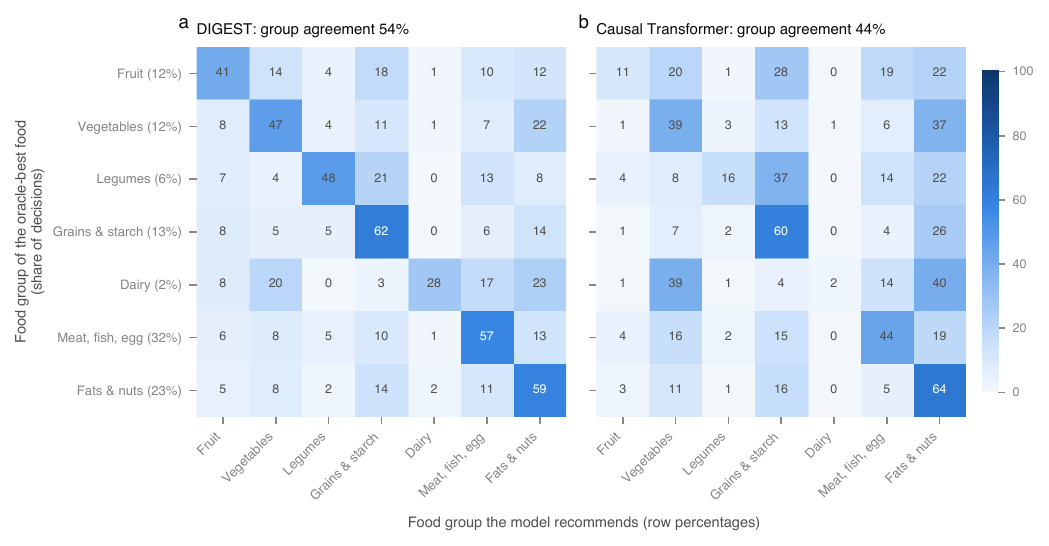}
\caption{Food group of the oracle-best food (rows) against the food group each model recommends (columns, row percentages). DIGEST recommends the correct group in 54\% of decisions and the Causal Transformer in 44\%. When fruit or dairy is oracle-best, the Causal Transformer rarely recommends the right group (11\% and 2\%, against 41\% and 28\% for DIGEST).}
\end{figure}

\begin{figure}[H]\centering
\includegraphics[width=\linewidth]{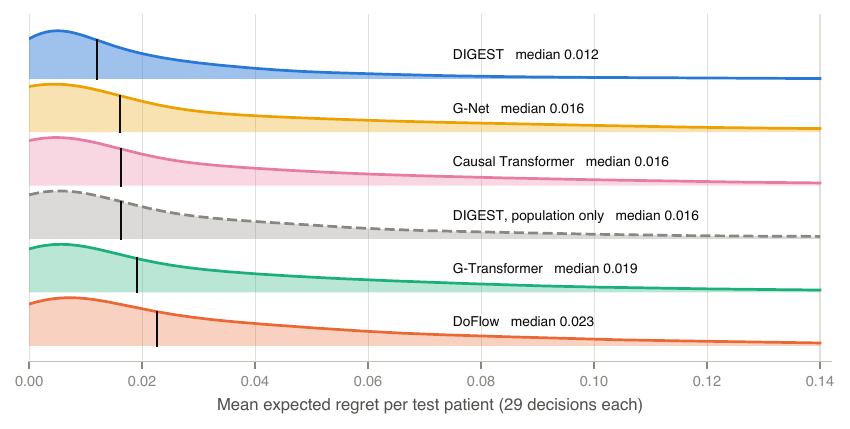}
\caption{Distribution of mean expected regret per test patient for each method. Vertical marks are medians.}
\end{figure}

\begin{figure}[H]\centering
\includegraphics[width=\linewidth]{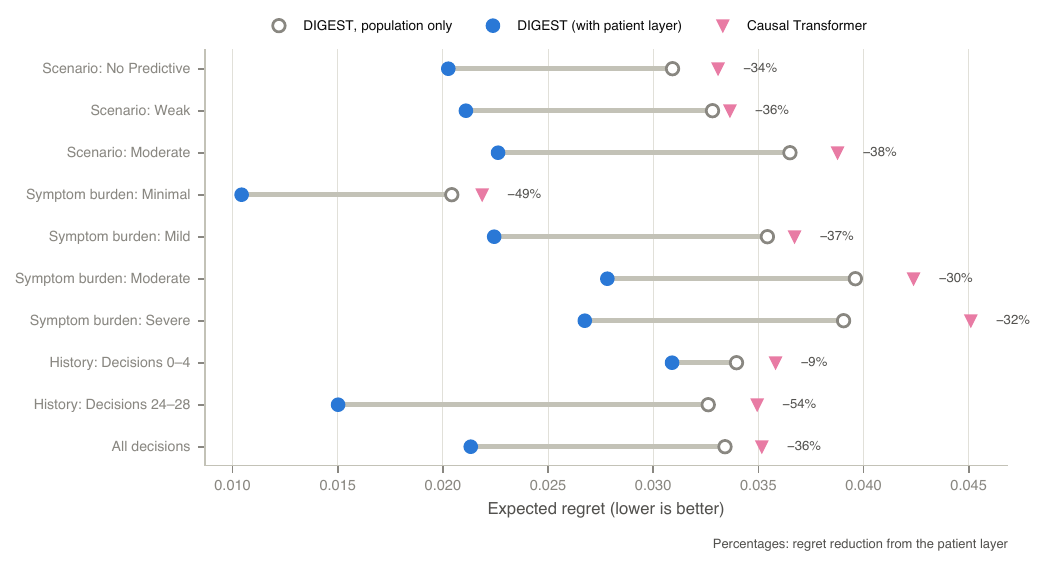}
\caption{Expected regret with and without the patient layer in each subgroup, with the Causal Transformer for reference. The patient layer reduces regret by 36\% overall, most late in a patient's history (54\% at decisions 24 to 28) and for minimal symptoms (49\%), and least at cold start (9\% at decisions 0 to 4).}
\end{figure}

\begin{figure}[H]\centering
\includegraphics[width=\linewidth]{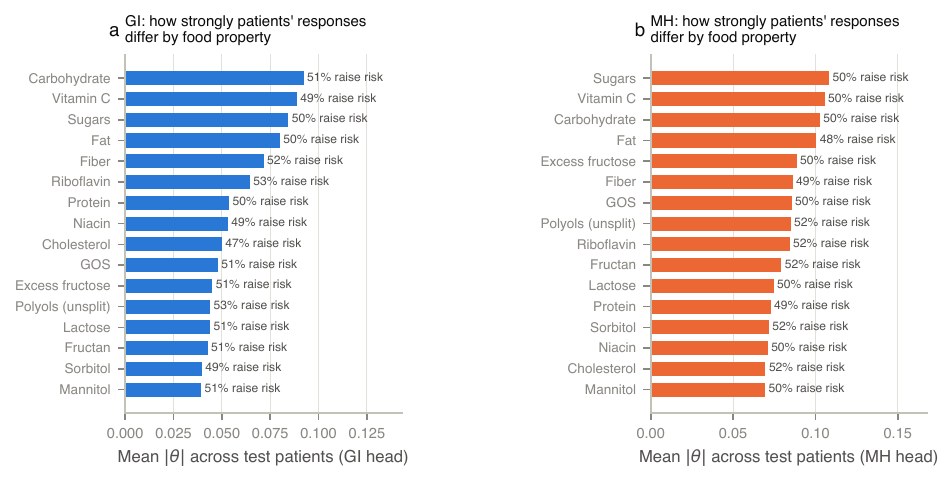}
\caption{Mean absolute online-ridge coefficient per food descriptor across test patients after their full history, for each outcome head. Labels give the share of patients whose coefficient raises predicted burden. These are model estimates of between-patient differences, not measured physiological sensitivities.}
\end{figure}

\begin{figure}[H]\centering
\includegraphics[width=\linewidth]{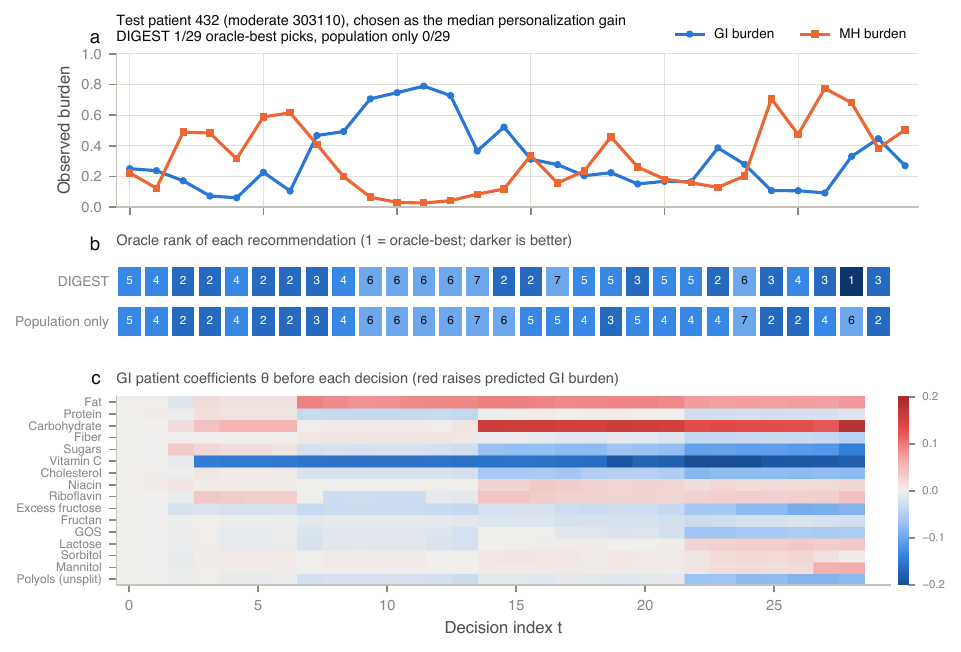}
\caption{A typical test patient, selected as the median regret reduction from the patient layer: (a) observed GI and MH burden, (b) oracle rank of each recommendation from DIGEST and from the population-only model, and (c) the patient's GI coefficients before each decision.}
\end{figure}

\begin{figure}[H]\centering
\includegraphics[width=\linewidth]{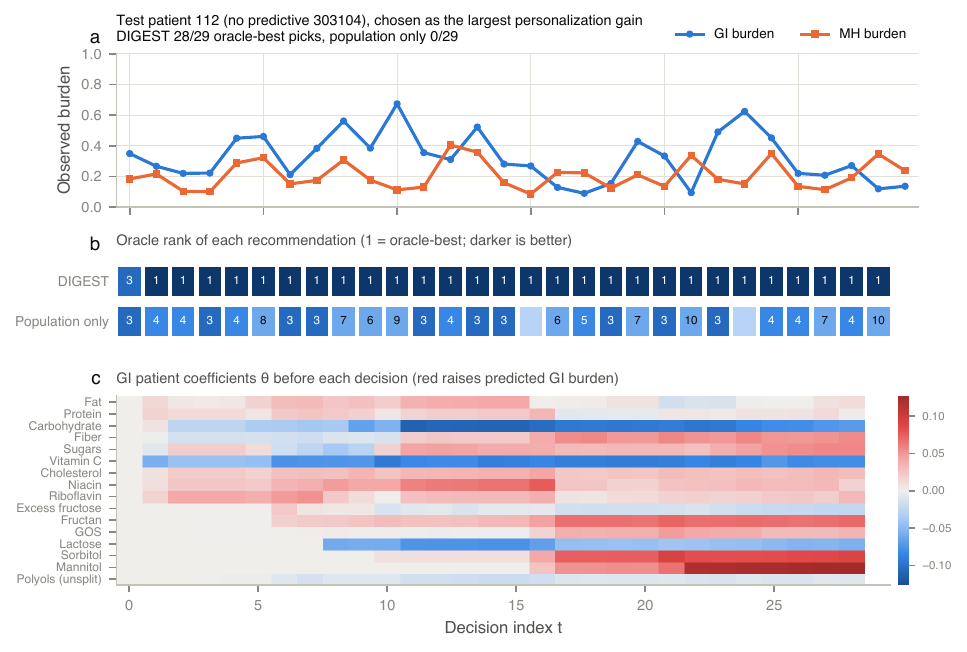}
\caption{The test patient with the largest personalization gain, shown in the same layout. This is the most favorable case, included for illustration only.}
\end{figure}

\begin{figure}[H]\centering
\includegraphics[width=\linewidth]{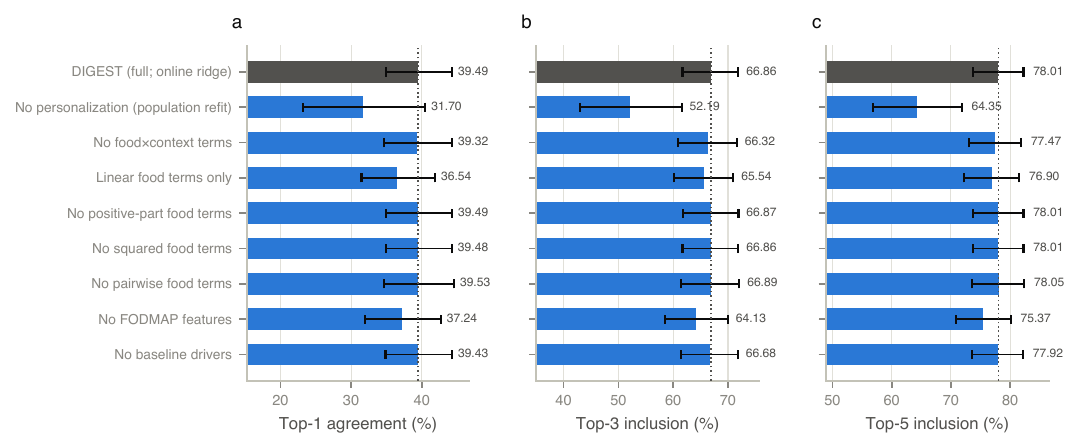}
\caption{Bar-chart view of the DIGEST component ablations: top-1 agreement and top-3 and top-5 inclusion with 95\% seed-cluster intervals.}
\end{figure}

\begin{figure}[H]\centering
\includegraphics[width=\linewidth]{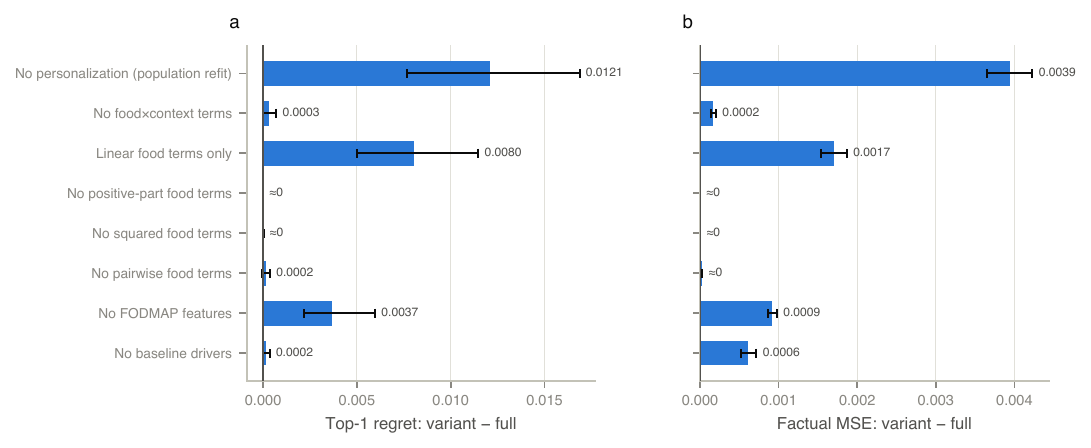}
\caption{Bar-chart view of paired differences in regret and factual MSE, variant minus full DIGEST, with 95\% seed-cluster intervals.}
\end{figure}


\begin{center}
{\large\bfseries Online Resource 5: Explainability report}\\[4pt]
Supplementary information for ``DIGEST: Personalized Counterfactual Diet Recommendation with a Gut--Brain Explainable Structural Twin''\\[2pt]
\textit{Journal of Healthcare Informatics Research}\\[2pt]
Yasamin Moghaddas, Arshia Ilaty and Amir M. Rahmani\\[2pt]
{\small Corresponding author: Yasamin Moghaddas, Department of Electrical Engineering and Computer Science, University of California, Irvine, Irvine, CA, USA. Email: ymoghaddas@uci.edu}
\end{center}
\bigskip

\section*{Summary}
\noindent Because DIGEST is built from named food descriptors in a simple algebraic form, Shapley values over the 16 descriptors can be computed \emph{exactly} in closed form. They match brute-force Shapley values over all $2^{16}$ coalitions to $10^{-16}$ and the \texttt{shap} library's exact explainer to $10^{-14}$, and take about 0.4\,ms for all 36 foods. Across 195{,}750 test decisions, carbohydrate, sugars and fat explain the most, and the patient layer accounts for 25\% (GI) and 34\% (MH) of each explanation on average. The patient layer's share grows from 6--8\% at the first decisions to 32\% (GI) and 41\% (MH) by the last, so explanations become personal as history accumulates. The same food is explained differently for different patients: for 2\% milk, lactose raises predicted GI burden for about half of patients and lowers it for the other half. LIME (local interpretable model-agnostic explanations) approximates these attributions only partly (rank correlation 0.77 at best, 0.18 with default settings) and varies across random seeds, so we recommend exact Shapley values for DIGEST.

\section{Why Shapley values}

\begin{howtoread}\textbf{Shapley values in plain terms.} DIGEST's prediction for a food differs from its prediction for the average menu food. A Shapley value splits that difference among the 16 food properties: each property gets the share of the difference it causes, and the shares add up exactly to the whole difference. A positive value for lactose, for example, means that this food's lactose content pushes the predicted symptom burden above the menu average for this patient; a negative value means it pulls the burden down. When a property only matters in combination with another (a pairwise term), the effect is split equally between the two. For DIGEST these shares can be computed exactly from the model's coefficients, so no sampling or approximation is needed.\end{howtoread}

For patient $i$, candidate food $j$ and head $q\in\{\GI,\MH\}$, DIGEST predicts the logit
\begin{equation}
z_{ijq} = \underbrace{\mathbf u_{i}^\top\bm\beta^{u}_q}_{\text{shared, food-invariant}} + \underbrace{\tilde{\mathbf v}_j^\top\bm\beta^{v}_q}_{\text{population food terms}} + \underbrace{\mathbf f_j^\top\bm\theta_{iq}}_{\text{patient layer}},
\end{equation}
where $\mathbf f_j\in\mathbb R^{16}$ are the menu-centered descriptors and $\tilde{\mathbf v}_j$ contains, for each descriptor $k$, the terms $f_{jk}$, $(f_{jk})_+$, $f_{jk}^2$ and $f_{jk}c$, plus the 120 products $f_{jk}f_{jl}$, all centered over the menu. At a fixed decision the state, context and drivers are fixed, so the shared block is the same for every food.

We explain each food relative to the average food on the menu, using the 36 menu foods as the background distribution. The interventional Shapley value of descriptor $k$ is then exact in closed form:
\begin{equation}
\phi_{jkq} = \sum_{c\in\mathcal S_k}\frac{\beta_{cq}}{s_c}\tilde v_{jc} \;+\; \frac12\sum_{l\neq k}\frac{\beta_{(kl)q}}{s_{(kl)}}\tilde v_{j,(kl)} \;+\; f_{jk}\,\theta_{iqk},
\end{equation}
where $\mathcal S_k$ are the single-descriptor columns of $k$, $(kl)$ is the pairwise column, and $s_c$ the standardization scale. Each pairwise product is split equally between its two descriptors, which is exactly what the Shapley axioms assign to a product term when the background descriptors have menu mean zero. By construction, $\sum_k\phi_{jkq}=z_{jq}-\overline{z}_{q}$ (the food's logit minus the menu-average logit), and the attributions split into a population part and a patient part. Every quantity in this report uses these values.

\paragraph{From logits to burden.} To explain why food $A$ was recommended over food $B$, we decompose the burden difference $\Delta B=\tfrac12\sum_q(\hat p_{Aq}-\hat p_{Bq})$. Within each head, the probability difference is split across descriptors in proportion to their logit differences $\phi_{Akq}-\phi_{Bkq}$ (the rescale rule), so the descriptor contributions add up exactly to $\Delta B$.

\paragraph{Units and signs used in the figures.} Shapley values are on the logit scale of a head: $+0.1$ means the property makes the food's predicted symptom odds about 10\% higher than for the average menu food. Contrastive figures use burden points, where one point is one percentage point of the equal-weight GI/MH burden. In every figure, \emph{blue lowers predicted burden or favors the recommended food}, and \emph{red or orange raises it or favors the alternative}, unless the legend says otherwise.

\section{Verification}

\begin{table}[H]\centering\small
\begin{tabular}{@{}lcc@{}}
\toprule
Check & Result & Time\\
\midrule
Attributions sum to prediction (195{,}750 decisions) & max error $1.2\times10^{-14}$ & 0.4\,ms (all 36 foods)\\
Closed form vs.\ brute force over $2^{16}$ coalitions (6 cases) & max difference $2.2\times10^{-16}$ & 5.3\,s\\
Closed form vs.\ \texttt{shap} Exact explainer (6 cases) & max difference $1.3\times10^{-14}$ & 17.9\,s\\
\bottomrule
\end{tabular}
\caption{The closed-form attributions are exact Shapley values. Timing is on a laptop CPU.}
\end{table}

\section{Global explanations}

\begin{figure}[H]\centering
\includegraphics[width=\linewidth]{explain_global_importance.pdf}
\caption{Mean absolute Shapley value of each descriptor for the recommended food, split into the population model (blue) and the patient layer (orange), over all 195{,}750 test decisions. Carbohydrate, sugars and fat lead the GI head, and fat, carbohydrate and vitamin~C the MH head. The patient layer contributes 25\% of the GI explanation and 34\% of the MH explanation on average.}
\end{figure}
\begin{howtoread}Each row is one food property. The bar length is how far, on average, that property moves the recommended food's prediction away from the average menu food, in either direction (signs are removed, so this is influence, not direction). The blue part comes from the shared population model and the orange part from the patient layer learned from that patient's own history. Rows are sorted by total influence.\end{howtoread}
\begin{whatwelearn}(1) Recommendations rest on many properties rather than one: the single most important property accounts for only about 10\% of the total. (2) Carbohydrate, sugars and fat carry the most weight for GI, and fat, carbohydrate and vitamin~C for MH. FODMAP components look smaller here partly because the recommended foods are mostly low-FODMAP, so their FODMAP values differ little from food to food (see the beeswarm below). (3) Mental-health explanations are more personal than GI ones (34\% versus 25\% from the patient layer), so the model has learned that MH responses to food vary more between patients in this benchmark.\end{whatwelearn}

\begin{figure}[H]\centering
\includegraphics[width=\linewidth]{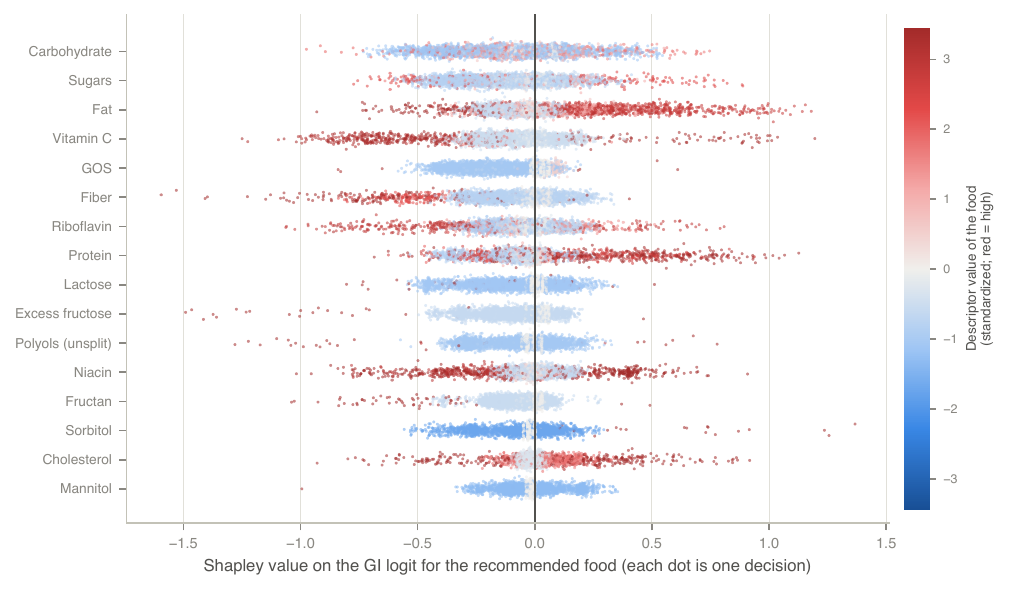}
\caption{Beeswarm summary for the GI head. Each dot is one decision's Shapley value for the recommended food, colored by that food's descriptor value. Values fall on both sides of zero for most descriptors because each simulated cohort has its own food-response surface, and because the patient layer adjusts the sign for individual patients. The plot shows how much each descriptor matters, not a single direction of effect.}
\end{figure}
\begin{howtoread}Each dot is one test decision (5{,}000 are shown). Its horizontal position is the Shapley value of that property for the recommended food: right of zero raises the predicted GI burden relative to the average menu food, left of zero lowers it. The color is the food's value of the property, from blue (low) to red (high). If red dots sit mostly on one side and blue dots on the other, the property has a consistent direction of effect. If colors are mixed on both sides, the direction depends on the cohort or the patient.\end{howtoread}
\begin{whatwelearn}(1) Some properties have a clear direction. When a high-fiber food is recommended, its fiber lowers the GI prediction in 96\% of decisions; high fat raises it in 72\%. (2) Foods high in GOS (mostly kidney beans and green peas) are recommended in only 0.3\% of decisions, so the model largely avoids them. (3) The FODMAP rows are dominated by low (blue) values: 78\% of the FODMAP values of recommended foods lie below the menu mean, which matches how the benchmark penalizes FODMAPs.\end{whatwelearn}

\begin{figure}[H]\centering
\includegraphics[width=0.92\linewidth]{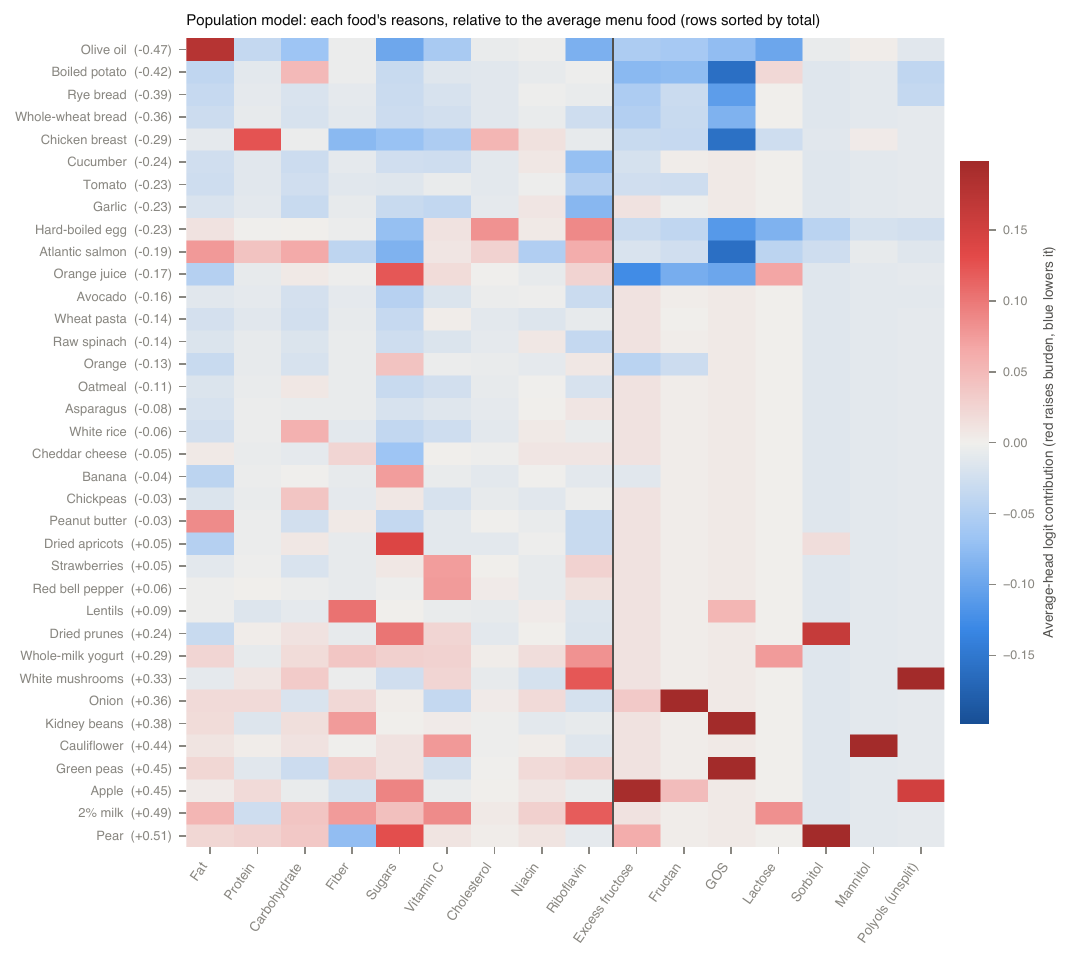}
\caption{The population model's reasons for each food, averaged over the 45 cohorts at neutral context and before any personalization (both heads averaged). Rows are sorted by the total, so foods at the top are predicted lowest in burden. Olive oil, boiled potato, the breads and chicken breast are favored mainly for their low FODMAP content, while pear, cauliflower, green peas, kidney beans and apple are penalized mainly through one dominant FODMAP component (sorbitol, mannitol, GOS, GOS and excess fructose, respectively), and 2\% milk mainly through riboflavin.}
\end{figure}
\begin{howtoread}Each row is a food and each column a property. A cell shows how much that property pushes the food's predicted burden up (red) or down (blue) compared with the average menu food, using only the population model and averaging over the 45 cohorts, so this is the model's view before it knows anything about the patient. The number after each food name is the row total; foods at the top are predicted best. The vertical line separates nutrients (left) from FODMAP components (right).\end{howtoread}
\begin{whatwelearn}This works as a ``menu card'' of reasons. (1) The best foods are favored mainly for what they lack: olive oil, boiled potato, the breads and chicken breast have blue cells across the FODMAP columns, and olive oil stays at the top despite a fat penalty. (2) The worst foods are each penalized by one dominant component: sorbitol for pear, mannitol for cauliflower, GOS for green peas and kidney beans, and excess fructose for apple. Because the simulator penalizes FODMAPs for GI symptoms, this is a sanity check that the explanations recover the benchmark's design. (3) 2\% milk is penalized mainly through riboflavin. Riboflavin and lactose are both high in dairy foods, so the model can split credit between correlated properties; such cells should be read as ``dairy'' rather than as a riboflavin effect.\end{whatwelearn}

\section{How attributions depend on descriptor values}

\begin{figure}[H]\centering
\includegraphics[width=\linewidth]{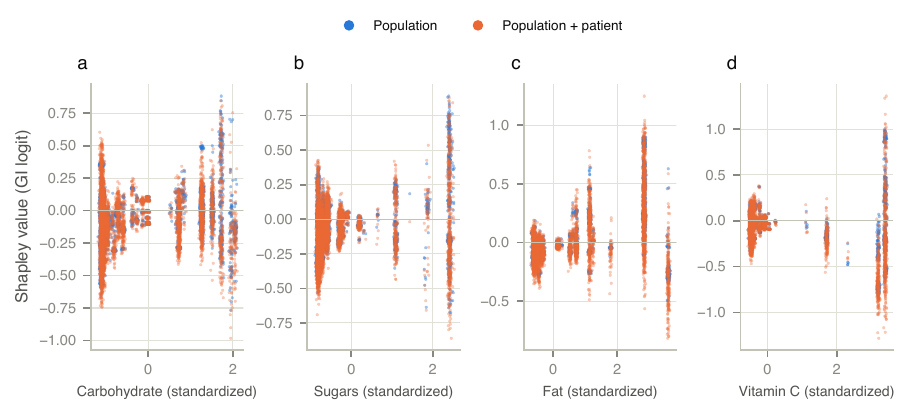}
\caption{Dependence plots for the four most important descriptors (GI head). Each column of points is one food. The vertical spread within a food comes from the cohort's fitted model, the decision context (through food-by-context terms), and, for orange points, the patient layer. The patient layer widens the spread, showing that the same food property can count for or against a food depending on the patient.}
\end{figure}
\begin{howtoread}The horizontal axis is the value of one property for the recommended food, so each vertical stripe of points is one food. The vertical axis is that property's Shapley value. Blue points show the population model alone and orange points add the patient layer. A trend across stripes is the property's average effect; the height of a stripe shows how much the reason varies for the same food across cohorts, contexts and patients.\end{howtoread}
\begin{whatwelearn}(1) The stripes are tall, so the same property of the same food can count for or against it depending on the cohort and the decision context: there is no single dose-response line. (2) Orange points extend beyond blue ones, so personalization widens the range and sometimes changes the sign for individual patients. (3) High values of FODMAP descriptors are rare among recommended foods, which is the model avoiding such foods rather than explaining them.\end{whatwelearn}

\section{Personalization in the explanations}

\begin{figure}[H]\centering
\includegraphics[width=\linewidth]{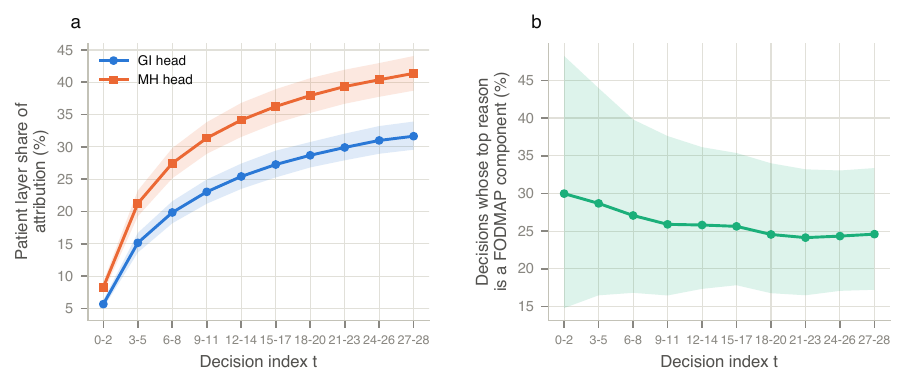}
\caption{(a) Patient layer's share of the total absolute attribution, by decision index. It rises from 5.7\% (GI) and 8.3\% (MH) at the first three decisions to 31.7\% and 41.4\% at the last two, with 95\% seed-cluster intervals. (b) Share of decisions whose largest contribution to the burden gap over the runner-up is a FODMAP component; it stays between 25\% and 30\%, with overlapping intervals.}
\end{figure}
\begin{howtoread}(a) The vertical axis is the share of each explanation that comes from the patient layer, as a percentage of the total absolute attribution, at each stage of a patient's history. The shaded band is the 95\% interval across seed clusters. (b) The vertical axis is the share of decisions in which the single largest reason for choosing the recommended food over the runner-up is a FODMAP component.\end{howtoread}
\begin{whatwelearn}(1) At the first decisions the explanations are almost entirely population knowledge (6--8\% personal), which is the expected cold-start behavior. (2) By the end of the history about a third of the GI explanation and over 40\% of the MH explanation is personal, and both curves are still rising, so longer histories would personalize the explanations further. (3) Panel (b) shows that FODMAP differences remain the decisive reason in about a quarter of decisions throughout the history; their share does not change clearly as patient data accumulate.\end{whatwelearn}

\begin{figure}[H]\centering
\includegraphics[width=\linewidth]{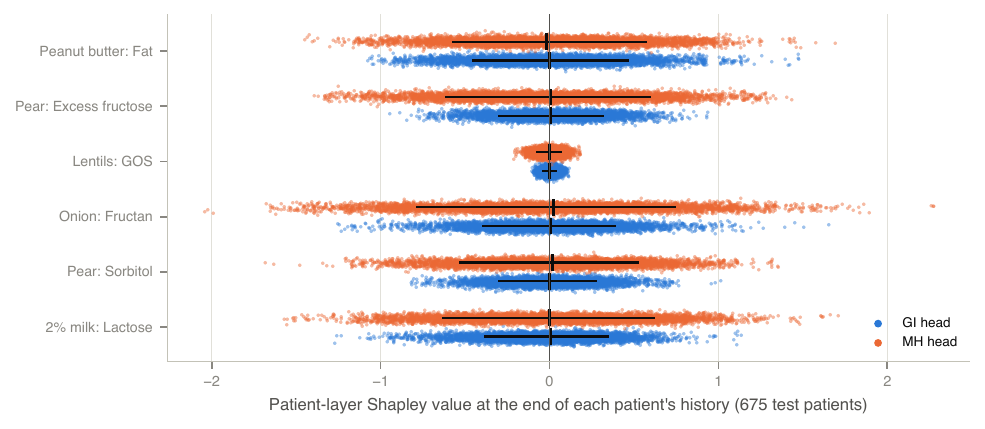}
\caption{Patient-layer Shapley value of a food's dominant property after each patient's full history, for the 6{,}750 test patients. Black bars are the 10th to 90th percentiles and ticks the medians. For 2\% milk, lactose raises the predicted GI burden for 51\% of patients and lowers it for the rest; onion's fructan and pear's sorbitol and excess fructose show the same two-sided spread. Lentils' GOS varies little because lentils sit close to the menu average in GOS after standardization. The same food therefore receives a different explanation for different patients.}
\end{figure}
\begin{howtoread}Each row is one food together with its dominant property. Each dot is one of the 6{,}750 test patients, at the end of that patient's history, and its position is the patient layer's contribution for that property: right of zero means that for this patient the property makes the food look worse than the population model alone predicts, and left means better. Blue dots are the GI head and orange dots the MH head. The black line spans the 10th to 90th percentiles and the tick marks the median.\end{howtoread}
\begin{whatwelearn}(1) Medians sit near zero, so the population model is right on average. (2) The spread is wide and two-sided: for 2\% milk, lactose is penalized more than average for about half of patients and less for the other half, and onion's fructan and pear's sorbitol show the same pattern. Personalization therefore changes the explanation itself, not just the prediction. (3) MH spreads are wider than GI ones, matching the larger patient share in the previous figure. (4) Lentils barely vary because lentils sit only 0.5 standard deviations above the menu mean in GOS; an attribution is the property's value times the patient's sensitivity, so even a strong personal GOS sensitivity changes little for a food with little GOS.\end{whatwelearn}

\section{Explaining individual decisions}

The examples below use the median-gain test patient from the case studies (moderate scenario, cohort 303101, patient 76).

\begin{figure}[H]\centering
\includegraphics[width=\linewidth]{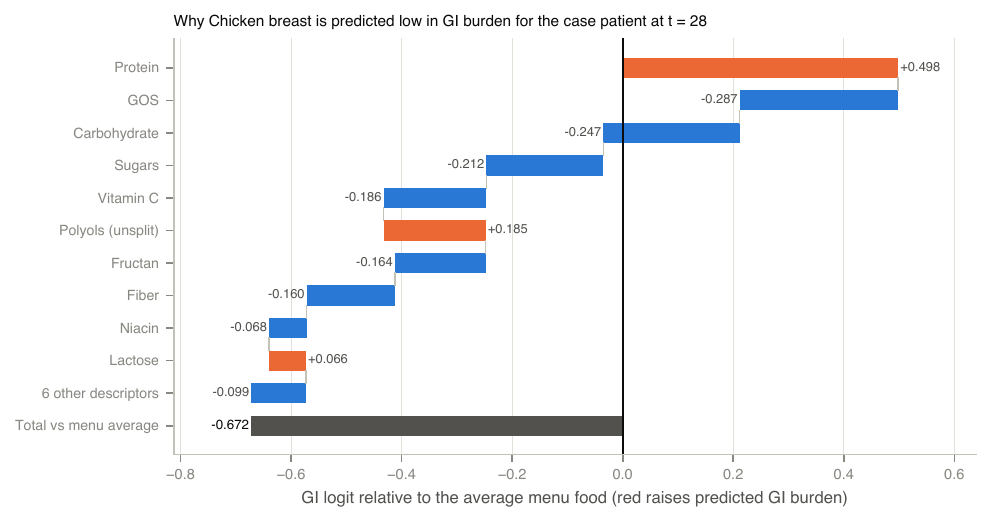}
\caption{Waterfall for one prediction: why chicken breast is predicted low in GI burden for the case patient (the patient with the median personalization gain) at the last decision. Starting from the menu average, low GOS, carbohydrate, sugars, vitamin~C, fructan and fiber lower the GI logit, while protein and unsplit polyols raise it, for a total of $-0.67$ on the logit scale. The carbohydrate contribution ($-0.25$) comes mostly from the patient layer ($-0.20$): this patient's history suggests a lower GI response to carbohydrate than the population average.}
\end{figure}
\begin{howtoread}Read from top to bottom. The prediction starts at the average menu food (zero). Each bar then adds one property's contribution, blue lowering and red raising the predicted GI burden, and the gray bar at the bottom is the final total. The ten largest properties are shown individually and the remaining six are grouped. The number next to each bar is its contribution on the logit scale.\end{howtoread}
\begin{whatwelearn}(1) Chicken breast's low GI prediction is the sum of many absences, namely little GOS, carbohydrate, sugars, fructan and fiber, which together outweigh its protein penalty ($+0.50$). (2) The patient layer reshapes the explanation: most of the carbohydrate contribution is personal, so the model has learned something specific about this patient. (3) Every number can be checked against the food's composition, so a clinician can see exactly why the food was predicted to be safe.\end{whatwelearn}

\begin{figure}[H]\centering
\includegraphics[width=\linewidth]{explain_contrastive_case.pdf}
\caption{Contrastive explanations: why the recommended food beat the runner-up, decomposed exactly on the burden scale. (a) First decision, before any personal data: boiled potato over orange by 0.77 burden points, mainly for lower GOS, excess fructose and carbohydrate contributions. (b) Last decision: chicken breast over orange by 0.50 points, favored by GOS, protein and niacin, despite lactose and vitamin~C favoring the orange.}
\end{figure}
\begin{howtoread}Each panel explains one choice between the top two foods. A bar is how much one property contributes to the difference in predicted burden between the recommended food and the runner-up, in burden points. Blue bars favor the recommended food and orange bars favor the runner-up. The bars add up exactly to the total gap in the panel title, and only the ten largest are shown.\end{howtoread}
\begin{whatwelearn}(1) Both choices are close calls (under one burden point) that rest on several large contributions pulling in opposite directions, so a clinician could reasonably override them. (2) At the last decision, chicken breast wins even though vitamin~C and lactose favor the orange, because its GOS and protein advantages are larger. (3) Contrastive explanations show the trade-off behind a choice, not only its reasons, which is closer to the question a patient actually asks: ``why this food and not that one?''\end{whatwelearn}

\begin{figure}[H]\centering
\includegraphics[width=\linewidth]{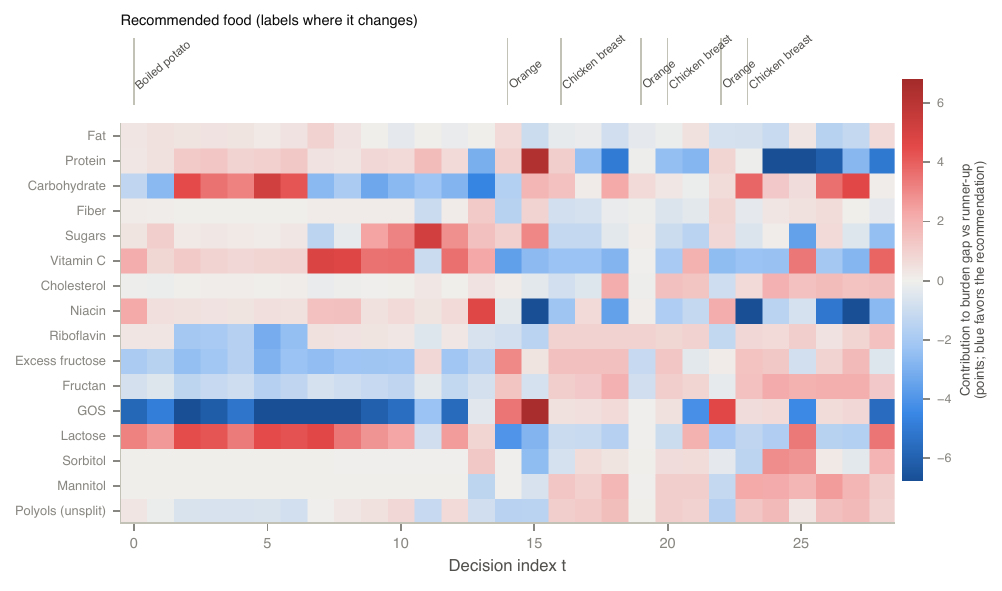}
\caption{The case patient's explanations over all 29 decisions. Each column decomposes the burden gap between the recommended food and the runner-up; blue cells favor the recommendation. Boiled potato is recommended for the first 14 decisions and chicken breast for most decisions from $t=16$ onward, with orange at four decisions in between; the runner-up is usually orange, wheat pasta or boiled potato.}
\end{figure}
\begin{howtoread}Each column is one decision and each row a property. A cell's color is that property's contribution to the gap between the recommended food and the runner-up at that decision: blue favors the recommendation and red favors the runner-up. The strip at the top marks when the recommended food changes.\end{howtoread}
\begin{whatwelearn}(1) The recommendation changes once, from boiled potato to chicken breast, as the patient layer learns from the history, with a short period in which orange is recommended at some decisions. (2) Within each period the reasons are stable, and they change with the runner-up being compared, so the trade-off depends on which alternative is on the table. (3) Stable reasons make the recommendation easy to audit, and an abrupt change in the reasons without a change in the patient's data would be a signal worth investigating.\end{whatwelearn}

\section{Comparison with LIME}

We ran LIME (\texttt{lime} package, 5{,}000 samples, 10 random seeds) on 60 GI-head explanations under three settings: the default with quartile discretization, continuous features sampled around the training mean, and continuous features sampled around the explained food. A linear control function confirmed our reading of LIME's output: LIME then recovers the exact attributions with sign agreement 1.0.

\begin{table}[H]\centering\footnotesize
\begin{tabular}{@{}lccccc@{}}
\toprule
Method & Rank corr. & Top-3 overlap & Sign agree. & Stable top-3 & Time\\
\midrule
Exact Shapley (closed form) & 1.00 & 1.00 & 1.00 & 1.00 & 0.4\,ms (36 foods)\\
LIME, default (discretized) & 0.18 & 0.29 & 0.76 & 0.62 & 60\,ms\\
LIME, continuous & 0.66 & 0.68 & 0.76 & 0.73 & 23\,ms\\
LIME, continuous, sampled at instance & 0.77 & 0.76 & 0.86 & 0.85 & 22\,ms\\
\bottomrule
\end{tabular}
\caption{Agreement of LIME with the exact Shapley values (means over 60 explanations).}
\end{table}

\begin{figure}[H]\centering
\includegraphics[width=\linewidth]{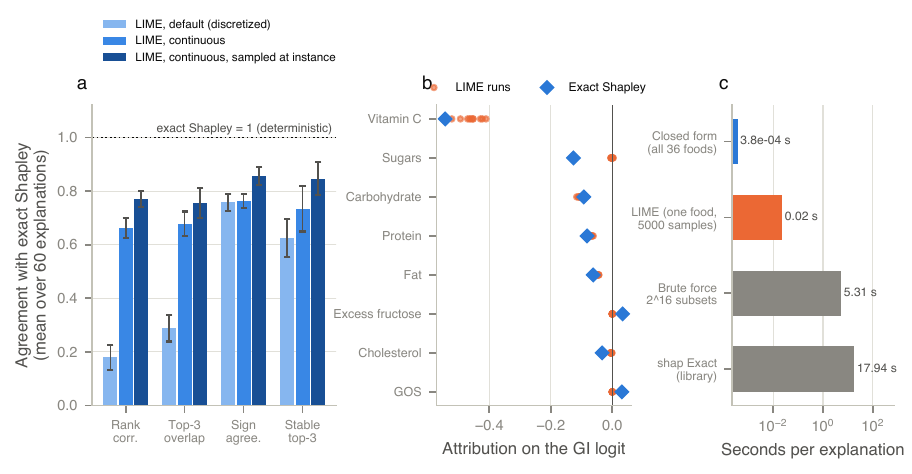}
\caption{(a) Agreement and stability of LIME relative to exact Shapley values. (b) One example: ten LIME runs (orange) against the exact value (blue) for the eight largest descriptors. LIME is consistent across runs but systematically shrinks and sometimes reverses the attributions. (c) Time per explanation.}
\end{figure}
\begin{howtoread}(a) Four measures of how closely LIME matches the exact attributions, where 1 means identical: rank correlation of importance, overlap of the three most important properties, agreement in sign, and how often the top three are the same across random seeds. The three bar shades are three LIME settings. (b) One explanation: the blue diamond is the exact value for each property and the orange dots are ten LIME runs. (c) Time per explanation on a log scale.\end{howtoread}
\begin{whatwelearn}(1) LIME with default settings would mislead a reader, getting the top three properties right only 29\% of the time. (2) Even the best LIME setting identifies about 76\% of the top three and agrees in sign 86\% of the time. (3) Panel (b) shows that consistency is not correctness: the ten LIME runs agree closely with each other but are shrunk toward zero and, for some properties, on the wrong side. (4) The exact method is about 60 times faster than one LIME run while covering all 36 foods at once, so there is no accuracy-speed trade-off to make.\end{whatwelearn}

LIME fits a local linear surrogate, so it estimates a slope around a sampled neighborhood, whereas the Shapley value measures a food's difference from the menu average. With squared and pairwise terms the two quantities differ even without sampling noise. For a model whose structure is known, the exact attribution is both cheaper and more faithful.

\section{Limitations}
\textbf{Model, not physiology.} Shapley values describe the model, not physiology. A positive lactose attribution means the model predicts higher burden from lactose for that patient, not that lactose causes symptoms. \textbf{Menu background.} The background is the current menu, so attributions answer ``why this food rather than an average menu food.'' A different menu would change the reference point. \textbf{Correlated descriptors.} Descriptors are correlated (for example, sugars and carbohydrate), so credit can move between correlated descriptors. Interventional Shapley values with a menu background do not model these correlations. \textbf{Burden scale.} The burden-scale contrastive decomposition uses the rescale rule within each head; the logit-scale attributions are exact Shapley values. \textbf{Synthetic data.} All results are on synthetic cohorts.